\documentclass{article}

\newif\ifpreprint
\preprinttrue

\PassOptionsToPackage{hyphens}{url}
\usepackage{microtype}
\usepackage{graphicx}
\usepackage{subcaption}
\usepackage{booktabs}
\usepackage{hyperref}

\ifpreprint
  \usepackage[preprint]{icml2027}
\else
  \usepackage{icml2027}
\fi
\usepackage{amsmath}
\usepackage{amssymb}
\usepackage{mathtools}
\usepackage{amsthm}
\usepackage{etoolbox}
\usepackage{cuted}
\usepackage[shortlabels,inline]{enumitem}
\setlist[itemize]{noitemsep,leftmargin=*,topsep=0em}
\setlist[enumerate]{noitemsep,leftmargin=*,topsep=0em}
\usepackage[capitalize]{cleveref}
\crefname{section}{Sec.}{Secs.}
\Crefname{section}{Section}{Sections}
\crefname{table}{Tab.}{Tabs.}
\Crefname{table}{Table}{Tables}

\makeatletter
\newcommand{\tablefootnotesize}{\@setsize\footnotesize{9.5pt}\viiipt\@viiipt}
\makeatother
\AtBeginEnvironment{table}{\let\footnotesize\tablefootnotesize}
\AtBeginEnvironment{table*}{\let\footnotesize\tablefootnotesize}

\newtheorem{proposition}{Proposition}
\newtheorem{lemma}{Lemma}
\newtheorem{corollary}{Corollary}
\theoremstyle{remark}
\newtheorem{remark}{Remark}
\theoremstyle{plain}
\newenvironment{restated}[2]{\par\smallskip\noindent\textbf{Proposition~\ref{#1}} (#2)\textbf{.}\ \itshape}{\par\smallskip}
\AtBeginDocument{\crefname{proposition}{Proposition}{Propositions}\Crefname{proposition}{Proposition}{Propositions}%
  \crefname{lemma}{Lemma}{Lemmas}\Crefname{lemma}{Lemma}{Lemmas}%
  \crefname{corollary}{Corollary}{Corollaries}\Crefname{corollary}{Corollary}{Corollaries}%
  \crefname{remark}{Remark}{Remarks}\Crefname{remark}{Remark}{Remarks}}

\usepackage{colortbl}
\usepackage{placeins}
\usepackage{makecell}
\definecolor{valnum}{rgb}{0.0,0.48,0.33}
\newcommand{\V}[1]{\textcolor{valnum}{#1}}
\newcommand{\Gy}[1]{\textcolor{black!62}{#1}}
\newcommand{\VGy}[1]{\textcolor{valnum!65}{#1}}
\definecolor{latecol}{rgb}{0.08,0.33,0.62}
\definecolor{midcol}{rgb}{0.74,0.37,0.04}
\definecolor{hdrbg}{rgb}{0.94,0.95,0.97}
\definecolor{tagdiff}{rgb}{0.92,0.86,0.98}
\newcommand{\TyRef}[1]{#1}
\newcommand{\TyLate}[1]{\textcolor{latecol}{#1}}
\newcommand{\TyMid}[1]{\textcolor{midcol}{#1}}
\newcommand{\TyCo}[1]{\textcolor{black!62}{#1}}
\newcommand{\TagDiff}[1]{{\setlength{\fboxsep}{1.2pt}\colorbox{tagdiff}{\scriptsize\strut #1}}}
\newcommand{\TagSame}[1]{{\setlength{\fboxsep}{1pt}\fcolorbox{black!30}{white}{\scriptsize\strut #1}}}
\newcommand{\PairRole}[1]{\textbf{#1}}

\newcommand{\papertitle}{Boxes or Features? Heterogeneous Collaborative Perception\texorpdfstring{\\}{ }with a Partner That Trains Only on Its Own Data}
\icmltitlerunning{Boxes or Features? Heterogeneous Collaborative Perception with a Partner That Trains Only on Its Own Data}
\ifpreprint
  \hypersetup{pdfauthor={Kang Yang, Deying Li, Yongcai Wang}, pdfsubject={}}
\fi

\begin{document}

\twocolumn[
  \icmltitle{\papertitle}

  \begin{icmlauthorlist}
    \icmlauthor{Kang Yang}{ruc}
    \icmlauthor{Deying Li}{ruc}
    \icmlauthor{Yongcai Wang}{ruc}
  \end{icmlauthorlist}

  \icmlaffiliation{ruc}{Renmin University of China, Beijing, China}
  \icmlcorrespondingauthor{Yongcai Wang}{ycw@ruc.edu.cn}

  \icmlkeywords{Collaborative Perception, Heterogeneous Agents, Late Fusion, Feature-Level Fusion}

  \vskip 0.3in
  \begin{center}
  \captionsetup{type=figure}
  \includegraphics[width=\textwidth]{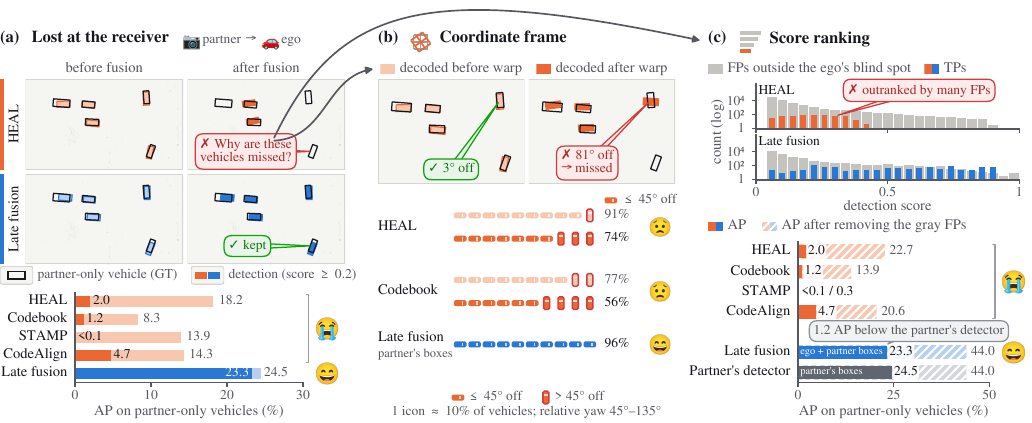}
  \captionof{figure}{On V2X-Real, when the partner joins with its own data alone,
    feature-level fusion loses most of the partner's detections on the vehicles that only the
    partner sees, while late fusion keeps them. Test split, LiDAR ego, roadside-camera partner. AP: vehicle AP in the
    bird's-eye view (BEV) at IoU 0.5 on partner-only vehicles (\cref{sec:setup}). Methods: HEAL~\cite{HEAL}, Codebook~\cite{CodeFilling},
    STAMP~\cite{stamp}, CodeAlign~\cite{CodeAlign};
    late fusion uses the geometry-priority merge, which keeps the ego's box where a partner
    box overlaps it.
    \textbf{(a)} One test sample with ground-truth (GT) boxes, and AP before fusion (light
    bars: message decoded alone on the partner's grid; for late fusion, the partner's own
    detector) and after fusion (dark bars).
    \textbf{(b)} HEAL's message decoded alone, before and after the warp, which moves the feature map onto the ego's feature grid. Percentages: share of the partner-only vehicles whose highest-scoring
    detection within 2\,m is off by at most $45^\circ$ in heading, among the vehicles with such a
    detection; test frames whose grids differ in yaw by $45^\circ$--$135^\circ$.
    \textbf{(c)} Scores of true positives (TPs) on partner-only vehicles and of false positives
    (FPs) outside the ego's blind spot (the part of the partner's camera view with no ego LiDAR
    point). Bars: AP (solid) and AP without the gray FPs (hatched).}
  \label{fig:teaser}
\end{center}

  \vskip 0.1in
]

\printAffiliationsAndNotice{}

\begin{abstract}
In heterogeneous collaborative perception, a new agent (the partner) often joins a receiving
vehicle (the ego) with only its own training data, because the two rarely record data together.
We measure what the partner then adds to the ego's detections, splitting the vehicles by which
agent sees them. On V2X-Real, late fusion, where the partner sends its detected boxes, scores at
least as high as mainstream feature-level methods in full-range average precision (AP) in most
agent pairs. On the vehicles that only the partner sees, the feature-level methods retain less
than half of the partner's own AP, and late fusion retains about nine tenths; late fusion again
retains more on UrbanIng-V2X. On the vehicles that both agents see, no feature-level method beats a LiDAR ego on
its own. Late fusion pays with the partner's false positives on the vehicles that only the ego
sees. We trace what the feature-level methods lose to two steps at the ego that the partner's own
training never covers: the ego moves the partner's features onto its own grid, where they still
describe boxes along the partner's axes, and its fusion network ranks the partner's true
detections below false positives elsewhere. New methods should at least match late fusion over the
full range and on the vehicles that the partner sees.
\end{abstract}

\section{Introduction}\label{sec:intro}

Collaborative perception lets a vehicle detect objects that its own sensors miss, using
messages from other agents~\cite{OPV2V,v2x-vit,where2comm}. In practice, these agents often
come from different developers: they carry different sensors and detectors, and they seldom
have paired frames, that is, training data recorded by both agents together. We study
heterogeneous collaboration in this setting: a new agent (the partner) joins a receiving vehicle (the ego) with only its own training data.

\begin{figure}[t]
  \centering
  \includegraphics[width=\linewidth]{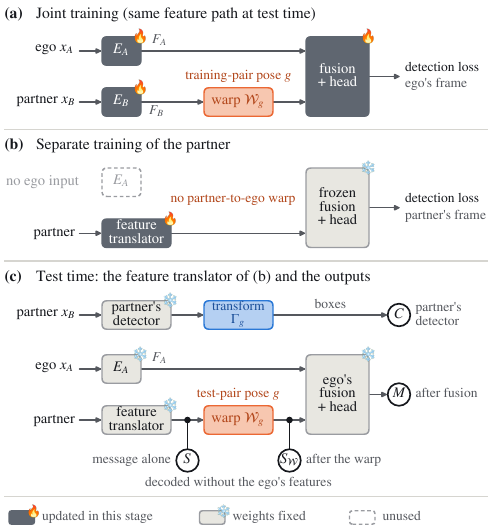}
  \caption{The setting. \textbf{(a)} Joint training on paired frames: the loss comes after the
    warp $\mathcal{W}_g$, which moves the partner's features to the ego's grid with the relative
    pose $g$. \textbf{(b)} Separate training, our setting: the partner trains its feature
    translator on its own data, with the loss on its own grid. \textbf{(c)} Test time: the
    warped features are fused with the ego's. $C$, $S$, $S_{\mathcal{W}}$, $M$: outputs read in \cref{sec:diagnosis}.}
  \label{fig:regimes}
\end{figure}

Mainstream methods meet this constraint at the level of features~\cite{HEAL,stamp,
CodeFilling,CodeAlign}. They train a feature translator at the new agent (its encoder or an adapter
after it) on the agent's own data, so that its features fit an existing fusion network and
detection head whose weights stay fixed (\cref{fig:regimes}b). A partner can thus join without
retraining the other agents. At test time, the ego moves the translated features onto its own
grid and fuses them with its own (\cref{fig:regimes}c).  Their papers report average precision (AP) over the ego's full detection range. This range mixes the vehicles that the partner sees with the many
that only the ego sees, so full-range AP cannot show what the partner adds.

We measure what the partner adds by splitting the vehicles by which agent sees them,
according to each agent's annotations: only the partner, both agents, or only the ego. The first two groups are the vehicles that
the partner sees. On the vehicles that only the partner sees,
everything that the ego detects comes from the partner, so we divide a method's AP on them
by that of the partner's own detector. We evaluate five agent pairs of V2X-Real~\cite{v2xreal},
which differ in sensor and in detector backbone, and two pairs of
UrbanIng-V2X~\cite{urbaningv2x2025}. As a reference that also needs no paired frames, we include late
fusion~\cite{latefusion,OPV2V}, in which the partner sends its detected boxes. The ego merges
them with its own boxes by non-maximum suppression (NMS) or by keeping its own box where two
boxes overlap.

On V2X-Real, late fusion with the NMS merge scores higher in full-range AP
than every feature-level method in four of the five pairs (\cref{tab:compact}). The split
shows where the partner's contribution goes. On the vehicles that both agents see, none of
these methods exceeds a LiDAR ego on its own, in the three pairs that have one
(\cref{tab:subsets}). On the vehicles that only
the partner sees, these methods retain less than half of the partner's own AP, and often
almost none (\cref{fig:teaser}a), whereas late fusion retains about nine tenths in every pair
(\cref{tab:compact}).
Late fusion, in turn, passes on the partner's false positives and loses AP on the vehicles
that only the ego sees. With a LiDAR ego, they form the largest group, so the full-range gap stays small. On UrbanIng-V2X, late fusion again retains more on the vehicles that only the
partner sees.

The feature messages still carry much of the partner's contribution: decoded alone on the
partner's grid, without the ego's features, they detect many of the vehicles that only the
partner sees. Much of the loss therefore occurs at the ego, in the two steps of
\cref{fig:regimes}c: the ego moves the partner's features onto its own grid, and then it scores
the detections of the fused features. When the partner trains on its own data, no loss covers
either step. We analyze and test both.

\begin{figure*}[t]
  \centering
  \includegraphics[width=\linewidth]{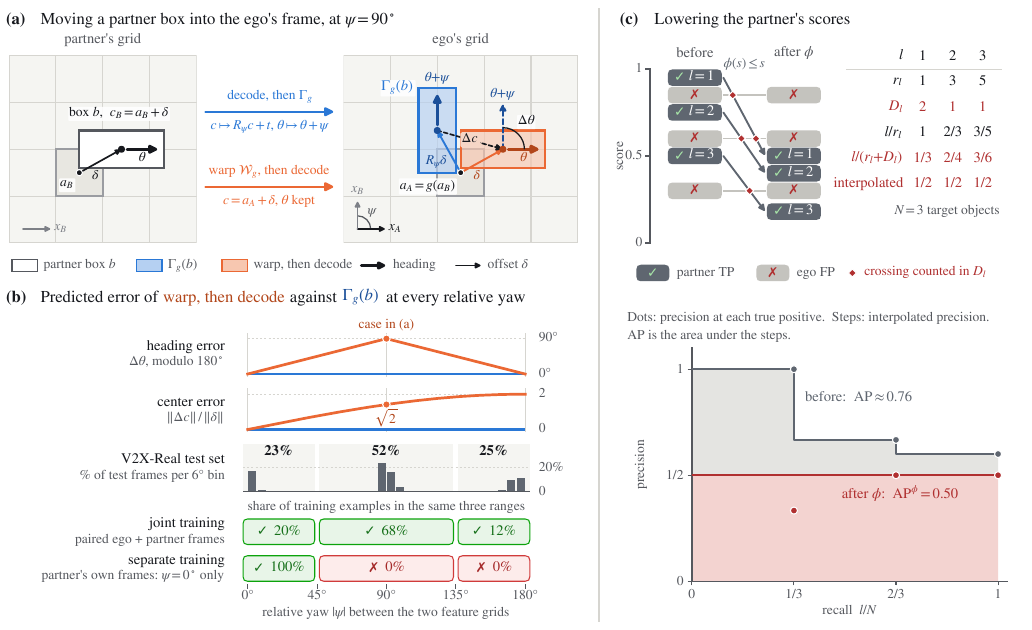}
  \caption{Changing the coordinate frame (a, b) and reordering detection scores (c); (a) and
    (c) are synthetic examples. \textbf{(a)} Two paths for a partner box $b$ into the ego's
    grid: transforming the decoded box gives $\Gamma_g(b)$ (\cref{prop:box}); warping the
    features and then decoding keeps $\delta$ and $\theta$ and is off by $\Delta c$ and
    $\Delta\theta$. \textbf{(b)} The errors of \eqref{eq:warperr} against relative yaw, with
    the shares of test frames and of training examples per range; a separately trained
    feature translator sees only $\psi=0$. \textbf{(c)} A strictly increasing $\phi$ with $\phi(s)\le s$ lowers
    the partner's scores with candidates and labels fixed; each diamond marks an ego false
    positive that overtakes a partner true positive, and $D_l$ counts them.}
  \label{fig:theory}
\end{figure*}

The first step, called the warp, moves each feature to its place on the ego's grid and leaves
its content as it was: the box offsets and headings that the feature encodes are still
measured along the partner's axes. Where the two grids differ by about $90^\circ$, many decoded
boxes therefore point sideways (\cref{fig:teaser}b). In most test frames, the grids differ by
$45^\circ$ or more (\cref{fig:theory}b), and most of the AP that fusion loses is already gone
after the warp (\cref{sec:coord}). Concurrent work reports this effect for jointly trained
agents of one type~\cite{rssa}. A network whose structure does not fix the conversion to the
ego's axes has to learn it from features seen after the warp. The partner's feature translator
never sees such features, because the partner computes its loss on its own grid, where nothing
moves. We prove that this training leaves the conversion undetermined.

The second step scores the fused detections, and no loss trains these scores: the partner's
loss scores its own features alone. On the vehicles that only the partner sees, the fusion
network gives the true detections low scores, and false positives elsewhere in the scene rank
above them (\cref{fig:teaser}c). Since AP depends only on this ranking, no monotone
recalibration of the fused scores can restore it. An oracle that removes these false positives
restores much of the lost AP wherever the fused output still finds the vehicles
(\cref{sec:conf}).

Joint training on paired frames supervises both steps through its loss on the fused output
(\cref{fig:regimes}a); it retains about as much of the partner's AP as late fusion (\cref{tab:compact}).
Without paired frames, the partner's own data can still supervise the first step, because turns
by multiples of $90^\circ$ map grid cells onto grid cells exactly. A small network at the ego,
trained on the partner's frames turned with their labels, converts the turned features
and removes most sideways boxes in the running example (\cref{sec:coord}). The fused output still loses most of the partner's AP: no loss trains its scores.

Late fusion avoids both problems. The ego moves the partner's boxes with the relative pose, a
rigid transform that keeps every intersection over union (IoU) and needs no learning, and
merges them under the scores that their detectors assigned. Late fusion therefore needs no
training beyond each agent's own detector.

These findings give collaboration without paired data a reference point. A method that
integrates a partner with its own data alone should at least match late fusion over the full
range and on the vehicles that the partner sees. Evaluations should report AP on these
vehicles next to full-range AP. Our contributions are as follows.
\begin{itemize}[leftmargin=*,itemsep=1pt,topsep=2pt]
  \item \textbf{Measurement.} Without paired frames, mainstream feature-level fusion does not
    exceed late fusion over the full range in most agent pairs of V2X-Real. It keeps less
    than half of the partner's own AP on the vehicles that only the partner sees, and with a
    LiDAR ego it falls below the ego alone on the vehicles that both agents see.
  \item \textbf{Diagnosis.} The ego loses the partner's detections in the warp and in the
    scoring of fused detections, two steps that no loss covers when the partner trains on its
    own data. In the running example, a warp correction trained on the partner's own data
    removes most sideways boxes but recovers little AP.
  \item \textbf{Reference point.} Late fusion avoids both problems and keeps more of the
    partner's own AP on the vehicles that only the partner sees, on both datasets.
\end{itemize}

\section{What Feature and Box Messages Preserve}\label{sec:formulation}

We show what happens to the partner's detections when a message changes frame
(\cref{sec:frame}) and when fusion rescores it (\cref{sec:score}). Related work is in
\cref{sec:related}, proofs in \cref{app:proofs}.

\subsection{Setting}\label{sec:setting}

\paragraph{Agents and messages.} The ego $A$ and the partner $B$ each carry a sensor and a
detector trained on that agent's own data. Each agent encodes its input into a
bird's-eye-view (BEV) feature map on a grid in its own frame, and a detection head decodes it into scored boxes. A box $b=(c,z,l,w,h,\theta)$ has BEV center
$c\in\mathbb{R}^2$, vertical center $z$, size $(l,w,h)$, and heading $\theta$. A known rigid
transform
\begin{equation}
  g:\ p\mapsto R_\psi\,p+t
  \label{eq:pose}
\end{equation}
maps BEV positions in the partner's frame to the ego's frame, where $\psi$ is the relative
yaw of the two grids, $R_\psi$ the rotation by $\psi$, and $t$ the BEV translation; $t_z$
denotes the vertical offset.
In feature-level (intermediate) fusion~\cite{v2vnet,OPV2V}, the partner sends its feature map $F_B$,
possibly compressed or adapted. The ego resamples it on its own grid,
\begin{equation}
  (\mathcal{W}_g F_B)(p)=F_B\big(g^{-1}p\big),
  \label{eq:warp}
\end{equation}
fuses it with its own feature map, and decodes the result with its detection head. We call
this resampling the warp. In late fusion~\cite{latefusion,OPV2V}, the partner sends its boxes, classes, and scores. The ego moves the boxes into its frame and merges them with its own.

\paragraph{Training without paired data.} In the two regimes of \cref{fig:regimes},
\emph{joint training} puts the detection loss on the fused output, after the warp, and
\emph{separate training} puts it on the partner's grid: a fusion network and head with fixed
weights, possibly trained jointly on other agents, read the translated features there. The partner's features are thus supervised at the
identity pose, $g=e$, and pass the warp only at test time. Late fusion needs only separate training.

\subsection{Changing the coordinate frame}\label{sec:frame}

A box changes frame in closed form. The transform
$\Gamma_g(b)=(R_\psi c+t,\,z+t_z,\,l,\,w,\,h,\,\mathrm{wrap}(\theta+\psi))$ keeps the class and
score, and transforming detections, ground truth, and evaluation region together keeps every
BEV IoU, match, and AP (\cref{prop:box}). Late fusion thus moves the partner's detections into
the ego's frame intact.

Changing the frame of a BEV feature map has two parts. The cells move, and the content of each cell,
which the detection head reads as box offsets and a heading relative to the grid axes, has
to be converted to the new axes. Steerable feature fields~\cite{steerablecnn,e2cnn} describe
both parts as $\bar F\mapsto\bar\rho(g)\,\bar F(g^{-1}\,\cdot\,)$, where $\bar F=(F,1)$ and the
channel action $\bar\rho(g)$ rotates the decoded offsets and headings (\cref{lem:channel}).
The warp~\eqref{eq:warp} supplies the spatial part only, $\bar\rho(g)=I$.

\begin{proposition}[Warping alone]\label{prop:rho}
Consider an anchor-based head that decodes a box center as $c=a+\delta$, where $a$ is an
anchor center at a grid cell and $\delta$ is the regressed offset in metric units. It
decodes the heading as the anchor's orientation plus a regressed residual, with a direction
classifier that can flip the heading by $\pi$. Let $a_B$ be an anchor center on the partner's grid and
$a_A=g(a_B)$ an anchor center on the ego's grid, the two anchors having the same size and
the same orientation, each measured in its own grid. Suppose the warp carries the readout immediately before box decoding
unchanged: the offset and the heading residual stay the same, and the direction classifier
changes the heading only by multiples of $\pi$. Then a box decoded from the warped features
differs from the transformed partner box $\Gamma_g(b)$ by
\begin{equation}
  \begin{gathered}
  \Delta c=(I-R_\psi)\,\delta,\qquad
  \|\Delta c\|=2\big|\sin\tfrac{\psi}{2}\big|\,\|\delta\|,\\
  \Delta\theta=\mathrm{dist}(\psi,\pi\mathbb{Z}),
  \end{gathered}
  \label{eq:warperr}
\end{equation}
where $\Delta c$ is the decoded center minus the center of $\Gamma_g(b)$ and $\Delta\theta$
is the difference between their headings modulo $\pi$.
\end{proposition}

Near $\pm90^\circ$, the decoded boxes turn sideways. The direction classifier can correct a
flip by $\pi$ and cannot correct a quarter turn; the other anchor of the cell, oriented
along the other grid axis, can hold the turned box (\cref{rem:anchors}). Near $180^\circ$,
the axes agree modulo $\pi$, and the centers are off by up to $2\|\delta\|$. On V2X-Real,
most test frames fall in these two ranges (\cref{fig:theory}b). Concurrent work derives the same center and heading errors for jointly
trained agents of one type~\cite{rssa}.

Which channel action a model realizes depends on its training signal; the two regimes give it at different poses.

\begin{proposition}[Supervision at the identity pose]\label{prop:nonid}
Let the frame-dependent part of the readout be learned within a linear family
$y=\Theta\,\varphi(o,g)$, with a fixed feature $\varphi(o,g)\in\mathbb{R}^d$ of the object
state $o$ and the pose $g$. Training draws $(o,g)$ from $\mathcal{D}_{\mathrm{tr}}$ and
deployment from $\mathcal{D}_{\mathrm{dep}}$, under which $\varphi$ has second moments
$G_\eta=\mathbb{E}_\eta[\varphi\varphi^\top]$, $\eta\in\{\mathrm{tr},\mathrm{dep}\}$.
\begin{enumerate}[label=(\roman*),leftmargin=*,itemsep=0pt,topsep=2pt]
  \item If $G_{\mathrm{dep}}\preceq\tau^2G_{\mathrm{tr}}$ in the positive-semidefinite
    order for some $\tau\ge0$, two parameter matrices whose predictions differ by $\epsilon$
    in root mean square under $\mathcal{D}_{\mathrm{tr}}$ differ by at most $\tau\epsilon$
    under $\mathcal{D}_{\mathrm{dep}}$.
  \item If $\ker G_{\mathrm{tr}}\not\subseteq\ker G_{\mathrm{dep}}$, there exist
    $\Theta_1,\Theta_2$ that agree almost surely under $\mathcal{D}_{\mathrm{tr}}$ and differ
    under $\mathcal{D}_{\mathrm{dep}}$.
  \item Suppose $g$ is the identity $e$ almost surely under $\mathcal{D}_{\mathrm{tr}}$. If a
    component $\varphi_k$ vanishes at $g=e$ and
    $\mathbb{E}_{\mathrm{dep}}[\varphi_k^2]>0$, then (ii) applies. A term proportional to
    $\sin\psi$ is an example.
\end{enumerate}
Without a restriction on the function class, and for any readout that is not constant,
encoders whose predictions agree on every training input can still differ on an input that
training does not cover.
\end{proposition}

Joint training supervises the warped features at the relative poses of the paired training
frames, which cover all three ranges of $|\psi|$ in \cref{fig:theory}b, so (i) can bound the
error at deployment. Separate training supervises the partner's features at $g=e$ only and
leaves the components that vanish at $g=e$ unconstrained, as in (iii), even for a partner with the same sensor and
backbone as an agent that the fusion network was trained with. \Cref{fig:landscape} draws this for a two-parameter readout.
\subsection{Fusion and score ranking}\label{sec:score}

A fused output gives each box a score. For a fixed set of selected detections and their
evaluation labels, AP depends on the scores only through the ranking of the detections. Late fusion transmits the sender's scores, which the ego uses
directly or, as in MAMP~\cite{MAMP}, after calibrating each agent's scores; feature fusion
predicts new scores from the fused features. After ignored detections are removed, pool the
detections of all evaluation frames and order them by decreasing score with a fixed rule
for breaking ties. Let $N>0$ be the number of target ground-truth objects, $K$ the number of
true positives, and $r_l$ the rank, counted from one, of the $l$-th true positive in this
list. The all-point interpolated AP of VOC2010~\cite{voc2010devkit} is then
\begin{equation}
  \mathrm{AP}=\frac{1}{N}\sum_{j=1}^{K}\ \max_{j\le l\le K}\ \frac{l}{r_l}.
  \label{eq:ap}
\end{equation}

\begin{proposition}[Monotone rescoring]\label{prop:ranking}
Fix the candidate boxes, their classes, the filtering decisions, the ground truth, the
ignore labels, and the rule for breaking ties, and let $\phi$ be strictly increasing on the
partner's scores.
\begin{enumerate}[label=(\roman*),leftmargin=*,itemsep=0pt,topsep=2pt]
  \item On the partner's detections alone, $\phi$ leaves non-maximum suppression (NMS),
    matching, recall, and AP unchanged.
  \item Apply $\phi$ to a list merged with the ego's detections after box selection, with
    the evaluation label of every candidate fixed. Then $\phi$ changes only the order between
    detections of different agents.
  \item In the setting of (ii), suppose every true positive comes from the partner, every
    retained detection of the ego is a false positive, and $\phi(s)\le s$. Let $D_l\ge0$
    count the ego's false positives that follow the $l$-th true positive before $\phi$ and
    precede it after $\phi$, both under the fixed rule for ties. Then
    \begin{equation}
      \mathrm{AP}^{\phi}=\frac{1}{N}\sum_{j=1}^{K}\max_{j\le l\le K}\frac{l}{r_l+D_l}
      \ \le\ \mathrm{AP}.
      \label{eq:ranking}
    \end{equation}
\end{enumerate}
\end{proposition}

With the candidates and their labels fixed, lowering the partner's scores keeps recall and
lowers the precision at every true positive that ego false positives overtake
(\cref{fig:theory}c).  Feature fusion can also change the candidates and their
matches, which the proposition does not cover. Our diagnostic therefore keeps each output's
true positives and removes its false positives outside the ego's blind spot, the part of
the partner's camera view with no ego LiDAR point.

\section{Experiments}\label{sec:main}
\begin{table*}[t]
  \centering
  \footnotesize
  \setlength{\tabcolsep}{2.5pt}
  \caption{Test vehicle BEV AP@0.5 (\%) on V2X-Real for five agent pairs, written ego\,$\leftarrow$\,partner
    (vehicle\,$\leftarrow$\,roadside unit).
    L$_\mathrm{P}$, L$_\mathrm{S}$: LiDAR with PointPillars or SECOND;
    Cam$_\mathrm{R50}$, Cam$_\mathrm{B0}$: cameras with LSS on \mbox{ResNet-50} or
    \mbox{EfficientNet-B0} (\cref{tab:agents}). Partner only: vehicles that only the partner sees; Full: the ego's full range;
    Retained: Partner only as a share of \emph{Partner's detector}, range over the pairs. Comm.: mean message
    size per frame. Bold: best among late and feature-level fusion; gray: joint training on
    paired frames of the pair. HEAL's collaboration base, the codebook, and STAMP's protocol model were trained on L$_\mathrm{P}$\,$\leftarrow$\,L$_\mathrm{P}$;
    there, HEAL and Codebook align a freshly initialized partner encoder. \Cref{app:full} gives
    validation, AP@0.7, and parameters.}
  \label{tab:compact}
  \begin{tabular}{@{}llrccccccccccc@{}}
    \toprule
    & & & \multicolumn{4}{c}{Different sensors} & \multicolumn{4}{c}{Same sensor} & \multicolumn{2}{c}{Same detector} & \\
    \cmidrule(lr){4-7}\cmidrule(lr){8-11}\cmidrule(lr){12-13}
    & & & \multicolumn{2}{c}{L$_\mathrm{P}$\,$\leftarrow$\,Cam$_\mathrm{B0}$} & \multicolumn{2}{c}{Cam$_\mathrm{R50}$\,$\leftarrow$\,L$_\mathrm{P}$} & \multicolumn{2}{c}{L$_\mathrm{P}$\,$\leftarrow$\,L$_\mathrm{S}$} & \multicolumn{2}{c}{Cam$_\mathrm{R50}$\,$\leftarrow$\,Cam$_\mathrm{B0}$} & \multicolumn{2}{c}{L$_\mathrm{P}$\,$\leftarrow$\,L$_\mathrm{P}$} & Retained \\
    \cmidrule(lr){4-5}\cmidrule(lr){6-7}\cmidrule(lr){8-9}\cmidrule(lr){10-11}\cmidrule(lr){12-13}
    Type & Method & Comm. & \makecell{Partner\\only} & Full & \makecell{Partner\\only} & Full & \makecell{Partner\\only} & Full & \makecell{Partner\\only} & Full & \makecell{Partner\\only} & Full & (\%) \\
    \midrule
    \TyRef{Reference} & Ego alone & n/a & 0.0 & 69.9 & 0.0 & 2.3 & 0.0 & 69.9 & 0.0 & 2.3 & 0.0 & 69.9 & 0 \\
     & Partner's detector & n/a & 24.5 & 13.3 & 82.5 & 32.0 & 83.0 & 32.5 & 24.5 & 13.3 & 82.5 & 32.0 & 100 \\
    \arrayrulecolor{black!25}\cmidrule(l{0pt}r{0pt}){1-14}\arrayrulecolor{black}
     & NMS merge & 2.1--6.9\,KB & 21.5 & 71.9 & \textbf{80.9} & 36.8 & \textbf{80.8} & \textbf{80.3} & \textbf{22.4} & \textbf{16.4} & \textbf{77.9} & \textbf{80.3} & 88--98 \\
    \TyLate{Late fusion} & Geometry-priority merge & 2.1--6.9\,KB & \textbf{23.3} & \textbf{73.6} & 39.1 & 20.3 & 77.1 & 79.2 & 11.8 & 7.6 & 72.9 & 79.1 & 47--95 \\
     & MAMP & 2.1--6.9\,KB & 13.2 & 72.0 & 68.0 & 30.8 & 72.2 & 80.1 & 19.6 & 13.0 & 71.3 & 79.7 & 54--87 \\
    \arrayrulecolor{black!25}\cmidrule(l{0pt}r{0pt}){1-14}\arrayrulecolor{black}
    \TyMid{Feature-level} & HEAL & 12.4\,MB & 2.0 & 71.4 & 29.6 & \textbf{41.0} & 38.0 & 78.9 & 0.7 & 10.0 & 23.5 & 77.1 & 3--46 \\
    \TyMid{fusion, separate} & Codebook & 127\,KB & 1.2 & 65.2 & 28.1 & 40.5 & 20.5 & 74.1 & 0.5 & 3.7 & 23.3 & 75.8 & 2--34 \\
    \TyMid{training} & STAMP & 5.9\,MB & 0.0 & 66.1 & 0.9 & 1.4 & 0.0 & 68.5 & 0.4 & 1.0 & 0.0 & 68.5 & 0--2 \\
     & CodeAlign & 24.2\,KB & 4.7 & 56.5 & 0.0 & 4.2 & 11.4 & 69.0 & 0.0 & 2.1 & 10.0 & 67.6 & 0--19 \\
    \arrayrulecolor{black!25}\cmidrule(l{0pt}r{0pt}){1-14}\arrayrulecolor{black}
    \TyCo{Joint training} & \Gy{HEAL architecture} & \Gy{12.4\,MB} & \Gy{27.8} & \Gy{75.9} & \Gy{76.4} & \Gy{51.6} & \Gy{79.6} & \Gy{82.5} & \Gy{26.7} & \Gy{18.5} & \Gy{73.5} & \Gy{84.9} & \Gy{89--113} \\
    \bottomrule
  \end{tabular}
\end{table*}

\begin{table}[t]
  \centering
  \footnotesize
  \setlength{\tabcolsep}{2.5pt}
  \caption{Test vehicle AP@0.5 (\%) on the vehicles that both agents see (Both) and on those that only the ego sees (Ego only), for the pairs of \cref{tab:compact} with a LiDAR ego. Bold: best among late and feature-level fusion; gray: joint training on paired frames.}
  \label{tab:subsets}
  \begin{tabular}{@{}lrrrrrr@{}}
    \toprule
    & \multicolumn{2}{c}{L$_\mathrm{P}$\,$\leftarrow$\,Cam$_\mathrm{B0}$} & \multicolumn{2}{c}{L$_\mathrm{P}$\,$\leftarrow$\,L$_\mathrm{S}$} & \multicolumn{2}{c}{L$_\mathrm{P}$\,$\leftarrow$\,L$_\mathrm{P}$} \\
    \cmidrule(lr){2-3}\cmidrule(lr){4-5}\cmidrule(lr){6-7}
    Method & Both & \makecell{Ego\\only} & Both & \makecell{Ego\\only} & Both & \makecell{Ego\\only} \\
    \midrule
    Ego alone & 76.7 & 68.1 & 76.7 & 68.1 & 76.7 & 68.1 \\
    \midrule
    NMS merge & 73.6 & 62.9 & \textbf{92.8} & 64.1 & \textbf{93.4} & 64.7 \\
    Geometry-priority merge & \textbf{78.7} & 63.7 & 89.6 & 62.9 & 89.6 & 63.4 \\
    \midrule
    HEAL & 70.4 & \textbf{69.0} & 75.9 & \textbf{70.3} & 68.8 & \textbf{68.5} \\
    Codebook & 57.9 & 64.9 & 64.0 & 67.1 & 66.8 & 67.2 \\
    STAMP & 69.3 & 67.3 & 71.2 & 67.3 & 69.4 & 66.9 \\
    CodeAlign & 62.2 & 51.9 & 69.5 & 56.8 & 65.5 & 54.7 \\
    \midrule
    \Gy{Joint training} & \Gy{83.3} & \Gy{66.6} & \Gy{90.1} & \Gy{65.7} & \Gy{86.1} & \Gy{71.7} \\
    \bottomrule
  \end{tabular}
\end{table}

\paragraph{Setup.}\label{sec:setup} We use V2X-Real~\cite{v2xreal}. The ego is a vehicle
and the partner a roadside unit, each with a LiDAR and cameras; we test five agent pairs, from different sensors
to the same detector (\cref{tab:compact}). In the running example, the ego has a PointPillars LiDAR; the partner has cameras.

\paragraph{Vehicle groups.} We take an agent's annotations as what it sees
(\cref{tab:splits}). Inside a fixed region of the roadside camera's view (\cref{app:gt}),
only the partner sees 1,443 test vehicles, the \emph{partner-only} vehicles, and both agents
see 4,671; anywhere in the ego's range, only the ego sees 9,811. The 2,873 vehicles that both see outside the region count only in the full range. We score every output in the ego's frame. For each group,
we ignore detections that overlap a vehicle of another group and count the other unmatched
detections in the ego's range as false positives. The share that a method \emph{retains} is its AP on partner-only vehicles
divided by that of the partner's own detector (\emph{Partner's detector}).

\paragraph{Methods.} Late fusion merges the boxes in one of three ways. The NMS
merge~\cite{latefusion} keeps the highest-scoring box among overlapping boxes; the
geometry-priority merge keeps the ego's box where a partner box overlaps it; and
MAMP~\cite{MAMP} calibrates both agents' scores before the merge. Feature-level methods train the partner separately:
HEAL~\cite{HEAL} and Codebook (CodeFilling's codebook~\cite{CodeFilling} on HEAL) align the
partner to a collaboration base, STAMP~\cite{stamp} adapts it to a protocol model, and
CodeAlign~\cite{CodeAlign} translates between codebooks. We train the base and the protocol model on paired frames
of the two PointPillars LiDAR agents. Joint-training references use HEAL's architecture.
We train and test each configuration once, with a fixed seed (\cref{app:setup}).

\paragraph{Full range.} In four of the five pairs, the NMS merge exceeds every separately
trained feature-level method in full-range AP (\cref{tab:compact}). In the fifth, the camera ego with the LiDAR partner, HEAL and Codebook lead by up to
4.2 points. Each finds about 2,400 of the 2,873 vehicles that both agents annotate outside
the region of the roadside camera, where the partner sends no boxes (\cref{app:gt}); the
NMS merge finds 468. Some feature-level
methods fall below the ego alone: STAMP in every pair and CodeAlign in four. Joint training, with paired frames, has the highest full-range AP in every pair. The NMS merge also sends the smallest messages, 2.1--6.9\,KB per
frame, and in the running example it runs as fast as the fastest feature-level method
(\cref{app:latency}). Per pair, the NMS merge
and HEAL differ by at most 6.4 AP points over the full range, against over 50 percentage
points in retained share.

\paragraph{Vehicles that both agents see.} With a LiDAR ego, no separately trained
feature-level method exceeds the ego alone on these vehicles: they reach 57.9--75.9 AP,
against 76.7 (\cref{tab:subsets}). \Cref{sec:conf} traces HEAL's loss on these vehicles to the ranking. With a LiDAR
partner, late fusion adds to the ego here: the NMS merge raises AP to 92.8 and 93.4. With
the camera partner, the geometry-priority merge reaches 78.7, above the ego alone, and the
NMS merge falls to 73.6, below it. For a camera
ego, which detects almost none of these vehicles alone, the NMS merge again exceeds every separately trained feature-level method
(\cref{tab:subsets-full}).

\paragraph{Vehicles that only the partner sees.} The NMS merge retains 88--98\% of the AP of the
partner's own detector in all five pairs, and the separately trained feature-level methods
0--46\%, less than half in every pair (\cref{tab:compact}). The partner's message still carries much of
its contribution before fusion. Decoded alone, without ego features, the four methods' messages in
the running example reach 8.3--18.2 AP, against 24.5 for the partner's own detector; their
fused outputs reach at most 4.7 (\cref{fig:teaser}a). The NMS merge keeps this lead in three further settings. On UrbanIng-V2X, it retains 89\%
and 39\% with the intersection's LiDAR and a second vehicle's cameras, against at most 52\%
and 4\% for these methods (\cref{app:urbaning}). With three neighbors, it reaches 70.0 AP on
the vehicles that only the neighbors see, against at most 57.6 (\cref{app:multi-results}). Under
larger pose errors in the running example, it retains 88--96\%, while
every separately trained feature-level method stays below 5 AP (\cref{app:pose}).

\paragraph{Vehicles that only the ego sees.} Here the partner has almost nothing to add, and
late fusion passes on its false positives. The NMS merge keeps the ego's recall on these vehicles and adds 6--47\% more false positives across the scene than the ego alone (\cref{app:pairs}). With a LiDAR ego, its AP on these vehicles falls from 68.1 to
62.9--64.7 (\cref{tab:subsets}), while HEAL reaches 68.5--70.3; these vehicles then form the largest group, so they narrow the full-range gap.

\paragraph{Joint training keeps the partner's contribution.} With paired frames, HEAL's
architecture retains 89--113\% of the partner's own AP on partner-only vehicles, and with a
LiDAR ego it exceeds the ego alone on the vehicles that both agents see (83.3--90.1 AP;
\cref{tab:compact,tab:subsets}).

\section{Diagnosis}\label{sec:diagnosis}\label{sec:twobytwo}

We test the propositions on the running example and check the main readings on all five
pairs. Late fusion uses the geometry-priority merge, as in \cref{fig:teaser}, which keeps the
partner's scores where the ego has no box. We read the partner's detections at four points
of the data flow (\cref{fig:regimes}c): $C$, the partner's own detector; $S$, its message
decoded alone on the partner's grid; $S_{\mathcal{W}}$, the message decoded after the warp with
the ego's features weighted zero; and $M$, the fused output. We evaluate all
four like the fused output. We follow the partner-only vehicles, on which we can count the partner's
contribution vehicle by vehicle; on the vehicles that both agents
see, the ego's own features cover part of the loss. Only HEAL and Codebook have $S_{\mathcal{W}}$.

\begin{figure*}[t]
  \centering
  \includegraphics[width=\linewidth]{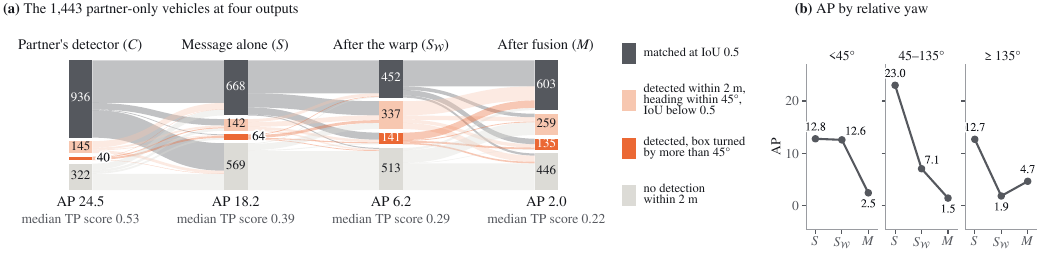}
  \caption{Where the partner's detections are lost (test, LiDAR ego, roadside-camera partner,
    HEAL). \textbf{(a)} Each partner-only vehicle at four outputs, colored by how it is detected;
    ribbons connect the same vehicles between consecutive outputs. Below each output: its AP and the median
    score of its true positives. \textbf{(b)} AP of $S$, $S_{\mathcal{W}}$, and $M$ by the relative yaw of
    the two feature grids.}
  \label{fig:fate}
\end{figure*}

\Cref{fig:fate}a follows the vehicles for HEAL. Decoded alone, the message matches 668 of
them at IoU 0.5, against 936 for the partner's own detector. After the warp, 452 remain
matched, and the vehicles whose box is displaced or turned rise from 206 to 478. Fusion
restores the matches to 603, 64\% of the partner's own count, yet its AP falls to 2.0, 8\% of the
partner's AP. The median score of the matches falls from 0.39 in the message to 0.29 after the
warp and 0.22 after fusion. The warp loses matches; fusion recovers
matches but loses ranking. Both costs recur in the five agent pairs
(\cref{app:cross}). In every pair, each separately trained feature-level method turns more
boxes near $90^\circ$ and ranks more false positives above its median true positive than the
NMS merge: 2--61\% of the boxes turned, against at most 3\%, and 0.3--616 such false positives
per true positive, against at most 1.1. The same holds on UrbanIng-V2X with the
intersection's LiDAR.

\subsection{The coordinate frame}\label{sec:coord}

\paragraph{The warp alone causes most of the loss.} Along $S\to S_{\mathcal{W}}\to M$,
HEAL falls from 18.2 AP to 6.2 at the warp, before any ego feature enters, and to 2.0 at
fusion; the warp accounts for 12.0 of the 16.2 points. Codebook falls
from 8.3 to 1.1 at the warp (\cref{app:diag-warp}). The warp also costs the message on the
vehicles that both agents see: decoded alone, HEAL's message falls from 40.0 to 29.1 AP there,
and Codebook's from 19.9 to 10.6. To test \cref{prop:rho}, we group the test frames by
relative yaw (\cref{fig:fate}b). Below $45^\circ$, the warp leaves HEAL's
message intact: 12.8 and 12.6 AP, 119 and 123 matched vehicles. Between $45^\circ$ and
$135^\circ$, AP falls from 23.0 to 7.1, and the vehicles with a box turned by more than
$45^\circ$ rise from 42 to 122. Above $135^\circ$, AP falls from 12.7 to 1.9 while the
vehicles with a turned box change little (19 and 16). In this range, the vehicles whose box keeps its heading and misses
IoU 0.5 rise from 37 to 179, as the center error of \cref{eq:warperr} predicts.

\begin{table}[t]
  \centering
  \footnotesize
  \setlength{\tabcolsep}{3pt}
  \caption{Joint and separate training with HEAL's architecture and the LiDAR ego (test). $S$, $M$: AP@0.5 on partner-only vehicles of the message decoded alone and of the fused output; the share of the partner's own AP that $M$ retains; median heading and center errors of the fused detections associated with partner-only vehicles (\cref{app:readouts}). Gray: joint training on paired frames. Turn corrector (\cref{sec:coord,app:corrector}): its $S$ decodes the corrected features alone.}
  \label{tab:regimes}
  \begin{tabular}{@{}lrrrrr@{}}
    \toprule
    Training & $S$ & $M$ & \makecell[r]{Retained\\(\%)} & \makecell[r]{Heading\\error ($^\circ$)} & \makecell[r]{Center\\error (m)} \\
    \midrule
    \multicolumn{6}{@{}l}{\emph{Roadside LiDAR (PointPillars); partner's detector 82.5}} \\
    \quad Separate & 63.2 & 23.5 & 28 & 10.7 & 0.49 \\
    \quad \Gy{Joint} & \Gy{16.3} & \Gy{73.5} & \Gy{89} & \Gy{2.5} & \Gy{0.28} \\
    \midrule
    \multicolumn{6}{@{}l}{\emph{Roadside cameras; partner's detector 24.5}} \\
    \quad Separate & 18.2 & 2.0 & 8 & 6.1 & 0.65 \\
    \quad Separate + turn corrector & 16.9 & 3.6 & 15 & 4.2 & 0.58 \\
    \quad \Gy{Joint} & \Gy{3.6} & \Gy{27.8} & \Gy{113} & \Gy{1.7} & \Gy{0.43} \\
    \bottomrule
  \end{tabular}
\end{table}

\paragraph{Joint training reduces the errors after the warp.} \Cref{tab:regimes} tests \cref{prop:nonid} with the two regimes
on one architecture. With the LiDAR partner, the
two regimes share the sensor, the backbone, the fusion network, and the head; only the
training of the roadside encoder differs. With the LiDAR and the camera partner, separate
training retains 28\% and 8\% of the partner's own AP, and joint training 89\% and 113\%, with
lower heading and center errors. Each regime makes the
features readable where it computes its loss: on the partner's grid, the separately trained messages are far stronger, and the order reverses after fusion.

\paragraph{The partner's own frames can supervise the conversion.} A turn by a multiple
of $90^\circ$ maps grid cells onto grid cells exactly, so the partner's own frames, turned with
their labels, can supervise the conversion at these poses. We train a small corrector at the
ego on them: the ego turns the received message by the multiple of $90^\circ$ nearest the
relative yaw, corrects it with two $1\times1$ convolutions for that turn, and warps it by the
remaining yaw (\cref{app:corrector}). Among the partner-only
vehicles with a fused detection within 2\,m, the share turned by more than $45^\circ$ falls
from 18\% to 6\% near $90^\circ$ and from 12\% to 6\% near $180^\circ$, close to joint
training (4\% and 3\%). The retained share rises only from 8\% to 15\%
(\cref{tab:regimes}), close to the 14\% that HEAL retains below $45^\circ$ (2.5 of the partner's 17.6 AP there),
where the warp changes little. Most of the loss remains after the correction.

\subsection{Detection scores}\label{sec:conf}

\begin{figure}[t]
  \centering
  \includegraphics[width=\linewidth]{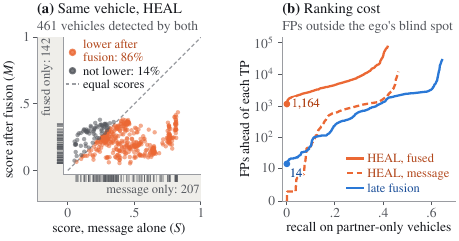}
  \caption{Ranking on partner-only vehicles (test, running example, HEAL, IoU 0.5). \textbf{(a)} Scores of the true positives on each vehicle in the message decoded
    alone ($S$) and after fusion ($M$); gray bands: vehicles that only one output detects, with
    a tick at the score. \textbf{(b)} False positives outside the ego's blind spot ranked
    ahead of each true positive, on a log scale of one plus the count.}
  \label{fig:ranking}
\end{figure}

\paragraph{True positives sink below false positives elsewhere.} The warp does not explain
the whole loss. Below $45^\circ$ of relative yaw, HEAL's fused output matches 139 of the 172
partner-only vehicles, more than its message alone (119), yet reaches 2.5 AP against the
message's 12.8. \Cref{prop:ranking} explains this pattern if fusion lowers the partner's scores
relative to the ego's. Fused outputs give the true positives on partner-only vehicles a median score of 0.22 for
HEAL, 0.21 for Codebook, and 0.06 for STAMP, against 0.53 under late fusion, which keeps the
partner's scores (\cref{app:diag-scores}). Of the 461 vehicles that both $S$ and $M$ of HEAL
detect, 86\% receive a lower score after fusion (\cref{fig:ranking}a). False positives elsewhere then rank above these true positives (\cref{fig:teaser}c). Outside the ego's blind spot, 1,164 false positives of
HEAL's fused output rank above its first true positive, against 14 under late fusion
(\cref{fig:ranking}b). On the vehicles that both agents see, HEAL's fused output likewise finds
more vehicles than the ego alone (recall 86.5\% against 85.1\%) yet reaches lower AP (70.4 against 76.7).

\paragraph{Removing these false positives restores much of the AP.} A diagnostic removes
each output's false positives outside the ego's blind spot. HEAL rises from 2.0 to 22.7 AP and Codebook from 1.2 to 13.9. The removal also raises late
fusion and the partner's own detector, both to 44.0, since AP on partner-only vehicles counts every
false positive in the ego's range. Against this
reference, HEAL retains 52\% and Codebook 32\%, up from 8\% and 5\%.

\paragraph{Calibration does not repair the ranking.} A calibration of the partner's scores
keeps their order (\cref{prop:ranking}), so it moves the partner's true positives together
with its false positives. Platt scaling of the partner's scores in late fusion lowers AP from
23.3 to 10.0 (\cref{app:diag-scores}), and MAMP~\cite{MAMP} stays below the uncalibrated NMS
merge on partner-only vehicles in every pair (\cref{tab:compact}).

\section{Limitations and Conclusion}\label{sec:conclusion}

\paragraph{Limitations.} We take the relative pose as given and use synchronized frames. The
analysis of the warp covers anchor-based heads.
Late fusion has its own limit: with several neighbors, it carries every neighbor's false
positives and falls below a single neighbor's detector on the vehicles that only this neighbor
sees (\cref{app:multi-results}).

\paragraph{Conclusion.} Without paired data, boxes carry the partner's contribution to the
ego, and features lose much of it: on the vehicles that only the partner sees in every pair, and
on the vehicles that both agents see when the ego has a LiDAR. The features lose it where the ego warps and rescores them,
two steps that no loss covers when the partner trains on its own data. A correction of the
warp, trained on the partner's own frames, recovers little AP while nothing trains the
rescoring. A method that integrates a partner with its own data alone should at least
match late fusion over the full range and on the vehicles that the partner sees.
Evaluations should report AP on these vehicles next to full-range AP.

\section*{Impact Statement}
This paper presents work whose goal is to advance the field of Machine Learning. There are many
potential societal consequences of our work, none which we feel must be specifically highlighted
here.

\section*{AI Use Statement}
Large language model (LLM) assistants took part in every stage of this work. They proposed the
study design and the analyses, wrote the code for data processing, training, and evaluation, ran
the experiments, searched the literature, drew the figures, wrote and revised the text, and read
drafts as simulated reviewers. Before each experiment, one assistant reviewed the code that
another had written and tested it against independently computed ground truth. Scripts generate
every table of results from the stored outputs. The authors discussed the high-level questions
with the assistants, decided on the study design, the datasets, and the presentation, and
reviewed the drafts and figures. The authors take full responsibility for the content of the
paper.

\bibliography{references}

\begin{thebibliography}{74}
\providecommand{\natexlab}[1]{#1}
\providecommand{\url}[1]{\texttt{#1}}
\expandafter\ifx\csname urlstyle\endcsname\relax
  \providecommand{\doi}[1]{doi: #1}\else
  \providecommand{\doi}{doi: \begingroup \urlstyle{rm}\Url}\fi

\bibitem[Bae \& Ahn(2026)Bae and Ahn]{alf2026}
Bae, H. and Ahn, H.
\newblock Adaptation-free heterogeneous collaborative perception with unseen
  agent configurations.
\newblock \emph{arXiv preprint arXiv:2605.26642}, 2026.

\bibitem[Bodla et~al.(2017)Bodla, Singh, Chellappa, and
  Davis]{bodla2017softnms}
Bodla, N., Singh, B., Chellappa, R., and Davis, L.~S.
\newblock {Soft-NMS} -- improving object detection with one line of code.
\newblock In \emph{IEEE International Conference on Computer Vision (ICCV)},
  pp.\  5562--5570, 2017.

\bibitem[{Chandra Sekaran} et~al.(2025){Chandra Sekaran}, Geisler,
  R{\"o}{\ss}le, Mohan, Cremers, Utschick, Botsch, Huber, and
  Sch{\"o}n]{urbaningv2x2025}
{Chandra Sekaran}, K., Geisler, M., R{\"o}{\ss}le, D., Mohan, A., Cremers, D.,
  Utschick, W., Botsch, M., Huber, W., and Sch{\"o}n, T.
\newblock {UrbanIng-V2X}: A large-scale multi-vehicle, multi-infrastructure
  dataset across multiple intersections for cooperative perception.
\newblock In \emph{Advances in Neural Information Processing Systems},
  volume~38, 2025.
\newblock \doi{10.52202/085713-4130}.
\newblock URL
  \url{https://proceedings.neurips.cc/paper_files/paper/2025/hash/b362b851b53e09e203566214f26435dc-Abstract-Datasets_and_Benchmarks_Track.html}.

\bibitem[Chen et~al.(2019{\natexlab{a}})Chen, Ma, Tang, Guo, Yang, and
  Fu]{Fcooper}
Chen, Q., Ma, X., Tang, S., Guo, J., Yang, Q., and Fu, S.
\newblock {F-Cooper}: Feature based cooperative perception for autonomous
  vehicle edge computing system using {3D} point clouds.
\newblock In \emph{Proceedings of the 4th ACM/IEEE Symposium on Edge
  Computing}, pp.\  88--100, 2019{\natexlab{a}}.
\newblock \doi{10.1145/3318216.3363300}.

\bibitem[Chen et~al.(2019{\natexlab{b}})Chen, Tang, Yang, and Fu]{early1}
Chen, Q., Tang, S., Yang, Q., and Fu, S.
\newblock Cooper: Cooperative perception for connected autonomous vehicles
  based on 3d point clouds.
\newblock In \emph{2019 IEEE 39th International Conference on Distributed
  Computing Systems (ICDCS)}, pp.\  514--524. IEEE, 2019{\natexlab{b}}.

\bibitem[Chen et~al.(2022)Chen, Shi, Ye, Mertz, Ramanan, and
  Kong]{chen2022proben}
Chen, Y.-T., Shi, J., Ye, Z., Mertz, C., Ramanan, D., and Kong, S.
\newblock Multimodal object detection via probabilistic ensembling.
\newblock In \emph{European Conference on Computer Vision (ECCV)}, pp.\
  139--158, 2022.

\bibitem[Chen et~al.(2023)Chen, Shi, and Jia]{TransIFF}
Chen, Z., Shi, Y., and Jia, J.
\newblock Transiff: An instance-level feature fusion framework for
  vehicle-infrastructure cooperative 3d detection with transformers.
\newblock In \emph{Proceedings of the IEEE/CVF International Conference on
  Computer Vision}, pp.\  18205--18214, 2023.

\bibitem[Cohen \& Welling(2017)Cohen and Welling]{steerablecnn}
Cohen, T.~S. and Welling, M.
\newblock Steerable {CNNs}.
\newblock In \emph{International Conference on Learning Representations}, 2017.

\bibitem[Du et~al.(2025)Du, Qu, Wang, Zhang, Zhu, Mao, Lu, Lin, and
  Chen]{du2025rcpbench}
Du, S., Qu, S., Wang, T., Zhang, X., Zhu, Y., Mao, J., Lu, F., Lin, Q., and
  Chen, G.
\newblock {RCP-Bench}: Benchmarking robustness for collaborative perception
  under diverse corruptions.
\newblock In \emph{2025 IEEE/CVF Conference on Computer Vision and Pattern
  Recognition (CVPR)}, pp.\  11908--11918. IEEE, 2025.
\newblock \doi{10.1109/CVPR52734.2025.01112}.

\bibitem[Everingham \& Winn(2010)Everingham and Winn]{voc2010devkit}
Everingham, M. and Winn, J.
\newblock The {PASCAL} visual object classes challenge 2010 ({VOC2010})
  development kit, 2010.

\bibitem[Gao et~al.(2025)Gao, Xu, Li, Wang, Fan, and Tu]{stamp}
Gao, X., Xu, R., Li, J., Wang, Z., Fan, Z., and Tu, Z.
\newblock {STAMP}: Scalable task- and model-agnostic collaborative perception.
\newblock In \emph{International Conference on Learning Representations}, 2025.
\newblock URL \url{https://openreview.net/forum?id=8NdNniulYE}.

\bibitem[Guo et~al.(2017)Guo, Pleiss, Sun, and Weinberger]{guo2017calibration}
Guo, C., Pleiss, G., Sun, Y., and Weinberger, K.~Q.
\newblock On calibration of modern neural networks.
\newblock In \emph{International Conference on Machine Learning}, pp.\
  1321--1330, 2017.

\bibitem[Hao et~al.(2026)Hao, Ni, Sun, Wan, Wu, Xiang, Song, and Lv]{cerf2026}
Hao, J., Ni, Z., Sun, L., Wan, Y., Wu, Y., Xiang, T., Song, H., and Lv, P.
\newblock {CERF}: Communication-efficient and retraining-free collaborative
  perception.
\newblock In \emph{IEEE International Conference on Acoustics, Speech and
  Signal Processing (ICASSP)}, 2026.

\bibitem[He et~al.(2016)He, Zhang, Ren, and Sun]{ResNet}
He, K., Zhang, X., Ren, S., and Sun, J.
\newblock Deep residual learning for image recognition.
\newblock In \emph{Proceedings of the IEEE conference on computer vision and
  pattern recognition}, pp.\  770--778, 2016.

\bibitem[Hu et~al.(2022)Hu, Fang, Lei, Zhong, and Chen]{where2comm}
Hu, Y., Fang, S., Lei, Z., Zhong, Y., and Chen, S.
\newblock {Where2comm}: Communication-efficient collaborative perception via
  spatial confidence maps.
\newblock \emph{Advances in Neural Information Processing Systems},
  35:\penalty0 4874--4886, 2022.
\newblock \doi{10.52202/068431-0352}.

\bibitem[Hu et~al.(2023)Hu, Lu, Xu, Xie, Chen, and Wang]{CoCa3D}
Hu, Y., Lu, Y., Xu, R., Xie, W., Chen, S., and Wang, Y.
\newblock Collaboration helps camera overtake lidar in 3d detection.
\newblock In \emph{Proceedings of the IEEE/CVF Conference on Computer Vision
  and Pattern Recognition (CVPR)}, pp.\  9243--9252, June 2023.

\bibitem[Hu et~al.(2024)Hu, Peng, Liu, Ge, Liu, and Chen]{CodeFilling}
Hu, Y., Peng, J., Liu, S., Ge, J., Liu, S., and Chen, S.
\newblock Communication-efficient collaborative perception via information
  filling with codebook.
\newblock In \emph{Proceedings of the IEEE/CVF Conference on Computer Vision
  and Pattern Recognition}, pp.\  15481--15490, 2024.

\bibitem[Huang et~al.(2025)Huang, Liu, Zhou, Nguyen, Azghadi, Xia, Han, and
  Sun]{collaborative-survey3}
Huang, T., Liu, J., Zhou, X., Nguyen, D.~C., Azghadi, M.~R., Xia, Y., Han,
  Q.-L., and Sun, S.
\newblock Vehicle-to-everything cooperative perception for autonomous driving.
\newblock \emph{Proceedings of the IEEE}, 2025.

\bibitem[Huang et~al.(2024)Huang, Wang, Wang, Li, Li, and Wang]{ROCO}
Huang, Z., Wang, S., Wang, Y., Li, W., Li, D., and Wang, L.
\newblock Roco: Robust cooperative perception by iterative object matching and
  pose adjustment.
\newblock In \emph{Proceedings of the 32nd ACM International Conference on
  Multimedia}, pp.\  7833--7842, 2024.
\newblock \doi{10.1145/3664647.3680559}.

\bibitem[Jiang et~al.(2018)Jiang, Luo, Mao, Xiao, and Jiang]{IoUNet}
Jiang, B., Luo, R., Mao, J., Xiao, T., and Jiang, Y.
\newblock Acquisition of localization confidence for accurate object detection.
\newblock In \emph{Proceedings of the European Conference on Computer Vision
  (ECCV)}, pp.\  784--799, 2018.

\bibitem[Lang et~al.(2019)Lang, Vora, Caesar, Zhou, Yang, and
  Beijbom]{PointPillars}
Lang, A.~H., Vora, S., Caesar, H., Zhou, L., Yang, J., and Beijbom, O.
\newblock Pointpillars: Fast encoders for object detection from point clouds.
\newblock In \emph{Proceedings of the IEEE/CVF Conference on Computer Vision
  and Pattern Recognition (CVPR)}, pp.\  12697--12705, June 2019.

\bibitem[Lei et~al.(2022)Lei, Ren, Hu, Zhang, and Chen]{SyncNet}
Lei, Z., Ren, S., Hu, Y., Zhang, W., and Chen, S.
\newblock Latency-aware collaborative perception.
\newblock In \emph{Computer Vision – ECCV 2022: 17th European Conference, Tel
  Aviv, Israel, October 23–27, 2022, Proceedings, Part XXXII}, pp.\
  316–332, Berlin, Heidelberg, 2022. Springer-Verlag.
\newblock ISBN 978-3-031-19823-6.
\newblock \doi{10.1007/978-3-031-19824-3_19}.
\newblock URL \url{https://doi.org/10.1007/978-3-031-19824-3_19}.

\bibitem[Li et~al.(2024{\natexlab{a}})Li, Xu, Liu, Li, Zou, Ma, and
  Yu]{cooperative-development4}
Li, J., Xu, R., Liu, X., Li, B., Zou, Q., Ma, J., and Yu, H.
\newblock S2r-vit for multi-agent cooperative perception: Bridging the gap from
  simulation to reality.
\newblock In \emph{2024 IEEE International Conference on Robotics and
  Automation (ICRA)}, pp.\  16374--16380. IEEE, 2024{\natexlab{a}}.

\bibitem[Li et~al.(2024{\natexlab{b}})Li, Yin, Li, Xu, Yang, and Shen]{DI-V2X}
Li, X., Yin, J., Li, W., Xu, C., Yang, R., and Shen, J.
\newblock {DI-V2X}: Learning domain-invariant representation for
  vehicle-infrastructure collaborative {3D} object detection.
\newblock \emph{Proceedings of the AAAI Conference on Artificial Intelligence},
  38\penalty0 (4):\penalty0 3208--3215, 2024{\natexlab{b}}.
\newblock \doi{10.1609/aaai.v38i4.28105}.

\bibitem[Li et~al.(2021)Li, Ren, Wu, Chen, Feng, and Zhang]{disconet}
Li, Y., Ren, S., Wu, P., Chen, S., Feng, C., and Zhang, W.
\newblock Learning distilled collaboration graph for multi-agent perception.
\newblock \emph{Advances in Neural Information Processing Systems},
  34:\penalty0 29541--29552, 2021.
\newblock URL
  \url{https://proceedings.neurips.cc/paper_files/paper/2021/hash/f702defbc67edb455949f46babab0c18-Abstract.html}.

\bibitem[Li et~al.(2022)Li, Ma, An, Wang, Zhong, Chen, and Feng]{V2XSim}
Li, Y., Ma, D., An, Z., Wang, Z., Zhong, Y., Chen, S., and Feng, C.
\newblock {V2X-Sim}: Multi-agent collaborative perception dataset and benchmark
  for autonomous driving.
\newblock \emph{IEEE Robotics and Automation Letters}, 7\penalty0 (4):\penalty0
  10914--10921, 2022.

\bibitem[Liu et~al.(2026)Liu, Chao, and Chen]{CodeAlign}
Liu, C., Chao, Z., and Chen, S.
\newblock Linking modality isolation in heterogeneous collaborative perception.
\newblock In \emph{Proceedings of the IEEE/CVF Conference on Computer Vision
  and Pattern Recognition (CVPR)}, pp.\  39765--39774, 2026.

\bibitem[Liu et~al.(2019)Liu, Ren, Jain, Murad, Gruteser, and Bai]{late1}
Liu, H., Ren, P., Jain, S., Murad, M., Gruteser, M., and Bai, F.
\newblock Fusioneye: Perception sharing for connected vehicles and its
  bandwidth-accuracy trade-offs.
\newblock In \emph{2019 16th Annual IEEE International Conference on Sensing,
  Communication, and Networking (SECON)}, pp.\  1--9. IEEE, 2019.

\bibitem[Liu et~al.(2020)Liu, Tian, Glaser, and Kira]{when2comm}
Liu, Y.-C., Tian, J., Glaser, N., and Kira, Z.
\newblock When2com: Multi-agent perception via communication graph grouping.
\newblock In \emph{Proceedings of the IEEE/CVF Conference on computer vision
  and pattern recognition}, pp.\  4106--4115, 2020.

\bibitem[Lu et~al.(2025)Lu, Xiao, Zhang, Zhou, Xiang, Shan, and Liu]{PLDA}
Lu, B., Xiao, X., Zhang, C., Zhou, Y., Xiang, Z., Shan, H., and Liu, E.
\newblock Privacy-preserving {V2X} collaborative perception integrating unknown
  collaborators.
\newblock \emph{Proceedings of the AAAI Conference on Artificial Intelligence},
  39\penalty0 (6):\penalty0 5802--5810, 2025.
\newblock \doi{10.1609/aaai.v39i6.32619}.

\bibitem[Lu et~al.(2023)Lu, Li, Liu, Dianati, Feng, Chen, and Wang]{Coalign}
Lu, Y., Li, Q., Liu, B., Dianati, M., Feng, C., Chen, S., and Wang, Y.
\newblock Robust collaborative {3D} object detection in presence of pose
  errors.
\newblock In \emph{2023 IEEE International Conference on Robotics and
  Automation (ICRA)}, pp.\  4812--4818. IEEE, 2023.
\newblock \doi{10.1109/ICRA48891.2023.10160546}.

\bibitem[Lu et~al.(2024)Lu, Hu, Zhong, Wang, Wang, and Chen]{HEAL}
Lu, Y., Hu, Y., Zhong, Y., Wang, D., Wang, Y., and Chen, S.
\newblock An extensible framework for open heterogeneous collaborative
  perception.
\newblock In \emph{International Conference on Learning Representations}, 2024.
\newblock URL
  \url{https://proceedings.iclr.cc/paper_files/paper/2024/file/c247c31884eda37a48330b9df5adb174-Paper-Conference.pdf}.

\bibitem[Luo et~al.(2024)Luo, Yuan, Luo, Xia, Yang, and Li]{PnPDA}
Luo, T., Yuan, Q., Luo, G., Xia, Y., Yang, Y., and Li, J.
\newblock Plug and play: A representation enhanced domain adapter for
  collaborative perception.
\newblock In \emph{Computer Vision -- ECCV 2024}, volume 15139 of \emph{Lecture
  Notes in Computer Science}, pp.\  287--303. Springer Nature Switzerland,
  2024.
\newblock \doi{10.1007/978-3-031-73004-7_17}.

\bibitem[Ma et~al.(2024)Ma, Lu, Cui, Zhao, Cao, Ye, and Wang]{ma2024macp}
Ma, Y., Lu, J., Cui, C., Zhao, S., Cao, X., Ye, W., and Wang, Z.
\newblock {MACP}: Efficient model adaptation for cooperative perception.
\newblock In \emph{IEEE/CVF Winter Conference on Applications of Computer
  Vision (WACV)}, pp.\  3361--3370, 2024.

\bibitem[Philion \& Fidler(2020)Philion and Fidler]{LSS}
Philion, J. and Fidler, S.
\newblock Lift, splat, shoot: Encoding images from arbitrary camera rigs by
  implicitly unprojecting to 3d.
\newblock In \emph{European Conference on Computer Vision}, 2020.

\bibitem[Platt(2000)]{platt1999probabilistic}
Platt, J.~C.
\newblock Probabilities for {SV} machines.
\newblock In Smola, A.~J., Bartlett, P., Sch{\"o}lkopf, B., and Schuurmans, D.
  (eds.), \emph{Advances in Large-Margin Classifiers}, pp.\  61--74. MIT Press,
  2000.

\bibitem[Rauch et~al.(2012)Rauch, Klanner, Rasshofer, and
  Dietmayer]{latefusion}
Rauch, A., Klanner, F., Rasshofer, R., and Dietmayer, K.
\newblock {Car2X}-based perception in a high-level fusion architecture for
  cooperative perception systems.
\newblock In \emph{IEEE Intelligent Vehicles Symposium (IV)}, pp.\  270--275,
  2012.
\newblock \doi{10.1109/IVS.2012.6232130}.
\newblock URL \url{https://doi.org/10.1109/IVS.2012.6232130}.

\bibitem[Shao et~al.(2024)Shao, Luo, Yuan, Chen, Liu, Gong, and Li]{Hetecooper}
Shao, C., Luo, G., Yuan, Q., Chen, Y., Liu, Y., Gong, K., and Li, J.
\newblock {Hetecooper}: Feature collaboration graph for heterogeneous
  collaborative perception.
\newblock In \emph{Computer Vision -- ECCV 2024}, volume 15112 of \emph{Lecture
  Notes in Computer Science}, pp.\  162--178. Springer Nature Switzerland,
  2024.
\newblock \doi{10.1007/978-3-031-72949-2_10}.

\bibitem[Shao et~al.(2025)Shao, Yuan, Luo, Hu, Wang, Liu, Pan, Chen, and
  Li]{congzhangnegocollab}
Shao, C., Yuan, Q., Luo, G., Hu, Y., Wang, D., Liu, Y., Pan, R., Chen, B., and
  Li, J.
\newblock Negocollab: A common representation negotiation approach for
  heterogeneous collaborative perception.
\newblock In \emph{The Thirty-ninth Annual Conference on Neural Information
  Processing Systems}, 2025.

\bibitem[Si et~al.(2025)Si, Javanmardi, and Tsukada]{PHCP}
Si, H., Javanmardi, E., and Tsukada, M.
\newblock You share beliefs, i adapt: Progressive heterogeneous collaborative
  perception.
\newblock In \emph{Proceedings of the IEEE/CVF International Conference on
  Computer Vision}, pp.\  27521--27530, 2025.

\bibitem[Solovyev et~al.(2021)Solovyev, Wang, and Gabruseva]{solovyev2021wbf}
Solovyev, R., Wang, W., and Gabruseva, T.
\newblock Weighted boxes fusion: Ensembling boxes from different object
  detection models.
\newblock \emph{Image and Vision Computing}, 107:\penalty0 104117, 2021.

\bibitem[Song et~al.(2025)Song, Yang, Wen, and Li]{Traf-align}
Song, Z., Yang, L., Wen, F., and Li, J.
\newblock {TraF-Align}: Trajectory-aware feature alignment for asynchronous
  multi-agent perception.
\newblock In \emph{Proceedings of the Computer Vision and Pattern Recognition
  Conference}, pp.\  12048--12057, 2025.

\bibitem[Su et~al.(2023)Su, Li, He, Han, Feng, Ding, and
  Miao]{su2023uncertainty}
Su, S., Li, Y., He, S., Han, S., Feng, C., Ding, C., and Miao, F.
\newblock Uncertainty quantification of collaborative detection for
  self-driving.
\newblock In \emph{IEEE International Conference on Robotics and Automation
  (ICRA)}, pp.\  5588--5594, 2023.

\bibitem[Tan \& Le(2019)Tan and Le]{efficientnet}
Tan, M. and Le, Q.
\newblock Efficientnet: Rethinking model scaling for convolutional neural
  networks.
\newblock In \emph{International conference on machine learning}, pp.\
  6105--6114. PMLR, 2019.

\bibitem[Vadivelu et~al.(2021)Vadivelu, Ren, Tu, Wang, and
  Urtasun]{localizationproblem}
Vadivelu, N., Ren, M., Tu, J., Wang, J., and Urtasun, R.
\newblock Learning to communicate and correct pose errors.
\newblock In \emph{Conference on Robot Learning}, pp.\  1195--1210. PMLR, 2021.

\bibitem[Wang et~al.(2021)Wang, Shelhamer, Liu, Olshausen, and Darrell]{Tent}
Wang, D., Shelhamer, E., Liu, S., Olshausen, B., and Darrell, T.
\newblock Tent: Fully test-time adaptation by entropy minimization.
\newblock In \emph{International Conference on Learning Representations}, 2021.

\bibitem[Wang et~al.(2020)Wang, Manivasagam, Liang, Yang, Zeng, and
  Urtasun]{v2vnet}
Wang, T.-H., Manivasagam, S., Liang, M., Yang, B., Zeng, W., and Urtasun, R.
\newblock {V2VNet}: Vehicle-to-vehicle communication for joint perception and
  prediction.
\newblock In \emph{Computer Vision -- ECCV 2020}, pp.\  605--621. Springer,
  2020.
\newblock \doi{10.1007/978-3-030-58536-5_36}.

\bibitem[Wang et~al.(2026)Wang, Xu, and Tan]{wang2026gtspace}
Wang, W., Xu, H., and Tan, G.
\newblock {GT-Space}: Enhancing heterogeneous collaborative perception with
  ground truth feature space.
\newblock In \emph{International Conference on Learning Representations}, 2026.

\bibitem[Wei et~al.(2025{\natexlab{a}})Wei, Qin, Zimmer, Wu, and
  Barth]{HeCoFuse}
Wei, C., Qin, Z., Zimmer, W., Wu, G., and Barth, M.~J.
\newblock {HeCoFuse}: Cross-modal complementary {V2X} cooperative perception
  with heterogeneous sensors.
\newblock In \emph{2025 IEEE 28th International Conference on Intelligent
  Transportation Systems (ITSC)}, pp.\  1214--1221. IEEE, 2025{\natexlab{a}}.
\newblock \doi{10.1109/ITSC60802.2025.11423237}.

\bibitem[Wei et~al.(2025{\natexlab{b}})Wei, Dai, Li, Liu, and
  Wu]{wei2025copeft}
Wei, Q., Dai, P., Li, W., Liu, B., and Wu, X.
\newblock {CoPEFT}: Fast adaptation framework for multi-agent collaborative
  perception with parameter-efficient fine-tuning.
\newblock In \emph{Proceedings of the AAAI Conference on Artificial
  Intelligence}, volume~39, pp.\  23351--23359, 2025{\natexlab{b}}.

\bibitem[Wei et~al.(2023)Wei, Wei, Hu, Lu, Zhong, Chen, and Zhang]{CoBEVFlow}
Wei, S., Wei, Y., Hu, Y., Lu, Y., Zhong, Y., Chen, S., and Zhang, Y.
\newblock Asynchrony-robust collaborative perception via bird's eye view flow.
\newblock \emph{Advances in Neural Information Processing Systems},
  36:\penalty0 28462--28477, 2023.

\bibitem[Weiler \& Cesa(2019)Weiler and Cesa]{e2cnn}
Weiler, M. and Cesa, G.
\newblock General {E}(2)-equivariant steerable {CNNs}.
\newblock In \emph{Advances in Neural Information Processing Systems},
  volume~32, pp.\  14334--14345, 2019.

\bibitem[Xia et~al.(2025)Xia, Yuan, Luo, Fu, Li, Zhu, Luo, Chen, and
  Li]{PolyInter}
Xia, Y., Yuan, Q., Luo, G., Fu, X., Li, Y., Zhu, X., Luo, T., Chen, S., and Li,
  J.
\newblock One is plenty: A polymorphic feature interpreter for immutable
  heterogeneous collaborative perception.
\newblock In \emph{Proceedings of the Computer Vision and Pattern Recognition
  Conference}, pp.\  1592--1601, 2025.

\bibitem[Xiang et~al.(2023)Xiang, Xu, and Ma]{HM-VIT}
Xiang, H., Xu, R., and Ma, J.
\newblock Hm-vit: Hetero-modal vehicle-to-vehicle cooperative perception with
  vision transformer.
\newblock In \emph{Proceedings of the IEEE/CVF International Conference on
  Computer Vision}, pp.\  284--295, 2023.

\bibitem[Xiang et~al.(2024)Xiang, Zheng, Xia, Xu, Gao, Zhou, Han, Ji, Li, Meng,
  Jin, Lei, Ma, He, Ma, Yuan, Zhao, and Ma]{v2xreal}
Xiang, H., Zheng, Z., Xia, X., Xu, R., Gao, L., Zhou, Z., Han, X., Ji, X., Li,
  M., Meng, Z., Jin, L., Lei, M., Ma, Z., He, Z., Ma, H., Yuan, Y., Zhao, Y.,
  and Ma, J.
\newblock {V2X-Real}: A large-scale dataset for vehicle-to-everything
  cooperative perception.
\newblock In \emph{European Conference on Computer Vision}, pp.\  455--470.
  Springer, 2024.

\bibitem[Xu et~al.(2022{\natexlab{a}})Xu, Xiang, Tu, Xia, Yang, and
  Ma]{v2x-vit}
Xu, R., Xiang, H., Tu, Z., Xia, X., Yang, M.-H., and Ma, J.
\newblock {V2X-ViT}: Vehicle-to-everything cooperative perception with vision
  transformer.
\newblock In \emph{Computer Vision -- ECCV 2022}, pp.\  107--124,
  2022{\natexlab{a}}.
\newblock \doi{10.1007/978-3-031-19842-7_7}.

\bibitem[Xu et~al.(2022{\natexlab{b}})Xu, Xiang, Xia, Han, Li, and Ma]{OPV2V}
Xu, R., Xiang, H., Xia, X., Han, X., Li, J., and Ma, J.
\newblock {OPV2V}: An open benchmark dataset and fusion pipeline for perception
  with vehicle-to-vehicle communication.
\newblock In \emph{2022 International Conference on Robotics and Automation
  (ICRA)}, pp.\  2583--2589. IEEE, 2022{\natexlab{b}}.
\newblock \doi{10.1109/ICRA46639.2022.9812038}.

\bibitem[Xu et~al.(2023{\natexlab{a}})Xu, Chen, Xiang, Xia, Liu, and Ma]{MAMP}
Xu, R., Chen, W., Xiang, H., Xia, X., Liu, L., and Ma, J.
\newblock Model-agnostic multi-agent perception framework.
\newblock In \emph{IEEE International Conference on Robotics and Automation
  (ICRA)}, pp.\  1471--1478, 2023{\natexlab{a}}.
\newblock \doi{10.1109/ICRA48891.2023.10161460}.

\bibitem[Xu et~al.(2023{\natexlab{b}})Xu, Li, Dong, Yu, and Ma]{MPDA}
Xu, R., Li, J., Dong, X., Yu, H., and Ma, J.
\newblock Bridging the domain gap for multi-agent perception.
\newblock In \emph{2023 IEEE International Conference on Robotics and
  Automation (ICRA)}, pp.\  6035--6042. IEEE, 2023{\natexlab{b}}.
\newblock \doi{10.1109/ICRA48891.2023.10160871}.

\bibitem[Xu et~al.(2023{\natexlab{c}})Xu, Tu, Xiang, Shao, Zhou, and
  Ma]{CoBEVT}
Xu, R., Tu, Z., Xiang, H., Shao, W., Zhou, B., and Ma, J.
\newblock {CoBEVT}: Cooperative bird's eye view semantic segmentation with
  sparse transformers.
\newblock In \emph{Proceedings of The 6th Conference on Robot Learning}, volume
  205 of \emph{Proceedings of Machine Learning Research}, pp.\  989--1000.
  PMLR, 2023{\natexlab{c}}.
\newblock URL \url{https://proceedings.mlr.press/v205/xu23a.html}.

\bibitem[Xu et~al.(2023{\natexlab{d}})Xu, Xia, Li, Li, Zhang, Tu, Meng, Xiang,
  Dong, Song, Yu, Zhou, and Ma]{v2v4real}
Xu, R., Xia, X., Li, J., Li, H., Zhang, S., Tu, Z., Meng, Z., Xiang, H., Dong,
  X., Song, R., Yu, H., Zhou, B., and Ma, J.
\newblock {V2V4Real}: A real-world large-scale dataset for vehicle-to-vehicle
  cooperative perception.
\newblock In \emph{Proceedings of the IEEE/CVF Conference on Computer Vision
  and Pattern Recognition}, pp.\  13712--13722, 2023{\natexlab{d}}.

\bibitem[Yan et~al.(2018)Yan, Mao, and Li]{SECOND}
Yan, Y., Mao, Y., and Li, B.
\newblock {SECOND}: Sparsely embedded convolutional detection.
\newblock \emph{Sensors}, 18\penalty0 (10):\penalty0 3337, 2018.
\newblock \doi{10.3390/s18103337}.

\bibitem[Yang et~al.(2023)Yang, Yang, Wang, Liu, Xu, Yin, Zhai, and
  Zhang]{how2comm}
Yang, D., Yang, K., Wang, Y., Liu, J., Xu, Z., Yin, R., Zhai, P., and Zhang, L.
\newblock How2comm: Communication-efficient and collaboration-pragmatic
  multi-agent perception.
\newblock \emph{Advances in Neural Information Processing Systems},
  36:\penalty0 25151--25164, 2023.

\bibitem[Yang et~al.(2026{\natexlab{a}})Yang, Bu, Wang, Li, and
  Wang]{yang2026bolt}
Yang, K., Bu, T., Wang, P., Li, D., and Wang, Y.
\newblock {BOLT}: Online lightweight adaptation for preparation-free
  heterogeneous cooperative perception.
\newblock \emph{arXiv preprint arXiv:2605.00405}, 2026{\natexlab{a}}.

\bibitem[Yang et~al.(2026{\natexlab{b}})Yang, Bu, Wang, Li, Wen, and
  Wang]{yang2026uecp}
Yang, K., Bu, T., Wang, P., Li, D., Wen, J., and Wang, Y.
\newblock {UECP}: Uncertainty-enhanced collaborative perception.
\newblock In \emph{Computer Vision -- ECCV 2026}, Lecture Notes in Computer
  Science, pp.\  111--129, 2026{\natexlab{b}}.
\newblock \doi{10.1007/978-3-032-37095-2_7}.

\bibitem[Yang et~al.(2026{\natexlab{c}})Yang, Wang, Li, Bu, Sun, Li, and
  Wang]{EIMC}
Yang, K., Wang, P., Li, L., Bu, T., Sun, C., Li, D., and Wang, Y.
\newblock {EIMC}: Efficient instance-aware multi-modal collaborative
  perception.
\newblock In \emph{IEEE International Conference on Robotics and Automation
  (ICRA)}, pp.\  22111--22118, 2026{\natexlab{c}}.
\newblock \doi{10.1109/ICRA57385.2026.11696523}.

\bibitem[Yang et~al.(2026{\natexlab{d}})Yang, Xiang, Xu, Pu, Wang, Liu, Zhang,
  and Ding]{rssa}
Yang, Z., Xiang, Z., Xu, P., Pu, T., Wang, K., Liu, E., Zhang, D., and Ding, Y.
\newblock {RSSA}: Robust semantic and spatial aligner for collaborative
  perception.
\newblock In \emph{Advances in Neural Information Processing Systems},
  2026{\natexlab{d}}.

\bibitem[Yu et~al.(2022)Yu, Luo, Shu, Huo, Yang, Shi, Guo, Li, Hu, Yuan, and
  Nie]{dair-v2x}
Yu, H., Luo, Y., Shu, M., Huo, Y., Yang, Z., Shi, Y., Guo, Z., Li, H., Hu, X.,
  Yuan, J., and Nie, Z.
\newblock {DAIR-V2X}: A large-scale dataset for vehicle-infrastructure
  cooperative {3D} object detection.
\newblock In \emph{Proceedings of the IEEE/CVF Conference on Computer Vision
  and Pattern Recognition}, pp.\  21361--21370, 2022.

\bibitem[Yu et~al.(2023)Yu, Yang, Ruan, Yang, Tang, Gao, Hao, Shi, Pan, Sun,
  Song, Yuan, Luo, and Nie]{v2x-seq}
Yu, H., Yang, W., Ruan, H., Yang, Z., Tang, Y., Gao, X., Hao, X., Shi, Y., Pan,
  Y., Sun, N., Song, J., Yuan, J., Luo, P., and Nie, Z.
\newblock V2x-seq: A large-scale sequential dataset for vehicle-infrastructure
  cooperative perception and forecasting.
\newblock In \emph{Proceedings of the IEEE/CVF Conference on Computer Vision
  and Pattern Recognition}, pp.\  5486--5495, 2023.

\bibitem[Yuan et~al.(2025)Yuan, Xia, Cremers, and Sester]{sparsealign}
Yuan, Y., Xia, Y., Cremers, D., and Sester, M.
\newblock Sparsealign: A fully sparse framework for cooperative object
  detection.
\newblock In \emph{Proceedings of the Computer Vision and Pattern Recognition
  Conference}, pp.\  22296--22305, 2025.

\bibitem[Zhang et~al.(2024)Zhang, Yang, Wang, Wang, Sun, and Song]{ermvp}
Zhang, J., Yang, K., Wang, Y., Wang, H., Sun, P., and Song, L.
\newblock {ERMVP}: Communication-efficient and collaboration-robust
  multi-vehicle perception in challenging environments.
\newblock In \emph{Proceedings of the IEEE/CVF Conference on Computer Vision
  and Pattern Recognition}, pp.\  12575--12584, 2024.
\newblock \doi{10.1109/CVPR52733.2024.01195}.

\bibitem[Zhao et~al.(2023)Zhao, Zhang, and Zou]{bm2cp}
Zhao, B., Zhang, W., and Zou, Z.
\newblock {BM2CP}: Efficient collaborative perception with {LiDAR}-camera
  modalities.
\newblock In \emph{Proceedings of the 7th Conference on Robot Learning}, volume
  229 of \emph{Proceedings of Machine Learning Research}, pp.\  1022--1035.
  PMLR, 2023.

\bibitem[Zhao et~al.(2025)Zhao, Zhang, Sun, Wang, Yue, and Li]{heatv2x}
Zhao, Y., Zhang, Z., Sun, C., Wang, T., Yue, C., and Li, N.
\newblock Heatv2x: Scalable heterogeneous collaborative perception via
  efficient alignment and interaction.
\newblock \emph{arXiv preprint arXiv:2511.10211}, 2025.

\bibitem[Zhou et~al.(2025)Zhou, Dai, Wei, Liu, Wu, and Wang]{GenComm}
Zhou, J., Dai, P., Wei, Q., Liu, B., Wu, X., and Wang, J.
\newblock Pragmatic heterogeneous collaborative perception via generative
  communication mechanism.
\newblock In \emph{Advances in Neural Information Processing Systems},
  volume~38, pp.\  60722--60747, 2025.
\newblock \doi{10.52202/085713-1822}.

\end{thebibliography}
\bibliographystyle{icml2027}

\appendix
\setcounter{topnumber}{4}\setcounter{dbltopnumber}{4}\setcounter{totalnumber}{6}
\renewcommand{\topfraction}{0.9}\renewcommand{\dbltopfraction}{0.9}\renewcommand{\textfraction}{0.07}
\renewcommand{\floatpagefraction}{0.8}\renewcommand{\dblfloatpagefraction}{0.8}
\section{Related Work}\label{sec:related}
\begin{table}[t]
  \centering
  \footnotesize
  \setlength{\tabcolsep}{3pt}
  \caption{Data that feature-level methods use to make a new agent type usable.
    $^{\ast}$Released configurations can fuse several nodes of the new type.
    $^{\diamond}$Public calibration data passed through both models.
    $^{\dagger}$A few support frames of the test scene.
    $^{\S}$Unlabeled frames of the test scene, with the ego's detections as targets.
    $^{\ddagger}$Vehicle and roadside LiDAR.}
  \label{tab:integration}
  \begin{tabular}{@{}lll@{}}
    \toprule
    Method & Venue & Trained to add an agent type \\
    \midrule
    \rowcolor{hdrbg}\multicolumn{3}{@{\hspace{3pt}}l}{\rule{0pt}{2.4ex}\textbf{No frames shared with another agent type}} \\
    HEAL~\cite{HEAL} & ICLR & its encoder \\
    GT-Space~\cite{wang2026gtspace} & ICLR & a projector \\
    CodeAlign~\cite{CodeAlign}$^{\ast}$ & CVPR & a code translator \\
    STAMP~\cite{stamp}$^{\ast}$ & ICLR & an adapter and a reverter \\
    PLDA~\cite{PLDA}$^{\diamond}$ & AAAI & an adapter at the receiver \\
    PHCP~\cite{PHCP}$^{\dagger}$ & ICCV & an adapter per neighbor \\
    BOLT~\cite{yang2026bolt}$^{\S}$ & arXiv & an online adapter \\
    \midrule
    \rowcolor{hdrbg}\multicolumn{3}{@{\hspace{3pt}}l}{\rule{0pt}{2.4ex}\textbf{Frames paired with another agent type}} \\
    PolyInter~\cite{PolyInter} & CVPR & a prompt at the receiver \\
    GenComm~\cite{GenComm} & NeurIPS & a message extractor \\
    NegoCollab~\cite{congzhangnegocollab} & NeurIPS & a sender and a receiver \\
    HeatV2X~\cite{heatv2x} & arXiv & two sets of adapters \\
    PnPDA~\cite{PnPDA} & ECCV & semantic converters \\
    MPDA~\cite{MPDA} & ICRA & adapter, fusion, head \\
    HM-ViT~\cite{HM-VIT} & ICCV & fusion, head \\
    Hetecooper~\cite{Hetecooper} & ECCV & fusion, head \\
    CodeFilling~\cite{CodeFilling} & CVPR & the whole system \\
    DI-V2X~\cite{DI-V2X}$^{\ddagger}$ & AAAI & the whole system \\
    HeCoFuse~\cite{HeCoFuse} & ITSC & the whole system \\
    \bottomrule
  \end{tabular}
\end{table}

\paragraph{Collaborative perception.} Connected agents can share raw sensor data, intermediate
features, or detections. Early fusion sends raw point clouds~\cite{early1}, and what an agent
sends trades bandwidth against accuracy~\cite{late1}. Feature-level fusion has received the most
attention. Its methods learn to fuse the received feature
maps~\cite{v2vnet,Fcooper,disconet,v2x-vit,CoBEVT,TransIFF,sparsealign}, let camera-only agents
gain from collaboration~\cite{CoCa3D}, combine LiDAR and cameras across
agents~\cite{bm2cp,EIMC}, and choose what to send and to whom under a bandwidth
limit~\cite{when2comm,where2comm,how2comm,ermvp}. Other work studies robustness to noisy
relative poses~\cite{localizationproblem,Coalign,ROCO}, delayed
messages~\cite{SyncNet,CoBEVFlow,Traf-align}, corrupted camera images~\cite{du2025rcpbench}, and
the gap between simulated and real data~\cite{cooperative-development4}. Simulated and real
datasets support this work~\cite{OPV2V,V2XSim,dair-v2x,v2x-seq,v2v4real,v2xreal}, and a recent
survey covers the field~\cite{collaborative-survey3}. Most of these methods train all agents
jointly, with one model shared by every agent.

\paragraph{Heterogeneous collaboration.} Agents in a deployed system differ in sensors and in
models. An early study, MPDA~\cite{MPDA}, showed that agents with different models produce features
with a large domain gap, and trained an adapter, the fusion network, and the head on frames of
both agents to close it. Parameter-efficient methods
adapt a trained model to cooperation or to a new deployment environment with few trainable
parameters~\cite{ma2024macp,wei2025copeft}. A growing line of work lets agents of different types
exchange features. Most of these methods train a translation module, called an encoder, adapter,
converter, interpreter, or projector, that maps one agent's features into a space another agent
can read. They differ in the data that this training needs (\cref{tab:integration}). One group
trains on frames in which the new agent type appears together with another type. Some of these
methods train the whole system on such frames~\cite{CodeFilling,DI-V2X,HeCoFuse}, some tune the
fusion network and head~\cite{HM-VIT,Hetecooper}, and some keep the existing agents fixed
and train only the module of the new agent, with the detection loss on the fused
output~\cite{PolyInter,GenComm,congzhangnegocollab}. PnPDA~\cite{PnPDA} trains semantic
converters into and out of a standard feature space on such frames. HeatV2X~\cite{heatv2x}
first tunes adapters on the new agent's own labeled data and then tunes an adapter in the fusion
network on labeled frames of several agents. A second group needs no such frames.
HEAL~\cite{HEAL} aligns a new encoder to a frozen collaboration base on observations of the
incoming agent, and GT-Space~\cite{wang2026gtspace} trains a projector from a single viewpoint.
CodeAlign~\cite{CodeAlign} trains a translator between codebooks, and STAMP~\cite{stamp} trains
adapters and reverters to a shared protocol model, on data of the new type, which can include
several nodes of that type. PLDA~\cite{PLDA} trains an adapter at the receiver on public
calibration data passed through both models, and PHCP~\cite{PHCP} trains an adapter per neighbor
on a few support frames of the test scene. BOLT~\cite{yang2026bolt} starts from independently
trained single-agent detectors and adapts the received features online, on unlabeled frames of
the test scene, with the ego's confident detections as targets. Test-time adaptation in general
updates a model on unlabeled test data, for example by minimizing the entropy of its
predictions~\cite{Tent}.

\paragraph{Late fusion and detection scores.} Late fusion exchanges detections and needs
neither a shared feature space nor joint training~\cite{latefusion,OPV2V}. The ego can merge the
received boxes with rules developed for ensembles of detectors: non-maximum suppression keeps the
highest-scoring box among overlapping ones, Soft-NMS lowers the scores of the
others~\cite{bodla2017softnms}, and weighted boxes fusion averages overlapping boxes by their
scores~\cite{solovyev2021wbf}. ProbEn fuses the detections of detectors that see different
modalities by combining their scores as probabilities~\cite{chen2022proben}. MAMP~\cite{MAMP}
calibrates the confidence scores of differently trained agents before the merge, and recent
methods lift received boxes into the ego's features so that unseen agents join without
retraining~\cite{alf2026,cerf2026}. The uncertainty of each box from collaborative detection can
also be estimated~\cite{su2023uncertainty}. Calibration maps a model's scores to probabilities
with a monotone function, such as Platt scaling~\cite{platt1999probabilistic} or temperature
scaling~\cite{guo2017calibration}, and therefore keeps the order of the scores. Detectors can also
predict how well each box is localized and use this estimate when they rank
boxes~\cite{IoUNet}. Collaborative methods use confidence and uncertainty maps to choose what to
send~\cite{where2comm} and to weight the received features~\cite{yang2026uecp}. We use late
fusion as the level that feature-level methods should reach on partner-only vehicles. Because a
calibration of the partner's scores keeps their order, it moves the partner's true positives
together with its false positives and cannot repair the ranking after fusion
(\cref{prop:ranking}, \cref{sec:conf}).

\paragraph{This work.} Concurrent work observes that warped features keep the semantics of the
sender's frame and, for jointly trained agents of one type, learns a correction from the relative
pose, trained with random virtual frames~\cite{rssa}. We take clean inputs and the relative pose
as given and ask what the application of the pose to a feature map preserves, in the terms of
steerable feature fields~\cite{steerablecnn,e2cnn}, when training never applies it. With paired
frames, the features of the new agent are supervised after the warp, at the relative poses of
those frames. The second group of \cref{tab:integration} addresses agents that are developed
independently and first meet at deployment, for which frames recorded together with every other
agent type are unavailable; late fusion shares this property, since each agent trains its own
detector. We study this setting in its single-node form, where the partner is integrated with
observations and supervision from its own node alone (\cref{sec:setting}). We evaluate HEAL, a
codebook variant, STAMP, and CodeAlign under this constraint, while our joint-training references
show what paired frames of the specific pair add.

\FloatBarrier
\section{Proofs}\label{app:proofs}

This appendix is self-contained. \Cref{app:notation} introduces the setting and the
notation. The remaining subsections prove \cref{prop:rho,prop:nonid,prop:ranking}, each
restated before its proof, state and prove \cref{prop:box} on boxes, give a lemma on the channel action of a feature field, and
bound the loss of average precision (AP) under rescoring.

\subsection{Setting and notation}\label{app:notation}

\paragraph{Agents and frames.} The ego $A$ and the partner $B$ each have a coordinate frame,
and all positions below are positions in the bird's-eye-view (BEV) plane, $p\in\mathbb{R}^2$.
The rotation by an angle $\psi$ is
\begin{equation}
  R_\psi=\begin{pmatrix}\cos\psi&-\sin\psi\\ \sin\psi&\cos\psi\end{pmatrix},
  \label{eq:app-rot}
\end{equation}
and the known rigid transform from the partner's frame to the ego's frame is
\begin{equation}
  g(p)=R_\psi\,p+t,
  \label{eq:app-pose}
\end{equation}
with relative yaw $\psi$ and translation $t\in\mathbb{R}^2$. Roll and pitch are neglected,
and $t_z$ is the vertical offset between the frames.

\paragraph{Boxes.} A box is $b=(c,z,l,w,h,\theta)$ with BEV center $c\in\mathbb{R}^2$,
vertical center $z$, length $l$, width $w$, height $h$, and heading $\theta$. Its BEV
footprint is the rotated rectangle
\begin{equation}
  \begin{gathered}
  P(b)=\big\{\,c+R_\theta s\ :\ s\in S_{l,w}\big\},\\
  S_{l,w}=\big[-\tfrac{l}{2},\tfrac{l}{2}\big]\times\big[-\tfrac{w}{2},\tfrac{w}{2}\big].
  \end{gathered}
  \label{eq:app-footprint}
\end{equation}
For two boxes, with $|\cdot|$ the area of a planar set, the BEV intersection over union
(IoU) is
\begin{equation}
  \mathrm{IoU}(b,b')=\frac{|P(b)\cap P(b')|}{|P(b)\cup P(b')|}.
  \label{eq:app-iou}
\end{equation}
The box transform of \cref{prop:box} is
\begin{equation}
  \Gamma_g(b)=\big(R_\psi c+t,\ z+t_z,\ l,\ w,\ h,\ \mathrm{wrap}(\theta+\psi)\big),
  \label{eq:app-boxmap}
\end{equation}
where $\mathrm{wrap}$ maps an angle into $[-\pi,\pi)$; class and score are unchanged.

\paragraph{Features.} A BEV feature map assigns a feature vector $F(p)\in V$ to each
position. Warping the partner's map $F_B$ onto the ego's grid gives
\begin{equation}
  (\mathcal{W}_gF_B)(p)=F_B\big(g^{-1}p\big).
  \label{eq:app-warp}
\end{equation}

\paragraph{Distances between angles.} For a real number $x$,
\begin{equation}
  \mathrm{dist}(x,\pi\mathbb{Z})=\min_{k\in\mathbb{Z}}|x-k\pi|
  \label{eq:app-dist}
\end{equation}
is the difference between two headings that differ by $x$, taken modulo $\pi$.
\Cref{tab:notation} lists the remaining symbols.

\begin{table}[t]
  \centering
  \footnotesize
  \setlength{\tabcolsep}{4pt}
  \caption{Symbols used in the proofs.}
  \label{tab:notation}
  \begin{tabular}{@{}ll@{}}
    \toprule
    Symbol & Meaning \\
    \midrule
    $a_B$, $a_A$ & anchor centers on the partner's and the ego's grid \\
    $\delta$ & regressed offset from an anchor center to a box center \\
    $\alpha$, $\vartheta$ & anchor orientation, regressed heading residual \\
    $\Delta c$, $\Delta\theta$ & center and heading error of the warped decoding \\
    $\varphi(o,g)$ & feature of object state $o$ and pose $g$, in $\mathbb{R}^d$ \\
    $\Theta$ & parameter matrix of the linear readout $y=\Theta\varphi$ \\
    $G_\eta$ & second moment $\mathbb{E}_\eta[\varphi\varphi^\top]$, $\eta\in\{\mathrm{tr},\mathrm{dep}\}$ \\
    $N$, $K$ & number of target objects, of true positives \\
    $r_l$ & rank of the $l$-th true positive in the score-ordered list \\
    $\phi$ & strictly increasing map applied to the partner's scores \\
    $D_l$ & number of ego false positives newly ranked ahead of the \\
          & $l$-th true positive after rescoring \\
    \bottomrule
  \end{tabular}
\end{table}

\subsection{Proposition~\ref{prop:box} and its proof}\label{app:box}

\begin{proposition}[Boxes]\label{prop:box}
Transform detections, ground truth, and the evaluation region by the same $g$, boxes by
\eqref{eq:app-boxmap}, and keep the classes, scores, ignore labels, and the order in which
ties are broken. Then every BEV IoU and every match is unchanged, and AP is unchanged.
\end{proposition}

\begin{proof}
\emph{Step 1: footprints.} For $s\in S_{l,w}$, \eqref{eq:app-pose} and
$R_\psi R_\theta=R_{\theta+\psi}$ give
\begin{equation*}
  g\big(c+R_\theta s\big)=\big(R_\psi c+t\big)+R_{\theta+\psi}\,s .
\end{equation*}
By \eqref{eq:app-footprint} and \eqref{eq:app-boxmap}, the image of the footprint is the
footprint of the transformed box,
\begin{equation}
  g\big(P(b)\big)=P\big(\Gamma_g(b)\big).
  \label{eq:app-step1}
\end{equation}

\emph{Step 2: IoU.} The map $g$ is a bijection of the plane, so
$g(P\cap Q)=g(P)\cap g(Q)$ and $g(P\cup Q)=g(P)\cup g(Q)$, and it preserves areas because
$|\det R_\psi|=1$. With \eqref{eq:app-step1} and \eqref{eq:app-iou},
\begin{equation*}
  \mathrm{IoU}\big(\Gamma_g(b),\Gamma_g(b')\big)=\mathrm{IoU}(b,b')
\end{equation*}
for all boxes $b$ and $b'$.

\emph{Step 3: matches and AP.} A detection or ground-truth object lies inside the
evaluation region if and only if its image lies inside the transformed region, so the same
objects are evaluated in the two frames. Matching uses them only through their scores,
classes, ignore labels, their IoUs, and the order in which ties among detections or
ground-truth objects are broken. This order is kept by assumption, for example when ties are
broken by fixed identifiers; a rule that reads coordinates need not be kept by $g$. All
inputs of the matcher are therefore unchanged, and so are the matches, the true and false
positives, and AP.
\end{proof}

\begin{remark}
A rectangle rotated by $\pi$ about its center is the same set, so the proof also holds
when headings are compared modulo $\pi$. The argument uses that detections and ground truth
are transformed by the same planar map; with roll and pitch, transforming before projecting
to BEV needs a separate treatment.
\end{remark}

\subsection{The channel action of a feature field}\label{app:channel}

\Cref{sec:frame} states that, for a head with an affine readout per cell, a channel action
that rotates the decoded offsets and headings exists under a closure condition. This
subsection makes the statement precise.

\paragraph{Setup.} Let $f=F(p)\in V$ be the feature at a cell, and let the head read
$y=Wf+b$ from it. Write the decoded quantities as $y=(\delta,\theta,q)$: the offset
$\delta\in\mathbb{R}^2$, a heading coordinate $\theta\in\mathbb{R}$ that is not wrapped, and
the remaining outputs $q$, such as sizes and class scores. Let $\bar V=V\times\mathbb{R}$ be
the space of augmented features $(f,s)$ and $Y$ the space of augmented outputs
$(\delta,\theta,q,s)$, and define the linear maps $D:\bar V\to Y$ and $L_g:Y\to Y$ by
\begin{equation}
  \begin{aligned}
  D(f,s)&=(Wf+s\,b,\ s),\\
  L_g(\delta,\theta,q,s)&=(R_\psi\delta,\ \theta+s\,\psi,\ q,\ s).
  \end{aligned}
  \label{eq:app-D}
\end{equation}
For the augmented feature $\bar f=(f,1)$, $D\bar f=(y,1)$, and $L_g$ rotates the offset by
$R_\psi$ and adds $\psi$ to the heading; the heading is wrapped when the box is formed. Let
$U=D(\bar V)\subseteq Y$ be the set of outputs that the head can produce.

\begin{lemma}[Existence of the channel action]\label{lem:channel}
A linear map $\bar\rho(g):\bar V\to\bar V$ with
\begin{equation}
  D\,\bar\rho(g)=L_g\,D
  \label{eq:app-intertwine}
\end{equation}
exists if and only if $L_gU\subseteq U$.
\end{lemma}

\begin{proof}
\emph{Sufficiency.} Suppose $L_gU\subseteq U$. Choose a linear right inverse $J:U\to\bar V$
of $D$, that is, $DJ=I_U$, and set
\begin{equation}
  \bar\rho(g)=J\,L_g\,D+(I-J\,D).
  \label{eq:app-rho}
\end{equation}
For $v\in\bar V$, both $Dv$ and $L_gDv$ lie in $U$, so $DJDv=Dv$ and $DJL_gDv=L_gDv$. Hence
\begin{equation*}
  D\,\bar\rho(g)\,v=L_gDv+Dv-Dv=L_gDv,
\end{equation*}
which is \eqref{eq:app-intertwine}.

\emph{Necessity.} If \eqref{eq:app-intertwine} holds for some $\bar\rho(g)$, then
\begin{equation*}
  L_gU=L_gD\bar V=D\,\bar\rho(g)\,\bar V\subseteq U . \qedhere
\end{equation*}
\end{proof}

\begin{remark}
Any two solutions of \eqref{eq:app-intertwine} differ by a map with values in $\ker D$.
Both $D$ and $L_g$ keep the last coordinate, so by \eqref{eq:app-intertwine} the last
coordinate of $\bar\rho(g)v$ equals that of $v$. Hence $\bar\rho(g)$ maps $(f,1)$ to
$(Af+c,1)$ for a linear map $A$ and a vector $c$, an affine map of the original features.
The lemma concerns one pose and the readout only. Whether an encoder produces $\bar\rho(g)\bar f$ for a re-rendered input is a
separate equivariance property, and carrying a rotation of decoded headings over to the raw
angle residuals and direction logits of an anchor head needs further conditions.
\end{remark}

\subsection{Proof of Proposition~\ref{prop:rho}}\label{app:rho}

\paragraph{Setup.} An anchor-based head decodes, at an anchor with center $a$ and
orientation $\alpha$,
\begin{equation}
  c=a+\delta,\qquad \theta=\alpha+\vartheta+k\pi,
  \label{eq:app-decode}
\end{equation}
where $\delta$ is the regressed offset in metric units, $\vartheta$ the regressed heading
residual, and $k\in\{0,1\}$ the output of the direction classifier. Let $a_B$ be an anchor
center on the partner's grid and $a_A=g(a_B)$ an anchor center on the ego's grid, the two
anchors having the same size and the same orientation $\alpha$, each measured in its own
grid.

\begin{restated}{prop:rho}{Warping alone}
Suppose the warp \eqref{eq:app-warp} carries the readout unchanged: the offset $\delta$ and
the residual $\vartheta$ stay the same, and the direction classifier changes the heading
only by multiples of $\pi$. Then the box decoded from the warped features differs from the
transformed partner box $\Gamma_g(b)$ by
\begin{equation}
  \begin{gathered}
  \Delta c=(I-R_\psi)\,\delta,\qquad
  \|\Delta c\|=2\big|\sin\tfrac{\psi}{2}\big|\,\|\delta\|,\\
  \Delta\theta=\mathrm{dist}(\psi,\pi\mathbb{Z}).
  \end{gathered}
  \label{eq:app-warperr}
\end{equation}
\end{restated}

\begin{proof}
\emph{Step 1: the two boxes.} By \eqref{eq:app-decode}, the partner's box has center
$c_B=a_B+\delta$ and heading $\theta_B=\alpha+\vartheta+k_B\pi$. By \eqref{eq:app-boxmap},
\eqref{eq:app-pose}, and $a_A=g(a_B)$, the transformed box $\Gamma_g(b)$ has
\begin{equation}
  \begin{aligned}
  \text{center}\ \ &g(c_B)=a_A+R_\psi\delta,\\
  \text{heading}\ \ &\theta_B+\psi .
  \end{aligned}
  \label{eq:app-ref}
\end{equation}
The box decoded from the warped features reads the same $\delta$ and $\vartheta$ at the
ego's anchor,
\begin{equation}
  \begin{aligned}
  \text{center}\ \ &c_W=a_A+\delta,\\
  \text{heading}\ \ &\theta_W=\alpha+\vartheta+k_W\pi .
  \end{aligned}
  \label{eq:app-warped}
\end{equation}

\emph{Step 2: center.} Subtracting the transformed partner center in \eqref{eq:app-ref}
from the center of the warped decoding in \eqref{eq:app-warped} gives
\begin{equation*}
  \Delta c=c_W-g(c_B)=(I-R_\psi)\,\delta .
\end{equation*}
Since $R_\psi^\top R_\psi=I$ and $R_\psi+R_\psi^\top=2\cos\psi\,I$,
\begin{equation*}
  (I-R_\psi)^\top(I-R_\psi)=(2-2\cos\psi)\,I=4\sin^2\!\tfrac{\psi}{2}\,I,
\end{equation*}
so $\|\Delta c\|^2=4\sin^2(\psi/2)\,\|\delta\|^2$.

\emph{Step 3: heading.} From \eqref{eq:app-ref} and \eqref{eq:app-warped},
\begin{equation*}
  \theta_W-(\theta_B+\psi)=-\psi+(k_W-k_B)\,\pi .
\end{equation*}
Modulo $\pi$, the difference between the two headings is
$\mathrm{dist}(\psi,\pi\mathbb{Z})$ by \eqref{eq:app-dist}.
\end{proof}

\begin{figure*}[t]
  \centering
  \includegraphics[width=\linewidth]{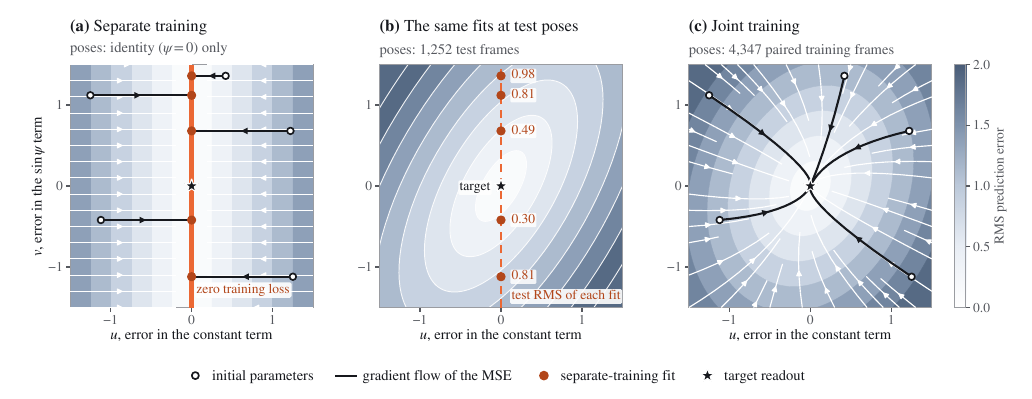}
  \caption{Training the linear readout of \cref{prop:nonid} with
    $\varphi(\psi)=(1,\sin\psi)^\top$. Coefficient errors $(u,v)$ give the prediction error
    $u+v\sin\psi$ at relative yaw $\psi$, and the poses come from V2X-Real. Shading: root mean
    square (RMS) error over the poses of each panel, in steps of 0.25, with white contours in
    (b). White arrows
    in (a) and (c): gradient flow of the mean squared error (MSE). Black paths: this flow from
    the same five initial values (open circles). Star: the target readout. \textbf{(a)} Supervision at $\psi=0$ only: every point
    of the orange line fits exactly. \textbf{(b)} These fits at the test poses (dashed line),
    labeled with their RMS errors. \textbf{(c)} Supervision at the poses of the paired training
    frames: every path reaches the target.}
  \label{fig:landscape}
\end{figure*}

\begin{remark}[Anchors that do not coincide]\label{rem:anchors}
If the ego's anchor center differs from the image of the partner's by
$e_a=g(a_B)-a_A$, then \eqref{eq:app-ref} has center $a_A+e_a+R_\psi\delta$ and
\begin{equation*}
  \begin{gathered}
  \Delta c=(I-R_\psi)\,\delta-e_a,\\
  \Big|\,\|\Delta c\|-2\big|\sin\tfrac{\psi}{2}\big|\,\|\delta\|\,\Big|\le\|e_a\| .
  \end{gathered}
\end{equation*}
If the warped cell is read with an anchor of orientation $\alpha_A$ while the partner's
anchor has orientation $\alpha_B$, the heading error becomes
$\mathrm{dist}(\psi+\alpha_B-\alpha_A,\pi\mathbb{Z})$.
\end{remark}

\subsection{Proof of Proposition~\ref{prop:nonid}}\label{app:nonid}

\paragraph{Setup.} The frame-dependent part of the readout is learned in the linear family
$y=\Theta\,\varphi(o,g)$, with a fixed feature $\varphi(o,g)\in\mathbb{R}^d$ of the object
state $o$ and the pose $g$. Training draws $(o,g)$ from $\mathcal{D}_{\mathrm{tr}}$ and
deployment from $\mathcal{D}_{\mathrm{dep}}$. For $\eta\in\{\mathrm{tr},\mathrm{dep}\}$,
\begin{equation}
  G_\eta=\mathbb{E}_\eta\big[\varphi\varphi^\top\big],\qquad
  \|u\|_\eta=\big(\mathbb{E}_\eta\|u\|^2\big)^{1/2},
  \label{eq:app-G}
\end{equation}
so that $\|(\Theta_1-\Theta_2)\varphi\|_\eta$ is the root-mean-square difference between the
predictions of two parameter matrices. Assume that $\varphi$ has finite second moments under
both distributions. For symmetric matrices, $S\preceq T$ means that $T-S$ is positive
semidefinite.

\begin{restated}{prop:nonid}{Supervision at the identity pose}
\begin{enumerate}[label=(\roman*),leftmargin=*,itemsep=0pt,topsep=2pt]
  \item If $G_{\mathrm{dep}}\preceq\tau^2G_{\mathrm{tr}}$ for some $\tau\ge0$, two parameter
    matrices whose predictions differ by $\epsilon$ in root mean square under
    $\mathcal{D}_{\mathrm{tr}}$ differ by at most $\tau\epsilon$ under
    $\mathcal{D}_{\mathrm{dep}}$.
  \item If $\ker G_{\mathrm{tr}}\not\subseteq\ker G_{\mathrm{dep}}$, there exist
    $\Theta_1,\Theta_2$ that agree almost surely under $\mathcal{D}_{\mathrm{tr}}$ and differ
    under $\mathcal{D}_{\mathrm{dep}}$.
  \item Suppose $g$ is the identity $e$ almost surely under $\mathcal{D}_{\mathrm{tr}}$. If
    a component $\varphi_k$ vanishes at $g=e$ and $\mathbb{E}_{\mathrm{dep}}[\varphi_k^2]>0$,
    then (ii) applies.
\end{enumerate}
Without a restriction on the function class, and for any readout that is not constant,
encoders whose predictions agree on every training input can still differ on an input that
training does not cover.
\end{restated}

\begin{proof}
Let $H=\Theta_1-\Theta_2$. For either distribution,
\begin{equation}
  \|H\varphi\|_\eta^2=\mathbb{E}_\eta\operatorname{tr}\big(H\varphi\varphi^\top H^\top\big)
  =\operatorname{tr}\big(HG_\eta H^\top\big).
  \label{eq:app-trace}
\end{equation}

\emph{Part (i).} The matrix $H(\tau^2G_{\mathrm{tr}}-G_{\mathrm{dep}})H^\top$ is positive
semidefinite, so its trace is nonnegative. With \eqref{eq:app-trace},
\begin{equation*}
  \|H\varphi\|_{\mathrm{dep}}^2\le\tau^2\,\|H\varphi\|_{\mathrm{tr}}^2=\tau^2\epsilon^2 ,
\end{equation*}
and taking square roots, with $\tau\ge0$, gives the bound $\tau\epsilon$.

\emph{Part (ii).} Take $u\in\ker G_{\mathrm{tr}}$ with $u\notin\ker G_{\mathrm{dep}}$. Since
$G_{\mathrm{dep}}$ is positive semidefinite, $u^\top G_{\mathrm{dep}}u>0$. For any nonzero
vector $a$, set $\Theta_2=\Theta_1+a\,u^\top$, so that $H=-a\,u^\top$. By
\eqref{eq:app-trace},
\begin{equation*}
  \begin{aligned}
  \|H\varphi\|_{\mathrm{tr}}^2&=\|a\|^2\,u^\top G_{\mathrm{tr}}u=0,\\
  \|H\varphi\|_{\mathrm{dep}}^2&=\|a\|^2\,u^\top G_{\mathrm{dep}}u>0 .
  \end{aligned}
\end{equation*}
The two predictions agree almost surely under $\mathcal{D}_{\mathrm{tr}}$ and differ with
positive probability under $\mathcal{D}_{\mathrm{dep}}$.

\emph{Part (iii).} If $g=e$ almost surely under $\mathcal{D}_{\mathrm{tr}}$ and $\varphi_k$
vanishes at $g=e$, then $\mathbb{E}_{\mathrm{tr}}[\varphi_k^2]=0$. With $e_k$ the $k$-th unit
vector, $e_k^\top G_{\mathrm{tr}}e_k=0$, so $e_k\in\ker G_{\mathrm{tr}}$, while
$e_k^\top G_{\mathrm{dep}}e_k=\mathbb{E}_{\mathrm{dep}}[\varphi_k^2]>0$ gives
$e_k\notin\ker G_{\mathrm{dep}}$. Part (ii) applies with $u=e_k$.

\emph{Unrestricted function class.} Let $\mathcal{X}_{\mathrm{tr}}$ be the set of training
inputs and $x^\ast$ a deployment input outside it. Let $h$ be the readout, which is not
constant, and choose features $z_0$ and $z_1$ with $h(z_0)\ne h(z_1)$. Define two encoders
by
\begin{equation*}
  f_1(x)=z_0\ \ \text{for all }x,\qquad
  f_2(x)=\begin{cases}z_1,&x=x^\ast,\\ z_0,&\text{otherwise}.\end{cases}
\end{equation*}
Their predictions $h(f_1(x))$ and $h(f_2(x))$ agree on $\mathcal{X}_{\mathrm{tr}}$ and differ
at $x^\ast$.
\end{proof}

\Cref{fig:landscape} draws the proposition for a readout with two parameters,
$\varphi(\psi)=(1,\sin\psi)^\top$, at the relative poses of V2X-Real.

\subsection{Proof of Proposition~\ref{prop:ranking}}\label{app:ranking}

\paragraph{Setup.} After ignored detections are removed, pool the detections of all
evaluation frames and order them by decreasing score, with equal scores ordered by a fixed
identifier of the candidate. Let $N>0$ be the number of target ground-truth objects, $K$ the
number of true positives, and $r_l$ the rank, counted from one, of the $l$-th true positive.
In this subsection $j$ and $l$ index true positives in this order; the box length does not
appear. The all-point interpolated AP is
\begin{equation}
  \mathrm{AP}=\frac{1}{N}\sum_{j=1}^{K}\ \max_{j\le l\le K}\ \frac{l}{r_l}.
  \label{eq:app-ap}
\end{equation}

\begin{restated}{prop:ranking}{Monotone rescoring}
Fix the candidate boxes, their classes, the filtering decisions, the ground truth, the
ignore labels, and the rule for breaking ties, and let $\phi$ be strictly increasing on the
partner's scores.
\begin{enumerate}[label=(\roman*),leftmargin=*,itemsep=0pt,topsep=2pt]
  \item On the partner's detections alone, $\phi$ leaves greedy non-maximum suppression
    (NMS), matching, recall, and AP unchanged.
  \item Apply $\phi$ to a list merged with the ego's detections after box selection, with
    the evaluation label of every candidate fixed. Then $\phi$ changes only the order between
    detections of different agents.
  \item In the setting of (ii), suppose every true positive comes from the partner, every
    retained detection of the ego is a false positive, and $\phi(s)\le s$. Let $D_l\ge0$
    count the ego's false positives that follow the $l$-th true positive before $\phi$ and
    precede it after $\phi$. Then
    \begin{equation}
      \mathrm{AP}^{\phi}=\frac{1}{N}\sum_{j=1}^{K}\max_{j\le l\le K}\frac{l}{r_l+D_l}
      \ \le\ \mathrm{AP}.
      \label{eq:app-ranking}
    \end{equation}
\end{enumerate}
\end{restated}

\begin{proof}
\emph{Part (i).} A strictly increasing $\phi$ preserves the order of the partner's scores and
their ties. With the candidates, the filtering decisions, and the tie rule fixed, NMS
processes the same boxes in the same order and keeps the same boxes, and the matcher
processes the same sequence against the same ground truth. The true positives, false
positives, ignored detections, recall, and AP are unchanged.

\emph{Part (ii).} By the argument of (i), the order within the partner's detections is
unchanged, and the ego's scores are not modified. Only comparisons between a detection of
the partner and a detection of the ego can change.

\emph{Part (iii), ranks.} Let $b_j$ be the rank of the $j$-th true positive within the
partner's detections, and let $A_j$ and $A_j^\phi$ count the ego's false positives that
precede it before and after rescoring, ties resolved by the fixed rule. Every true positive
comes from the partner and every ego detection is a false positive, so
\begin{equation}
  \begin{gathered}
  r_j=b_j+A_j,\qquad r_j^\phi=b_j+A_j^\phi=r_j+D_j,\\
  D_j=A_j^\phi-A_j .
  \end{gathered}
  \label{eq:app-ranks}
\end{equation}
The scores of the ego are unchanged and $\phi(s)\le s$, so an ego detection that precedes
the $j$-th true positive before rescoring also precedes it afterwards. Hence $D_j\ge0$.

\emph{Part (iii), AP.} Recall rises by $1/N$ at each true positive, and the precision at
the $j$-th true positive is
\begin{equation*}
  \frac{j}{r_j}\ \ \text{before rescoring},\qquad
  \frac{j}{r_j+D_j}\ \ \text{after rescoring}.
\end{equation*}
Each false positive between two true positives increases the rank while the number of true
positives stays fixed, so precision decreases there. For $1\le j\le K$, the interpolated
precision at recall $j/N$, the largest precision at this or any higher recall, is therefore
the largest value of $l/r_l$ over $l\ge j$. Summing it over the $K$ recall steps gives
\eqref{eq:app-ap} before rescoring and the sum in \eqref{eq:app-ranking} after it. Since $D_l\ge0$, each term of the second sum is
at most the corresponding term of the first, which proves the inequality.

\emph{Degenerate cases.} If $K=0$ and $N>0$, both sums are empty and AP is zero; for $N=0$,
AP is undefined.
\end{proof}

\begin{corollary}[Size of the loss]\label{cor:loss}
In the setting of \cref{prop:ranking}(iii),
\begin{equation}
  \mathrm{AP}-\mathrm{AP}^{\phi}\le\frac{1}{N}\sum_{j=1}^{K}\max_{j\le l\le K}
  \frac{l\,D_l}{r_l\,(r_l+D_l)}.
\end{equation}
\end{corollary}

\begin{proof}
For finite sequences, $\max_lx_l-\max_ly_l\le\max_l(x_l-y_l)$. Apply this to each $j$ in
\eqref{eq:app-ap} and \eqref{eq:app-ranking} with
\begin{equation*}
  \frac{l}{r_l}-\frac{l}{r_l+D_l}=\frac{l\,D_l}{r_l\,(r_l+D_l)} . \qedhere
\end{equation*}
\end{proof}

\FloatBarrier
\section{Experimental Setup}\label{app:setup}

This appendix completes the setup of \cref{sec:main}: the data and the agents
(\cref{app:data}), the target sets and the evaluation (\cref{app:gt}), the compared methods
and their training (\cref{app:methods}), and the accounting of message size and parameters
(\cref{app:cost}).

\subsection{Data and agents}\label{app:data}

\paragraph{Splits and frames.} V2X-Real~\cite{v2xreal} provides training, validation, and
test splits of 48, 6, and 14 scenes. We use 40 of the training scenes: six are excluded
because they share a recording with the validation or test split, and two more are held
out. The ego is the vehicle with identifier~1 and the partner is the roadside unit with
identifier~$-1$. A paired frame is a frame that both nodes record at the same time, and
\cref{tab:splits} counts these frames. In the 40 training scenes, the vehicle has 4,857
frames and the roadside unit 4,684. Before inspecting any test metric, we excluded one
paired test frame from the evaluation of every method because an image file of the
roadside unit is empty.

\begin{table}[t]
  \centering
  \footnotesize
  \setlength{\tabcolsep}{4pt}
  \caption{Paired frames of the vehicle and the roadside unit, and the target vehicles of
    the evaluations (\cref{app:gt}). Vehicles are counted per frame. Dashes: counts
    omitted for the training split.}
  \label{tab:splits}
  \begin{tabular}{@{}lrrr@{}}
    \toprule
    & Train & Validation & Test \\
    \midrule
    Scenes with both nodes & 33 & 5 & 9 \\
    Paired frames & 4,347 & 619 & 1,252 \\
    \midrule
    Full-range target vehicles & --- & 9,191 & 18,798 \\
    \quad annotated by the ego & --- & 7,869 & 17,355 \\
    \quad\quad only by the ego (ego-only) & --- & 5,802 & 9,811 \\
    \quad\quad by both, inside the camera support & --- & 1,297 & 4,671 \\
    \quad\quad by both, outside the camera support & --- & 770 & 2,873 \\
    \quad only by the partner (partner-only) & --- & 1,322 & 1,443 \\
    \quad\quad of which contain an ego LiDAR point & --- & 509 & 395 \\
    \bottomrule
  \end{tabular}
\end{table}

\begin{table}[t]
  \centering
  \footnotesize
  \setlength{\tabcolsep}{3pt}
  \caption{The five agents, with PointPillars~\cite{PointPillars}, SECOND~\cite{SECOND},
    LSS~\cite{LSS}, ResNet-50~\cite{ResNet}, and EfficientNet-B0~\cite{efficientnet}. An agent pair takes its ego from the vehicle and its partner
    from the roadside unit (\cref{tab:main,tab:same}).}
  \label{tab:agents}
  \begin{tabular}{@{}llll@{}}
    \toprule
    Node & Sensor & Encoder & Cell size \\
    \midrule
    Vehicle & LiDAR & PointPillars & 0.4\,m (pillar) \\
    Vehicle & 4 cameras & LSS, ResNet-50 & 0.4\,m (BEV cell) \\
    Roadside unit & 2 cameras & LSS, EfficientNet-B0 & 0.4\,m (BEV cell) \\
    Roadside unit & LiDAR & PointPillars & 0.4\,m (pillar) \\
    Roadside unit & LiDAR & SECOND & 0.1\,m (voxel) \\
    \bottomrule
  \end{tabular}
\end{table}

\paragraph{Detectors.} \Cref{tab:agents} lists the five agents. Every detector consists of
a sensor encoder, the BEV backbone of HEAL~\cite{HEAL}, and an anchor-based detection head
with two anchors per class and location. The detectors predict three classes (vehicle,
pedestrian, truck), and we report the vehicle class, which comprises cars, long vehicles,
and police cars. The vehicle's detectors work on a BEV grid over $x\in[-140.8,140.8]$\,m
and $y\in[-40,40]$\,m in the frame of the vehicle's LiDAR. The roadside unit's detectors
work on a grid over $x\in[-20.8,100.8]$\,m and $y\in[-60.8,60.8]$\,m in the frame of the
roadside LiDAR. LSS takes images resized and cropped to $384\times512$ pixels and predicts
depth in 72 bins over 2--75\,m; the ResNet-50 trunk is used up to its second residual
stage.

\paragraph{Single-node training.} Each detector is trained on the training frames and
annotations of its own node for 20 epochs, with batch size~1 and Adam (learning rate
$2\times10^{-3}$, divided by 10 after epoch~15, weight decay $10^{-4}$). The image
trunks of LSS start from ImageNet weights, and the remaining modules are trained from
scratch. The roadside camera detector is supervised on the objects inside its
camera support, which \cref{app:gt} defines.

\paragraph{Orientation of the roadside grid.} On the vehicle, the two anchors of a class
point along the grid axes, at $0^\circ$ and $90^\circ$. In the frame of the roadside LiDAR,
vehicle headings concentrate around two directions, which we fit on the training
annotations: $41.07^\circ$ and $123.25^\circ$. The roadside unit's own detectors use
anchors at these two angles. The collaboration base and the protocol model compute the
roadside features on a grid rotated by $41.07^\circ$ about the vertical axis, so that the
first direction lies along the $x$ axis of the grid. With the camera partner, HEAL,
Codebook, and the joint-training reference compute the partner's features on this rotated
grid. STAMP sends its message on the native roadside grid, and the ego resamples it onto
the rotated grid of the protocol model before its reverter. The relative yaw $\psi$ of
\cref{sec:formulation} is measured between the rotated roadside grid and the ego's grid and
includes this fixed rotation (\cref{fig:theory}b).
The further agent pairs follow the same convention: the features of the vehicle cameras
lie on the vehicle's grid, and HEAL, Codebook, and the joint-training references compute
the features of every roadside agent on the rotated grid.

\paragraph{Placement of feature cells.} To move a feature map from one grid to another, the
warp needs the metric position of every cell. We place a cell at the center of the first
input cell it is computed from. This point lies 0.2\,m from the lower bounds of the grid
for the PointPillars and LSS encoders and 0.05\,m for SECOND; cells are 0.8\,m apart, and
every level of the pyramid keeps this origin. All models are trained and evaluated with this
placement. \Cref{app:placement} evaluates a second placement on validation.

\subsection{Targets and evaluation}\label{app:gt}\label{app:metric}

\paragraph{Union of annotations.} Each node annotates the objects around it, and an object
keeps the same identifier at both nodes. For a paired frame, the ground truth is the union
of the two nodes' annotations over these identifiers. An object that the ego annotates
takes the ego's box. An object that only the partner annotates takes the partner's box,
transformed into the ego's frame with the relative pose. The union keeps the objects whose
box centers lie in the ego's BEV range.

\paragraph{Camera support.} An object lies inside the camera support of the roadside unit
if its box center lies in the roadside BEV range and projects into at least one of the two
roadside images at a depth of 2--75\,m. The support is a property of the roadside node. We
apply it to every agent pair, including the pairs with a LiDAR partner, so that all pairs
share the same groups of vehicles.

\paragraph{Target sets.} Every object of the union belongs to one of five groups:
\begin{itemize}[leftmargin=*,itemsep=1pt,topsep=2pt]
  \item \emph{partner-only}: only the partner annotates it, inside the camera support (the
    vehicles that only the partner sees);
  \item \emph{both}: both agents annotate it, inside the camera support (the vehicles that
    both agents see);
  \item \emph{ego-only}: only the ego annotates it (the vehicles that only the ego sees);
  \item both agents annotate it, outside the camera support;
  \item \emph{ignored}: only the partner annotates it, outside the camera support.
\end{itemize}
Each of the first three groups is the target set of its own evaluation. The full-range
evaluation takes the first four groups. Ignored objects are targets of no evaluation.
\Cref{tab:splits} gives the sizes of the groups for vehicles. A partner-only vehicle can
still return points to the ego's LiDAR: in test, 395 of the 1,443 contain at least one such
point. On the other 1,048, the two uncalibrated merges keep 84--95\% of the partner's own
AP and the feature-level methods at most 13\% with the camera partner; with the LiDAR
partner, backward alignment keeps 36\%. The experiments with several neighbors and on UrbanIng-V2X define their
targets by visibility, without any ego LiDAR point (\cref{app:multi-results,app:urbaning}).

\paragraph{Outputs.} Every output is a set of boxes with classes and scores in the ego's
frame. A detector keeps the candidates with raw scores above 0.05 whose centers lie in its
BEV range and applies classwise NMS at an IoU of 0.15. Every roadside detector, camera or
LiDAR, also requires the box center to lie inside the camera support of the roadside unit,
and the vehicle's camera detector requires it to lie in the view of its own cameras. Boxes
that the partner sends are transformed with the relative pose, and those whose centers
leave the ego's range are dropped. Feature-level fusion models decode their fused features
on the whole ego grid, with the same score threshold and NMS. Methods that calibrate
scores apply the calibration to these candidates.

\paragraph{Matching.} Matching runs per frame, class, and IoU threshold, with the IoU of
rotated boxes in BEV. Detections are visited in decreasing order of score. A detection
whose IoU with an unmatched target reaches the threshold is a true positive and takes the
target of highest IoU. Among the others, a detection whose IoU with an object outside the
target set reaches the threshold is discarded. Every remaining detection is a false
positive, wherever it lies in the ego's range. In the evaluation of one group, the objects
outside the target set are those of the other groups and the ignored objects. In the
full-range evaluation, they are the ignored objects.

\paragraph{AP.} The true and false positives of all frames of a split are pooled and
sorted by score. AP is the area under the precision--recall curve after precision is made
non-increasing in recall. We report AP at IoU thresholds of 0.5 and 0.7.

\paragraph{Reference rows.} The AP of a row on each group and over the full range scores
the same detections against different targets (\cref{tab:splits}). Within the block of an
agent pair, methods are therefore compared down the same AP column, with the target set,
the IoU threshold, and the split fixed. On partner-only vehicles, the row \emph{Partner's
detector} is the reference: it gives the AP of the partner's own detector, and the retention
of a method is its AP divided by this value, in percent. The output of this row holds only
the boxes that the partner sends, so it contains no detection of the ego. Over the full range and on the other
groups, the row \emph{Ego alone} is the reference, and the gain of a method is its AP minus this value, in
AP points. The full-range AP of \emph{Partner's detector} is low because the roadside partner
observes a part of the ego's range, which limits its recall on the full-range targets.

\paragraph{Protocol.} We trained each configuration once with a fixed seed and used the
weights of the last epoch. Thresholds, merge rules, and calibration fits used the training
and validation splits, and each configuration was then evaluated once on the test split
with these settings fixed. The tables report both splits, and the comparisons in the text
use test results.

\subsection{Methods and training}\label{app:methods}

\begin{table*}[t]
  \centering
  \footnotesize
  \setlength{\tabcolsep}{3pt}
  \caption{Training stages of the feature-level methods for the pair of a LiDAR ego and a
    camera partner, of additional comparisons built with HEAL's architecture, and of the
    further agent pairs, which reuse these recipes. All stages
    use Adam with weight decay $10^{-4}$ ($^\ast$no weight decay; $^\dagger$per node;
    $^\ddagger$detection losses on fused outputs, \cref{app:methods}) and divide the learning
    rate by 10 after each of the epochs in parentheses. The paired LiDAR frames are the 4,347 training frames of the
    vehicle LiDAR and the roadside LiDAR; the joint-training reference of the camera partner
    uses the same frames with the roadside cameras. For the pair of two PointPillars LiDAR
    agents, the joint-training reference is the collaboration base of the first row; HEAL
    and Codebook align a freshly initialized encoder for the roadside LiDAR, and STAMP uses
    the adapters that each LiDAR node trained on its own data. In the
    further pairs, the vehicle cameras and the SECOND partner are aligned to the same frozen
    collaboration base, codebook, and protocol model; with HEAL and Codebook the PointPillars
    roadside LiDAR keeps its encoder of the collaboration base, and the pair of two camera
    agents uses the alignments of both cameras (16.9\,M). CodeAlign translates each further
    partner into the code space of its ego: the LiDAR code space above, or one built on the
    vehicle cameras' own frames. Pairs are written ego\,$\leftarrow$\,partner as in
    \cref{tab:compact}. Gray: joint training on paired frames.}
  \label{tab:stages}
  \begin{tabular}{@{}lllrrrl@{}}
    \toprule
    Stage & Training data & Trained part & Params & Epochs & Batch & Learning rate (decay) \\
    \midrule
    \multicolumn{7}{@{}l}{\emph{Before the partner is integrated}} \\
    HEAL, collaboration base & paired LiDAR frames & encoders, fusion network, head & 5.7\,M & 20 & 8 & $2\times10^{-3}$ (11, 16) \\
    Codebook, codebook fit$^\ast$ & paired LiDAR frames & codebook & 0.09\,M & 20 & 8 & $1\times10^{-3}$ (10) \\
    Codebook, fine-tuning & paired LiDAR frames & base and codebook & 5.8\,M & 10 & 4 & $2\times10^{-4}$ (5, 8) \\
    STAMP, protocol model & paired LiDAR frames & shared LiDAR model & 5.5\,M & 30 & 4 & $2\times10^{-3}$ (16, 26) \\
    CodeAlign, code space & paired LiDAR frames & adapters and codebook & 0.61\,M & 30 & 1 & $2\times10^{-3}$ (15) \\
    \midrule
    \multicolumn{7}{@{}l}{\emph{Integration of the camera partner (separate training)}} \\
    HEAL, backward alignment & roadside node & camera encoder & 15.0\,M & 20 & 1 & $2\times10^{-3}$ (15) \\
    Codebook, alignment & roadside node & camera encoder & 15.0\,M & 20 & 1 & $2\times10^{-3}$ (15) \\
    STAMP, adapter and reverter & one node each & adapter, reverter & 0.31\,M$^\dagger$ & 5 & 1 & $1\times10^{-2}$ (2, 3, 4) \\
    STAMP, output supervision$^\ddagger$ & nodes of one type & adapter, reverter & 0.31\,M$^\dagger$ & 5 & 1 & $1\times10^{-2}$ (2, 3, 4) \\
    CodeAlign, translator & roadside node & translator & 0.11\,M & 30 & 2 & $2\times10^{-3}$ (10, 20) \\
    \midrule
    \multicolumn{7}{@{}l}{\emph{Additional comparisons with HEAL's architecture}} \\
    HEAL, alignment of the LiDAR partner & roadside node & LiDAR encoder & 0.23\,M & 20 & 1 & $2\times10^{-3}$ (15) \\
    Codebook, alignment of the LiDAR partner & roadside node & LiDAR encoder & 0.23\,M & 20 & 8 & $2\times10^{-3}$ (15) \\
    HEAL, turn corrector$^\ast$ & roadside node & corrector & 0.05\,M & 5 & 1 & $1\times10^{-3}$ (4) \\
    \Gy{Joint training, L$_\mathrm{P}$\,$\leftarrow$\,Cam$_\mathrm{B0}$} & \Gy{paired frames} & \Gy{all parameters} & \Gy{20.5\,M} & \Gy{20} & \Gy{1} & \Gy{$2\times10^{-3}$ (11, 16)} \\
    \midrule
    \multicolumn{7}{@{}l}{\emph{Further agent pairs (\cref{tab:main,tab:same})}} \\
    HEAL, Codebook: vehicle cameras & vehicle node & camera encoder & 1.9\,M & 20 & 1 & $2\times10^{-3}$ (15) \\
    HEAL, Codebook: SECOND partner & roadside node & LiDAR encoder & 1.5\,M & 20 & 1 & $2\times10^{-3}$ (15) \\
    STAMP, adapter and reverter & one node each & adapter, reverter & 0.31\,M$^\dagger$ & 5 & 1 & $1\times10^{-2}$ (2, 3, 4) \\
    CodeAlign: vehicle-camera code space & vehicle node & adapter and codebook & 0.31\,M & 30 & 1 & $2\times10^{-3}$ (15) \\
    CodeAlign: LiDAR partners & roadside node & translator & 0.11\,M & 30 & 4 & $2\times10^{-3}$ (10, 20) \\
    CodeAlign: camera partner, camera ego & roadside node & translator & 0.11\,M & 30 & 2 & $2\times10^{-3}$ (10, 20) \\
    \Gy{Joint training, Cam$_\mathrm{R50}$\,$\leftarrow$\,L$_\mathrm{P}$} & \Gy{paired frames} & \Gy{all parameters} & \Gy{7.4\,M} & \Gy{20} & \Gy{1} & \Gy{$2\times10^{-3}$ (11, 16)} \\
    \Gy{Joint training, L$_\mathrm{P}$\,$\leftarrow$\,L$_\mathrm{S}$} & \Gy{paired frames} & \Gy{all parameters} & \Gy{7.0\,M} & \Gy{20} & \Gy{1} & \Gy{$2\times10^{-3}$ (11, 16)} \\
    \Gy{Joint training, Cam$_\mathrm{R50}$\,$\leftarrow$\,Cam$_\mathrm{B0}$} & \Gy{paired frames} & \Gy{all parameters} & \Gy{22.2\,M} & \Gy{20} & \Gy{1} & \Gy{$2\times10^{-3}$ (11, 16)} \\
    \bottomrule
  \end{tabular}
\end{table*}

\paragraph{Late fusion.} The partner sends its detections. The NMS merge
applies classwise score-ordered suppression to the union of the ego's and the partner's
boxes. In the geometry-priority merge, each partner box is associated with the ego box of
the same class and highest IoU if that IoU is at least 0.15. The merge keeps the ego's
geometry with the larger of the two scores, adds the unassociated partner boxes, and
applies NMS. MAMP~\cite{MAMP} fits
two calibration parameters per agent on the agent's own training predictions and then
applies Promote-Suppress Aggregation, which retains at most one box from each connected
component of overlapping boxes; we use the paper's connected components and select its
post-calibration score threshold on validation.

\paragraph{Feature-level fusion.} The partner sends BEV features, and the methods we
evaluate integrate it by separate training of a feature translator at the partner
(\cref{tab:stages}). HEAL~\cite{HEAL} trains a collaboration base jointly
on paired frames of the vehicle LiDAR and the roadside LiDAR, then aligns the partner's
encoder to the frozen base on the partner's own data (backward alignment). Codebook
combines the shared codebook quantizer of CodeFilling~\cite{CodeFilling} with HEAL's fusion
network: we fit the codebook and jointly fine-tune the collaboration base on the same
paired LiDAR frames before aligning the camera encoder. STAMP~\cite{stamp} trains a
separate shared LiDAR protocol model on the same pairs and learns per-agent adapters and
reverters for frozen local detectors; the camera adapter uses synchronized camera and LiDAR
observations at the roadside node. At each node, STAMP combines feature alignment with
detection losses from the frozen protocol and local models, each read out on a single
node. CodeAlign~\cite{CodeAlign} freezes the collaboration base and trains, on the same
paired LiDAR frames, an adapter for each LiDAR branch and a shared codebook of 16 entries,
which together define the code space of the ego. At the partner's node, a translator of
two $1\times1$ convolutions and three ConvNeXt blocks maps the partner's BEV features to one
code per cell. It is trained on the partner's own frames with detection losses computed
through the frozen decoder, fusion network, and head, using a straight-through Gumbel
estimator. At
deployment the translator takes the most likely code, the partner sends one 4-bit index per
cell, and the ego encodes its own features with its adapter and the codebook before
fusion. Our implementations build on the public code of each method, and \cref{tab:stages}
gives the training settings we use.

\paragraph{References built with HEAL's architecture.} The joint-training references train
HEAL's Pyramid Fusion network with the partner's encoder and the ego on paired frames of
the pair. For the roadside LiDAR, the reference is the collaboration base itself. For the
roadside camera, it starts from the deployed HEAL model, that is, the collaboration base
with the aligned camera encoder, and trains all parameters on paired frames of the vehicle
LiDAR and the roadside cameras. The backward-alignment row of the LiDAR-partner pair aligns
a newly initialized PointPillars encoder for the roadside LiDAR to the frozen collaboration
base, with the recipe of the camera alignment. The turn corrector supervises the conversion
with the partner's own frames (\cref{app:corrector}).

\paragraph{Further agent pairs.} The pairs with the vehicle cameras as the ego or with the
SECOND detector as the partner reuse the stages above (\cref{tab:stages}). Each new agent
is first trained as a single-node detector. HEAL and Codebook then align its encoder to the
frozen collaboration base on the agent's own node, and STAMP trains its adapter and
reverter against the frozen protocol model. CodeAlign trains a translator for each new
partner into the code space of the ego; with the vehicle cameras as the ego, this code
space is built on the vehicle cameras' own frames. The joint-training reference of each pair
trains all parameters on the paired frames of its two agents.

\paragraph{STAMP with output supervision.} STAMP's official training can add detection
losses on fused outputs when several nodes of one type record together. We retrain the
adapters and reverters of the first pair this way (row $^\ddagger$ in
\cref{tab:main,tab:stages}). On the ego's side, the vehicle LiDAR is fused with the LiDAR of
the second vehicle when it lies within 70\,m, the official communication range. On the
partner's side, the roadside cameras are the only usable node of their type. On sampled
training frames of the cameras of the second roadside unit, the frozen camera detector of
the first reaches at most 0.11 vehicle AP@0.5, against 90.0 on its own cameras. The roadside adapter is therefore trained
on outputs of its own node, with the identity transform between nodes. Both fused outputs,
through the protocol model and through the local model, carry a detection loss, and the
feature alignment keeps its three terms and weights. Training uses the 4,347 training frames
of the pair and the epochs, optimizer, and schedule of the original stage. Deployment is
unchanged.

\subsection{Message size and parameters}\label{app:cost}

\paragraph{Message size.} We count the payload that the partner sends per frame and
average it over the frames of a split; the relative pose and the grid description are
excluded. A box message takes 36 bytes per box: seven 32-bit box parameters, a class
label, and a 32-bit score. It contains the partner's detections after its own NMS. Feature
messages are dense tensors of 32-bit values: $64\times220\times220$ for HEAL (12.4\,MB) and
$64\times152\times152$ for STAMP (5.9\,MB). A Codebook message holds three 7-bit code
indices for each cell of a $220\times220$ grid (127\,KB). We use decimal units,
1\,KB\,=\,1000 bytes.

\paragraph{Parameters.} The column Params counts the parameters trained in the stage that
integrates the partner. It excludes the training of a shared base or protocol model. For
STAMP it counts the adapter and reverter of the partner; the ego trains a pair of the same
size. For MAMP it counts the calibrators of both agents, and for the joint-training rows
it counts all parameters of the joint stage. For HEAL and Codebook, the collaboration base
contains the two PointPillars LiDAR agents, so the column counts the alignment of every
other agent of the pair: the partner's encoder, and the encoder of the vehicle cameras
when they are the ego. In the pair of the two PointPillars LiDAR agents, it counts the new
encoder of the roadside LiDAR.

\FloatBarrier
\section{Additional Results}\label{app:full}

This appendix collects the results that \cref{sec:main} summarizes: the full comparison
tables of the five agent pairs (\cref{app:pairs}), latency (\cref{app:latency}), three
neighbors at once (\cref{app:multi-results}), a second dataset (\cref{app:urbaning}), and
pose errors and the placement of feature cells (\cref{app:pose}).

\subsection{Five agent pairs}\label{app:pairs}

\begin{table*}[t]
  \centering
  \footnotesize
  \setlength{\tabcolsep}{4.2pt}
  \caption{Comparison on V2X-Real, agent pairs of different modalities. Each block pairs an ego
    on the vehicle with a partner at the roadside unit; the block header gives each agent's
    sensor and detector, and the tags mark whether the two agents differ in modality and in
    detector backbone. Same-modality pairs follow in \cref{tab:same}. Vehicle BEV AP (\%) on
    partner-only vehicles and over the ego's full range (\cref{sec:setup}), on the
    \V{validation} and test splits; both score the same detections of a row against
    different targets, so methods are compared down a column. Comm.: mean size of the
    partner-to-ego message per test frame. Params: parameters trained to integrate the
    partner (MAMP: both agents' calibrators), excluding a shared base or protocol model; for
    gray rows, all parameters of the joint stage. \Cref{tab:latency} gives the latency of the
    first pair. \TyCo{Gray}: joint-training references, in which the partner's encoder
    is trained jointly with the ego on paired frames of the pair. Bold: best AP within each
    block among late- and feature-level-fusion rows, ties at the displayed precision. n/a:
    outside the cooperative-cost comparison. $^\dagger$Configurations constructed in this study with HEAL's architecture and training stages. Joint-training rows: the partner and the ego trained jointly on paired frames of the pair. $^\ddagger$Adapters and reverters retrained with STAMP's detection losses on the fused outputs of nodes of one type: two vehicles on the ego's side, and the single roadside camera node on the partner's side.}
  \label{tab:main}
  \begin{tabular}{@{}llrrcccccccc@{}}
    \toprule
    & & & & \multicolumn{4}{c}{Partner-only vehicles} & \multicolumn{4}{c}{Full range} \\
    \cmidrule(lr){5-8}\cmidrule(l){9-12}
    & & & & \multicolumn{2}{c}{AP@0.5} & \multicolumn{2}{c}{AP@0.7} & \multicolumn{2}{c}{AP@0.5} & \multicolumn{2}{c}{AP@0.7} \\
    \cmidrule(lr){5-6}\cmidrule(lr){7-8}\cmidrule(lr){9-10}\cmidrule(l){11-12}
    Type & Method & Comm. & Params & \V{val} & test & \V{val} & test & \V{val} & test & \V{val} & test \\
    \midrule
    \rowcolor{hdrbg}\multicolumn{12}{@{\hspace{3pt}}l}{\rule{0pt}{2.6ex}\PairRole{Ego}\ LiDAR, PointPillars\hspace{1.6em}\PairRole{Partner}\ 2 cameras, LSS (EfficientNet-B0)\hspace{1.6em}\TagDiff{modality: different}\ \TagDiff{backbone: different}} \\
    \TyRef{Reference} & Ego alone & n/a & n/a & \V{0.3} & 0.0 & \V{0.0} & 0.0 & \V{72.3} & 69.9 & \V{59.4} & 54.6 \\
     & Partner's detector & n/a & n/a & \V{87.4} & 24.5 & \V{65.5} & 5.4 & \V{23.6} & 13.3 & \V{12.1} & 2.7 \\
    \arrayrulecolor{black!25}\cmidrule(l{0pt}r{0pt}){1-12}\arrayrulecolor{black}
    \TyLate{Late fusion} & NMS merge & 6.9\,KB & 0 & \V{\textbf{82.7}} & 21.5 & \V{53.4} & 3.7 & \V{84.7} & 71.9 & \V{67.0} & 50.2 \\
     & Geometry-priority merge & 6.9\,KB & 0 & \V{80.8} & \textbf{23.3} & \V{\textbf{53.6}} & \textbf{4.4} & \V{\textbf{85.1}} & \textbf{73.6} & \V{\textbf{69.3}} & \textbf{54.5} \\
     & MAMP & 6.9\,KB & 4 & \V{67.9} & 13.2 & \V{39.4} & 2.2 & \V{83.3} & 72.0 & \V{67.5} & 53.7 \\
    \arrayrulecolor{black!25}\cmidrule(l{0pt}r{0pt}){1-12}\arrayrulecolor{black}
    \TyMid{Feature-level} & HEAL, backward alignment & 12.4\,MB & 15.0\,M & \V{16.3} & 2.0 & \V{0.4} & 0.0 & \V{77.1} & 71.4 & \V{51.2} & 48.7 \\
    \TyMid{fusion} & Codebook & 127\,KB & 15.0\,M & \V{11.1} & 1.2 & \V{1.5} & 0.1 & \V{70.0} & 65.2 & \V{37.6} & 30.4 \\
     & STAMP & 5.9\,MB & 0.31\,M & \V{0.1} & 0.0 & \V{0.0} & 0.0 & \V{66.8} & 66.1 & \V{51.9} & 50.3 \\
     & STAMP, output supervision$^\ddagger$ & 5.9\,MB & 0.31\,M & \V{0.1} & 0.0 & \V{0.0} & 0.0 & \V{67.2} & 67.1 & \V{53.2} & 50.9 \\
     & CodeAlign & 24.2\,KB & 0.11\,M & \V{19.2} & 4.7 & \V{1.2} & 0.1 & \V{62.9} & 56.5 & \V{32.6} & 25.0 \\
    \arrayrulecolor{black!25}\cmidrule(l{0pt}r{0pt}){1-12}\arrayrulecolor{black}
    \TyCo{Joint training} & \Gy{HEAL$^\dagger$} & \Gy{12.4\,MB} & \Gy{20.5\,M} & \VGy{48.0} & \Gy{27.8} & \VGy{16.9} & \Gy{7.4} & \VGy{82.6} & \Gy{75.9} & \VGy{64.9} & \Gy{58.8} \\
    \midrule
    \rowcolor{hdrbg}\multicolumn{12}{@{\hspace{3pt}}l}{\rule{0pt}{2.6ex}\PairRole{Ego}\ 4 cameras, LSS (ResNet-50)\hspace{1.6em}\PairRole{Partner}\ LiDAR, PointPillars\hspace{1.6em}\TagDiff{modality: different}\ \TagDiff{backbone: different}} \\
    \TyRef{Reference} & Ego alone & n/a & n/a & \V{0.0} & 0.0 & \V{0.0} & 0.0 & \V{2.9} & 2.3 & \V{0.3} & 0.5 \\
     & Partner's detector & n/a & n/a & \V{92.5} & 82.5 & \V{75.5} & 47.1 & \V{28.6} & 32.0 & \V{18.9} & 20.1 \\
    \arrayrulecolor{black!25}\cmidrule(l{0pt}r{0pt}){1-12}\arrayrulecolor{black}
    \TyLate{Late fusion} & NMS merge & 2.1\,KB & 0 & \V{\textbf{91.1}} & \textbf{80.9} & \V{\textbf{75.0}} & \textbf{46.4} & \V{33.3} & 36.8 & \V{\textbf{19.5}} & \textbf{21.1} \\
     & Geometry-priority merge & 2.1\,KB & 0 & \V{75.7} & 39.1 & \V{64.3} & 26.8 & \V{24.0} & 20.3 & \V{13.8} & 9.0 \\
     & MAMP & 2.1\,KB & 4 & \V{88.8} & 68.0 & \V{73.9} & 38.5 & \V{29.5} & 30.8 & \V{18.1} & 18.5 \\
    \arrayrulecolor{black!25}\cmidrule(l{0pt}r{0pt}){1-12}\arrayrulecolor{black}
    \TyMid{Feature-level} & HEAL, backward alignment & 12.4\,MB & 1.9\,M & \V{73.4} & 29.6 & \V{41.0} & 4.7 & \V{34.5} & \textbf{41.0} & \V{16.1} & 16.7 \\
    \TyMid{fusion} & Codebook & 127\,KB & 1.9\,M & \V{74.8} & 28.1 & \V{41.7} & 5.7 & \V{\textbf{35.7}} & 40.5 & \V{17.3} & 15.0 \\
     & STAMP & 5.9\,MB & 0.31\,M & \V{0.0} & 0.9 & \V{0.0} & 0.0 & \V{1.7} & 1.4 & \V{0.1} & 0.3 \\
     & CodeAlign & 24.2\,KB & 0.11\,M & \V{0.0} & 0.0 & \V{0.0} & 0.0 & \V{2.5} & 4.2 & \V{0.1} & 1.4 \\
    \arrayrulecolor{black!25}\cmidrule(l{0pt}r{0pt}){1-12}\arrayrulecolor{black}
    \TyCo{Joint training} & \Gy{HEAL$^\dagger$} & \Gy{12.4\,MB} & \Gy{7.4\,M} & \VGy{89.8} & \Gy{76.4} & \VGy{67.0} & \Gy{22.3} & \VGy{45.0} & \Gy{51.6} & \VGy{27.4} & \Gy{24.0} \\
    \bottomrule
  \end{tabular}
\end{table*}

\begin{table*}[t]
  \centering
  \footnotesize
  \setlength{\tabcolsep}{4.2pt}
  \caption{Comparison on V2X-Real, agent pairs of the same modality: pairs with different
    detector backbones first, then the pair whose agents share sensor and backbone. Subsets, columns, colors, and marks as in
    \cref{tab:main}. $^\dagger$Configurations constructed in this study with HEAL's architecture and training stages. Joint-training rows: the partner and the ego trained jointly on paired frames of the pair. Backward-alignment and Codebook rows of the pair whose agents share sensor and backbone: a freshly initialized encoder for the roadside LiDAR, aligned to the frozen collaboration base (for Codebook, the base with its codebook).}
  \label{tab:same}
  \begin{tabular}{@{}llrrcccccccc@{}}
    \toprule
    & & & & \multicolumn{4}{c}{Partner-only vehicles} & \multicolumn{4}{c}{Full range} \\
    \cmidrule(lr){5-8}\cmidrule(l){9-12}
    & & & & \multicolumn{2}{c}{AP@0.5} & \multicolumn{2}{c}{AP@0.7} & \multicolumn{2}{c}{AP@0.5} & \multicolumn{2}{c}{AP@0.7} \\
    \cmidrule(lr){5-6}\cmidrule(lr){7-8}\cmidrule(lr){9-10}\cmidrule(l){11-12}
    Type & Method & Comm. & Params & \V{val} & test & \V{val} & test & \V{val} & test & \V{val} & test \\
    \midrule
    \rowcolor{hdrbg}\multicolumn{12}{@{\hspace{3pt}}l}{\rule{0pt}{2.6ex}\PairRole{Ego}\ LiDAR, PointPillars\hspace{1.6em}\PairRole{Partner}\ LiDAR, SECOND\hspace{1.6em}\TagSame{modality: same}\ \TagDiff{backbone: different}} \\
    \TyRef{Reference} & Ego alone & n/a & n/a & \V{0.3} & 0.0 & \V{0.0} & 0.0 & \V{72.3} & 69.9 & \V{59.4} & 54.6 \\
     & Partner's detector & n/a & n/a & \V{94.7} & 83.0 & \V{80.9} & 47.0 & \V{29.8} & 32.5 & \V{20.3} & 20.1 \\
    \arrayrulecolor{black!25}\cmidrule(l{0pt}r{0pt}){1-12}\arrayrulecolor{black}
    \TyLate{Late fusion} & NMS merge & 2.2\,KB & 0 & \V{\textbf{92.7}} & \textbf{80.8} & \V{\textbf{78.1}} & 43.8 & \V{86.5} & \textbf{80.3} & \V{69.2} & 58.6 \\
     & Geometry-priority merge & 2.2\,KB & 0 & \V{88.3} & 77.1 & \V{75.0} & \textbf{44.4} & \V{85.4} & 79.2 & \V{70.8} & 58.6 \\
     & MAMP & 2.2\,KB & 4 & \V{89.1} & 72.2 & \V{67.0} & 37.7 & \V{\textbf{86.6}} & 80.1 & \V{\textbf{71.2}} & \textbf{60.6} \\
    \arrayrulecolor{black!25}\cmidrule(l{0pt}r{0pt}){1-12}\arrayrulecolor{black}
    \TyMid{Feature-level} & HEAL, backward alignment & 12.4\,MB & 1.5\,M & \V{33.9} & 38.0 & \V{1.0} & 2.5 & \V{79.3} & 78.9 & \V{51.5} & 49.1 \\
    \TyMid{fusion} & Codebook & 127\,KB & 1.5\,M & \V{31.8} & 20.5 & \V{0.8} & 1.6 & \V{74.7} & 74.1 & \V{41.8} & 42.2 \\
     & STAMP & 5.9\,MB & 0.31\,M & \V{0.1} & 0.0 & \V{0.0} & 0.0 & \V{67.5} & 68.5 & \V{53.9} & 51.2 \\
     & CodeAlign & 24.2\,KB & 0.11\,M & \V{35.2} & 11.4 & \V{4.2} & 0.3 & \V{70.5} & 69.0 & \V{35.1} & 30.9 \\
    \arrayrulecolor{black!25}\cmidrule(l{0pt}r{0pt}){1-12}\arrayrulecolor{black}
    \TyCo{Joint training} & \Gy{HEAL$^\dagger$} & \Gy{12.4\,MB} & \Gy{7.0\,M} & \VGy{82.3} & \Gy{79.6} & \VGy{47.5} & \Gy{43.3} & \VGy{84.3} & \Gy{82.5} & \VGy{68.6} & \Gy{66.7} \\
    \midrule
    \rowcolor{hdrbg}\multicolumn{12}{@{\hspace{3pt}}l}{\rule{0pt}{2.6ex}\PairRole{Ego}\ 4 cameras, LSS (ResNet-50)\hspace{1.6em}\PairRole{Partner}\ 2 cameras, LSS (EfficientNet-B0)\hspace{1.6em}\TagSame{modality: same}\ \TagDiff{backbone: different}} \\
    \TyRef{Reference} & Ego alone & n/a & n/a & \V{0.0} & 0.0 & \V{0.0} & 0.0 & \V{2.9} & 2.3 & \V{0.3} & 0.5 \\
     & Partner's detector & n/a & n/a & \V{87.4} & 24.5 & \V{65.5} & 5.4 & \V{23.6} & 13.3 & \V{12.1} & 2.7 \\
    \arrayrulecolor{black!25}\cmidrule(l{0pt}r{0pt}){1-12}\arrayrulecolor{black}
    \TyLate{Late fusion} & NMS merge & 6.9\,KB & 0 & \V{\textbf{86.4}} & \textbf{22.4} & \V{\textbf{65.3}} & 4.7 & \V{\textbf{27.8}} & \textbf{16.4} & \V{\textbf{12.5}} & \textbf{3.1} \\
     & Geometry-priority merge & 6.9\,KB & 0 & \V{80.1} & 11.8 & \V{\textbf{65.3}} & 4.0 & \V{22.5} & 7.6 & \V{11.9} & 1.3 \\
     & MAMP & 6.9\,KB & 4 & \V{85.3} & 19.6 & \V{64.6} & \textbf{4.9} & \V{24.9} & 13.0 & \V{12.1} & 2.8 \\
    \arrayrulecolor{black!25}\cmidrule(l{0pt}r{0pt}){1-12}\arrayrulecolor{black}
    \TyMid{Feature-level} & HEAL, backward alignment & 12.4\,MB & 16.9\,M & \V{23.8} & 0.7 & \V{3.0} & 0.0 & \V{10.3} & 10.0 & \V{1.1} & 1.9 \\
    \TyMid{fusion} & Codebook & 127\,KB & 16.9\,M & \V{2.4} & 0.5 & \V{1.0} & 0.0 & \V{4.3} & 3.7 & \V{0.6} & 0.7 \\
     & STAMP & 5.9\,MB & 0.31\,M & \V{0.0} & 0.4 & \V{0.0} & 0.0 & \V{1.3} & 1.0 & \V{0.1} & 0.3 \\
     & CodeAlign & 24.2\,KB & 0.11\,M & \V{0.0} & 0.0 & \V{0.0} & 0.0 & \V{2.3} & 2.1 & \V{0.1} & 0.9 \\
    \arrayrulecolor{black!25}\cmidrule(l{0pt}r{0pt}){1-12}\arrayrulecolor{black}
    \TyCo{Joint training} & \Gy{HEAL$^\dagger$} & \Gy{12.4\,MB} & \Gy{22.2\,M} & \VGy{72.8} & \Gy{26.7} & \VGy{40.0} & \Gy{5.6} & \VGy{29.0} & \Gy{18.5} & \VGy{11.2} & \Gy{5.0} \\
    \midrule
    \rowcolor{hdrbg}\multicolumn{12}{@{\hspace{3pt}}l}{\rule{0pt}{2.6ex}\PairRole{Ego}\ LiDAR, PointPillars\hspace{1.6em}\PairRole{Partner}\ LiDAR, PointPillars\hspace{1.6em}\TagSame{modality: same}\ \TagSame{backbone: same}} \\
    \TyRef{Reference} & Ego alone & n/a & n/a & \V{0.3} & 0.0 & \V{0.0} & 0.0 & \V{72.3} & 69.9 & \V{59.4} & 54.6 \\
     & Partner's detector & n/a & n/a & \V{92.5} & 82.5 & \V{75.5} & 47.1 & \V{28.6} & 32.0 & \V{18.9} & 20.1 \\
    \arrayrulecolor{black!25}\cmidrule(l{0pt}r{0pt}){1-12}\arrayrulecolor{black}
    \TyLate{Late fusion} & NMS merge & 2.1\,KB & 0 & \V{\textbf{89.5}} & \textbf{77.9} & \V{\textbf{71.5}} & \textbf{42.3} & \V{\textbf{86.1}} & \textbf{80.3} & \V{68.4} & 59.5 \\
     & Geometry-priority merge & 2.1\,KB & 0 & \V{85.8} & 72.9 & \V{71.2} & 39.4 & \V{85.3} & 79.1 & \V{\textbf{70.8}} & 58.8 \\
     & MAMP & 2.1\,KB & 4 & \V{85.0} & 71.3 & \V{66.2} & 37.0 & \V{85.6} & 79.7 & \V{69.1} & \textbf{59.9} \\
    \arrayrulecolor{black!25}\cmidrule(l{0pt}r{0pt}){1-12}\arrayrulecolor{black}
    \TyMid{Feature-level} & HEAL, backward alignment$^\dagger$ & 12.4\,MB & 0.23\,M & \V{45.3} & 23.5 & \V{1.2} & 1.4 & \V{79.4} & 77.1 & \V{47.8} & 46.9 \\
    \TyMid{fusion} & Codebook$^\dagger$ & 127\,KB & 0.23\,M & \V{28.4} & 23.3 & \V{2.1} & 2.9 & \V{76.0} & 75.8 & \V{46.4} & 46.4 \\
     & STAMP & 5.9\,MB & 0.31\,M & \V{0.1} & 0.0 & \V{0.0} & 0.0 & \V{68.4} & 68.5 & \V{53.8} & 50.9 \\
     & CodeAlign & 24.2\,KB & 0.11\,M & \V{27.8} & 10.0 & \V{0.9} & 0.9 & \V{67.9} & 67.6 & \V{35.7} & 35.6 \\
    \arrayrulecolor{black!25}\cmidrule(l{0pt}r{0pt}){1-12}\arrayrulecolor{black}
    \TyCo{Joint training} & \Gy{HEAL, collaboration base} & \Gy{12.4\,MB} & \Gy{5.7\,M} & \VGy{79.8} & \Gy{73.5} & \VGy{36.5} & \Gy{29.6} & \VGy{85.8} & \Gy{84.9} & \VGy{65.5} & \Gy{63.0} \\
    \bottomrule
  \end{tabular}
\end{table*}

\Cref{tab:main,tab:same} extend \cref{tab:compact} with the validation split, AP at IoU
0.7, and the trained parameters. \Cref{app:gt} explains the reference rows. The numbers below are test AP@0.5 on
partner-only vehicles.

\paragraph{Separately trained methods.} The partner's own detector reaches 82.5 and 83.0 AP
with the two roadside LiDAR detectors and 24.5 with the roadside cameras. Two of the nine
test scenes were recorded at dusk and hold 717 of the 1,443 partner-only vehicles; there,
the camera detector reaches 8.6 AP, against 42.3 in the other scenes. CodeAlign retains 19\% of
the partner's own AP in the running example and 14\% and 12\% in the two pairs of LiDAR
agents. With the camera ego, it retains none in either pair: its fused output is decoded by
the ego's own head, and this camera ego alone reaches 2.3 AP over the full range. It places
image features at depths of 2--75\,m on a grid that extends 140.8\,m ahead and behind, and,
as in HEAL's camera configurations for DAIR-V2X~\cite{HEAL,dair-v2x}, it is trained without
depth supervision. Retraining STAMP's adapters and reverters with its output supervision
(\cref{app:methods}) leaves the fused output of the running example at 0.0 AP. Decoded alone
by the protocol model, the partner's message rises from 13.9 to 21.5 AP.

\paragraph{Who sees the vehicle.} \Cref{tab:subsets-full} gives AP on the vehicles that both
agents see and on those that only the ego sees for all five pairs. With a camera ego, which
detects almost none of the vehicles that both agents see (0.1 AP alone), the NMS merge reaches
90.6 AP on them with the LiDAR partner and 32.4 with the camera partner, against at most 71.1
and 24.3 for the separately trained feature-level methods. With a LiDAR ego, the NMS merge
keeps the ego's recall on the vehicles that only the ego sees (77.3--77.7\% against 77.3\%)
and raises the false positives over the scene from 22,125 to 23,479--32,580, 6--47\% more.

\begin{table*}[t]
  \centering
  \footnotesize
  \setlength{\tabcolsep}{4pt}
  \caption{Test vehicle AP@0.5 (\%) on V2X-Real by who sees the vehicle, for the five pairs of \cref{tab:compact}, which gives the vehicles only the partner sees and the full range. Both: 4,671 vehicles that both agents annotate inside the partner's region; Ego only: 9,811 vehicles that only the ego annotates; the 2,873 vehicles that both annotate outside the partner's region count only in the full range. Bold: best among late and feature-level fusion; gray: joint training on paired frames of the pair.}
  \label{tab:subsets-full}
  \begin{tabular}{@{}lrrrrrrrrrr@{}}
    \toprule
    & \multicolumn{2}{c}{L$_\mathrm{P}$\,$\leftarrow$\,Cam$_\mathrm{B0}$} & \multicolumn{2}{c}{Cam$_\mathrm{R50}$\,$\leftarrow$\,L$_\mathrm{P}$} & \multicolumn{2}{c}{L$_\mathrm{P}$\,$\leftarrow$\,L$_\mathrm{S}$} & \multicolumn{2}{c}{Cam$_\mathrm{R50}$\,$\leftarrow$\,Cam$_\mathrm{B0}$} & \multicolumn{2}{c}{L$_\mathrm{P}$\,$\leftarrow$\,L$_\mathrm{P}$} \\
    \cmidrule(lr){2-3}\cmidrule(lr){4-5}\cmidrule(lr){6-7}\cmidrule(lr){8-9}\cmidrule(lr){10-11}
    Method & Both & Ego only & Both & Ego only & Both & Ego only & Both & Ego only & Both & Ego only \\
    \midrule
    Ego alone & 76.7 & 68.1 & 0.1 & 2.8 & 76.7 & 68.1 & 0.1 & 2.8 & 76.7 & 68.1 \\
    Partner's detector & 33.8 & 0.1 & 92.2 & 0.5 & 92.0 & 0.6 & 33.8 & 0.1 & 92.2 & 0.5 \\
    \midrule
    NMS merge & 73.6 & 62.9 & \textbf{90.6} & 2.7 & \textbf{92.8} & 64.1 & \textbf{32.4} & 1.9 & \textbf{93.4} & 64.7 \\
    Geometry-priority merge & \textbf{78.7} & 63.7 & 37.2 & 1.7 & 89.6 & 62.9 & 8.5 & 1.5 & 89.6 & 63.4 \\
    MAMP & 73.5 & 66.3 & 82.0 & 1.8 & 92.3 & 66.3 & 28.0 & 1.1 & 92.2 & 65.9 \\
    \midrule
    HEAL & 70.4 & \textbf{69.0} & 71.1 & 2.8 & 75.9 & \textbf{70.3} & 24.3 & 1.7 & 68.8 & \textbf{68.5} \\
    Codebook & 57.9 & 64.9 & 64.9 & \textbf{3.6} & 64.0 & 67.1 & 4.4 & 1.6 & 66.8 & 67.2 \\
    STAMP & 69.3 & 67.3 & 0.1 & 1.6 & 71.2 & 67.3 & 0.0 & 1.4 & 69.4 & 66.9 \\
    CodeAlign & 62.2 & 51.9 & 0.7 & 2.9 & 69.5 & 56.8 & 0.2 & \textbf{3.1} & 65.5 & 54.7 \\
    \midrule
    \Gy{Joint training} & \Gy{83.3} & \Gy{66.6} & \Gy{83.1} & \Gy{8.5} & \Gy{90.1} & \Gy{65.7} & \Gy{31.3} & \Gy{2.8} & \Gy{86.1} & \Gy{71.7} \\
    \bottomrule
  \end{tabular}
\end{table*}

\paragraph{Joint training.} Joint training on paired frames of the pair keeps more of the
partner's AP in every pair: 89--113\% in test and 55--97\% in validation. In the running example, the jointly trained model
reaches 27.8 AP on partner-only vehicles, above the 24.5 of the partner's own detector.
It also reaches the highest full-range AP of that pair (75.9, against 73.6 for the
geometry-priority merge), with paired frames of this specific pair and 20.5\,M trained
parameters. The pair of two PointPillars LiDAR agents compares the two training regimes on
one sensor. A new encoder for the roadside LiDAR, aligned to the frozen base, retains 28\%
with HEAL and with Codebook, and STAMP retains none with the adapters that each LiDAR node
trained on its own. The collaboration base, in which this LiDAR was trained jointly with the
ego, retains 89\%.

\paragraph{Merge rules.} The two uncalibrated merge rules differ where boxes overlap: the
NMS merge keeps the box with the higher score, and the geometry-priority merge keeps the
ego's box. With a LiDAR ego the two rules are close: the geometry-priority merge retains
88--95\%, and with the camera partner it reaches the higher full-range AP@0.7 (54.5 against
50.2). With a camera ego it retains 47\% and 48\%, since the boxes of the weak camera
detector replace the partner's. With per-agent score calibration, MAMP retains 54--87\%, below the uncalibrated
NMS merge in every pair.

\subsection{Latency}\label{app:latency}

\begin{table}[t]
  \centering
  \footnotesize
  \setlength{\tabcolsep}{4pt}
  \caption{Latency (ms) of the first pair, L$_\mathrm{P}$\,$\leftarrow$\,Cam$_\mathrm{B0}$.
    Compute: mean computation at the partner and at the ego over 200 validation frames.
    Total: their sum plus the transmission time of the message at 27 or 100\,Mb/s. Box
    overlap and NMS run on the GPU; the last rows run them on the CPU (shapely).
    $^\dagger$HEAL's architecture with the partner and the ego trained jointly on paired
    frames (gray). $^\ddagger$STAMP with its adapters and reverters retrained with its
    detection losses on fused outputs (\cref{app:methods}).}
  \label{tab:latency}
  \begin{tabular}{@{}lrrrr@{}}
    \toprule
    & \multicolumn{2}{c}{Compute} & \multicolumn{2}{c}{Total} \\
    \cmidrule(lr){2-3}\cmidrule(l){4-5}
    Method & Partner & Ego & 27\,Mb/s & 100\,Mb/s \\
    \midrule
    \multicolumn{5}{@{}l}{\emph{Late fusion}} \\
    \quad NMS merge & 157 & 76 & 235 & 233 \\
    \quad Geometry-priority merge & 156 & 79 & 238 & 236 \\
    \quad MAMP & 157 & 73 & 232 & 230 \\
    \midrule
    \multicolumn{5}{@{}l}{\emph{Feature-level fusion}} \\
    \quad HEAL, backward alignment & 116 & 104 & 3891 & 1211 \\
    \quad Codebook & 117 & 108 & 262 & 234 \\
    \quad STAMP & 114 & 105 & 1972 & 692 \\
    \quad STAMP, output supervision$^\ddagger$ & 115 & 106 & 1973 & 693 \\
    \quad CodeAlign & 116 & 112 & 236 & 230 \\
    \midrule
    \multicolumn{5}{@{}l}{\emph{\Gy{Joint training}}} \\
    \quad \Gy{HEAL$^\dagger$} & \Gy{115} & \Gy{103} & \Gy{3889} & \Gy{1209} \\
    \midrule
    \multicolumn{5}{@{}l}{\emph{Late fusion, box overlap on the CPU}} \\
    \quad NMS merge & 469 & 216 & 688 & 686 \\
    \quad Geometry-priority merge & 474 & 242 & 719 & 717 \\
    \quad MAMP & 471 & 128 & 601 & 600 \\
    \bottomrule
  \end{tabular}
\end{table}

Latency adds the measured computation at the partner and at the ego to
a modeled transmission time, the message size divided by a link rate of 27 or 100\,Mb/s.
We time the methods of the first pair on 200 validation frames after 20 warm-up frames, with
batch size~1 in 32-bit precision on one RTX~4090; each frame runs all methods in a rotating
order. Preprocessing, input transfer, and network-stack overhead are excluded. Box overlap
and NMS run on the GPU with the polygons of the CPU implementation (shapely) used for
evaluation, and give the same detections. \Cref{tab:latency} gives the latency of each
method, split between the two agents. Late fusion then takes 0.23--0.24\,s per frame at 27\,Mb/s, as fast as the
fastest feature-level methods. With box overlap on the CPU, it takes 0.60--0.72\,s, about two
thirds of which is box overlap and NMS.

\subsection{Several neighbors}\label{app:multi-results}

\begin{table}[t]
  \centering
  \footnotesize
  \setlength{\tabcolsep}{2.0pt}
  \caption{A LiDAR ego with three neighbors: the roadside cameras, a LiDAR at a second
    roadside unit, and the LiDAR of a second vehicle. Vehicle BEV AP (\%). Neighbor-private
    vehicles are observed by at least one neighbor and not by the ego (2,054 in validation,
    2,722 in test). Neighbors alone: the pooled detections of the three neighbors' own
    detectors. Colors and bold as in \cref{tab:main}.}
  \label{tab:multi}
  \begin{tabular}{@{}llcccccc@{}}
    \toprule
    & & \multicolumn{4}{c}{Neighbor-private vehicles} & \multicolumn{2}{c}{Full range} \\
    \cmidrule(lr){3-6}\cmidrule(l){7-8}
    & & \multicolumn{2}{c}{AP@0.5} & \multicolumn{2}{c}{AP@0.7} & \multicolumn{2}{c}{AP@0.5} \\
    \cmidrule(lr){3-4}\cmidrule(lr){5-6}\cmidrule(l){7-8}
    Type & Method & \V{val} & test & \V{val} & test & \V{val} & test \\
    \midrule
    \TyRef{Reference} & Ego alone & \V{0.0} & 0.0 & \V{0.0} & 0.0 & \V{61.5} & 61.0 \\
     & Neighbors alone & \V{76.1} & 69.9 & \V{53.5} & 38.4 & \V{63.0} & 60.1 \\
    \arrayrulecolor{black!25}\cmidrule(l{0pt}r{0pt}){1-8}\arrayrulecolor{black}
    \TyLate{Late fusion} & NMS merge & \V{\textbf{75.7}} & \textbf{70.0} & \V{54.4} & \textbf{39.5} & \V{\textbf{84.0}} & \textbf{79.5} \\
     & Geometry-priority & \V{73.7} & 61.2 & \V{\textbf{55.6}} & 38.9 & \V{82.4} & 75.6 \\
    \arrayrulecolor{black!25}\cmidrule(l{0pt}r{0pt}){1-8}\arrayrulecolor{black}
    \TyMid{Feature-level} & HEAL & \V{66.2} & 57.6 & \V{30.4} & 11.9 & \V{82.1} & 77.2 \\
    \TyMid{fusion} & Codebook & \V{42.9} & 48.2 & \V{13.6} & 6.5 & \V{75.7} & 69.8 \\
     & STAMP & \V{5.0} & 4.9 & \V{0.8} & 1.2 & \V{61.0} & 56.9 \\
    \arrayrulecolor{black!25}\cmidrule(l{0pt}r{0pt}){1-8}\arrayrulecolor{black}
    \TyCo{Joint training} & \Gy{HEAL, 4 agents} & \VGy{74.5} & \Gy{67.8} & \VGy{47.1} & \Gy{43.0} & \VGy{85.3} & \Gy{82.1} \\
    \bottomrule
  \end{tabular}
\end{table}

\begin{table*}[t]
  \centering
  \footnotesize
  \setlength{\tabcolsep}{4pt}
  \caption{Neighbor-private vehicles of \cref{tab:multi}, split by the neighbors that observe them. Vehicle AP@0.5 (\%). The last two groups are observed by one neighbor only, whose own detector gives the first row. Colors as in \cref{tab:main}.}
  \label{tab:multi-observer}
  \begin{tabular}{@{}lrrrrrrrr@{}}
    \toprule
    & \multicolumn{2}{c}{\makecell{LiDAR\\neighbors only}} & \multicolumn{2}{c}{\makecell{Cameras\\and a LiDAR}} & \multicolumn{2}{c}{\makecell{Second roadside\\LiDAR only}} & \multicolumn{2}{c}{\makecell{Second\\vehicle only}} \\
    \cmidrule(lr){2-3}\cmidrule(lr){4-5}\cmidrule(lr){6-7}\cmidrule(l){8-9}
    & \V{val} & test & \V{val} & test & \V{val} & test & \V{val} & test \\
    \midrule
    Single neighbor alone & -- & -- & -- & -- & \V{64.4} & 68.8 & \V{62.0} & 48.1 \\
    \arrayrulecolor{black!25}\cmidrule(l{0pt}r{0pt}){1-9}\arrayrulecolor{black}
    Neighbors alone & \V{56.9} & 52.6 & \V{85.9} & 79.6 & \V{61.6} & 54.2 & \V{32.5} & 37.2 \\
    \arrayrulecolor{black!25}\cmidrule(l{0pt}r{0pt}){1-9}\arrayrulecolor{black}
    NMS merge & \V{56.6} & 53.6 & \V{85.7} & 79.3 & \V{61.3} & 55.1 & \V{32.3} & 37.8 \\
    Geometry-priority merge & \V{52.9} & 39.9 & \V{83.9} & 67.8 & \V{57.1} & 32.2 & \V{28.8} & 24.3 \\
    \quad with Platt scaling & \V{41.1} & 31.0 & \V{64.5} & 41.9 & \V{37.5} & 14.4 & \V{21.3} & 21.8 \\
    \arrayrulecolor{black!25}\cmidrule(l{0pt}r{0pt}){1-9}\arrayrulecolor{black}
    HEAL & \V{48.5} & 41.9 & \V{77.7} & 60.6 & \V{35.0} & 18.0 & \V{45.5} & 35.7 \\
    Codebook & \V{26.4} & 37.5 & \V{43.9} & 38.4 & \V{4.5} & 18.0 & \V{36.1} & 31.8 \\
    STAMP & \V{4.5} & 7.8 & \V{2.2} & 0.1 & \V{0.0} & 0.0 & \V{8.3} & 11.7 \\
    \arrayrulecolor{black!25}\cmidrule(l{0pt}r{0pt}){1-9}\arrayrulecolor{black}
    \Gy{Joint training, 4 agents} & \VGy{58.7} & \Gy{51.7} & \VGy{79.4} & \Gy{69.1} & \VGy{38.6} & \Gy{31.1} & \VGy{53.8} & \Gy{40.2} \\
    \midrule
    Vehicles & \V{1,241} & 1,637 & \V{811} & 1,085 & \V{509} & 312 & \V{661} & 1,081 \\
    \bottomrule
  \end{tabular}
\end{table*}

A vehicle can meet several partners at once. We give the LiDAR ego three neighbors and
integrate each of them separately, as before; the joint-training reference trains the four
agents together (\cref{tab:multi}).

\paragraph{Nodes and frames.} The ego is the LiDAR of vehicle~1. The neighbors are the
cameras of roadside unit~$-1$, the LiDAR of roadside unit~$-2$, and the LiDAR of vehicle~2,
both LiDAR detectors with PointPillars. We use the scenes in which all four nodes record: 28
training scenes with 3,647 frames, and the 5 validation and 9 test scenes of the two-agent
pairs, with 619 and 1,252 frames; one further scene of 107 frames is held out. The
single-node detectors and the integration of each neighbor use all training frames of their
own node.

\paragraph{Ground truth and targets.} The annotations of the four nodes are merged by object
identifier. An object that the ego annotates takes the ego's box. Any other object takes the
box of the node with the most points of its own LiDAR inside it. The ego observes an object
when it annotates it or when its LiDAR has at least one point in the box. A LiDAR neighbor
observes an object when it annotates it and its own LiDAR has at least one point in the box.
The roadside cameras observe an object that roadside unit~$-1$ annotates inside its camera
support (\cref{app:gt}). The neighbor-private vehicles are those that at least one neighbor
observes and the ego does not: 2,722 in test and 2,054 in validation. Objects that no node
observes are ignored. Matching and AP follow \cref{app:metric}, and every detection takes
part in the ranking.

\paragraph{Reference.} \emph{Neighbors alone} pools the detections of the three neighbors'
own detectors in the ego's frame, with their original scores. When several of them match the
same vehicle, the extra matches are dropped and not counted as false positives. This
reference serves as a diagnostic. On the vehicles that one neighbor alone
observes, the reference is that neighbor's own detector.

\paragraph{Methods.} The late-fusion merges pool the boxes of the three neighbors and merge
the pool with the ego's boxes once. Platt scaling (\cref{app:diag-scores}), where used, is fitted per neighbor.
HEAL, Codebook, and STAMP keep the collaboration base, the codebook, and the protocol model
of the two-agent pairs, and the cameras keep their integration. Each LiDAR neighbor receives
its own integration on its own node, with the recipes of \cref{tab:stages}: 20 epochs for the
encoders of HEAL and Codebook, and 5 epochs for the adapters and reverters of STAMP. The
second roadside LiDAR also receives its own detector, trained like the first roadside LiDAR,
with its grid and anchors set from its own training data. The detector of the second vehicle
has the architecture and grid of the ego's LiDAR detector. The joint-training reference
trains the four agents together on the 3,647 training frames for 20 epochs, with batch
size~1 and Adam (learning rate $2\times10^{-3}$, divided by 10 after epochs 11 and 16). It
starts the ego and the cameras from the jointly trained camera reference and the two LiDAR
neighbors from new weights.

\paragraph{Results.} Over all neighbor-private vehicles, the order of the two-agent pairs holds. The NMS merge retains all
of the reference (70.0 against 69.9 AP@0.5). HEAL, Codebook, and STAMP reach 57.6, 48.2, and
4.9. HEAL loses most in localization: at IoU 0.7 it reaches 11.9, against 39.5 for the NMS
merge. Joint training of the four agents matches late fusion, with 67.8 at IoU 0.5 and 43.0
at IoU 0.7. The geometry-priority merge is 8.8 points below the NMS merge at IoU 0.5.

\paragraph{Results by observer.} Late fusion meets a limit of its own here.
\Cref{tab:multi-observer} splits the neighbor-private vehicles by the neighbors that observe
them. The roadside cameras alone observe no test vehicle and two validation vehicles, and we
omit this group. On the vehicles that one neighbor alone observes, the merged output also
carries the false positives of the other neighbors: their boxes enter the merge with their
original scores, so false positives of one neighbor can rank above true positives of
another. The NMS merge then falls below that neighbor's own detector in both splits. In
test, it reaches 55.1 against 68.8 for the second roadside LiDAR, and 37.8 against 48.1 for
the second vehicle; in validation, it is 3.1 and 29.7 points below. On the vehicles that
only the second vehicle observes, HEAL reaches 35.7, close to the NMS merge, and in
validation it exceeds the merge (45.5 against 32.3). Platt scaling per neighbor lowers the
AP of the geometry-priority merge in every group of both splits.

\subsection{A second dataset: UrbanIng-V2X}\label{app:urbaning}

\paragraph{Setup.} UrbanIng-V2X~\cite{urbaningv2x2025} records two vehicles and three
intersections in one city. We use fold~0 of the official ecs split. As on V2X-Real, we
exclude the four training sequences that share a recording with a validation or test
sequence, which leaves 17 training sequences with 3,400 paired frames; validation has 1,200
paired frames and test 1,400. The ego is vehicle~1 with its LiDAR. One partner is the merged
LiDAR of the intersection. The other is the six RGB cameras of vehicle~2, since the
intersections carry only LiDAR and thermal cameras. The dataset annotates global
trajectories, so partner-only cars are defined by visibility: the partner observes the
car, the ego's LiDAR has no point inside its box, and the box lies in the ego's BEV range.
The test split has 12,779 such cars with the intersection partner and 9,309 with the camera
partner. We report the Car class. Detectors, methods, and training stages follow
\cref{app:setup}, with batch 2 for joint training; the grid of each intersection is aligned with its road axes, fitted on the
training split. The protocol of \cref{app:gt} applies: every choice, including MAMP's
threshold, is fixed on validation before one test run.

\begin{table*}[t]
  \centering
  \footnotesize
  \setlength{\tabcolsep}{3.6pt}
  \caption{Comparison on UrbanIng-V2X~\cite{urbaningv2x2025}. The ego is the LiDAR of
    vehicle~1; the partner is the merged LiDAR of the intersection or the six cameras of
    vehicle~2. Car BEV AP (\%) on partner-only cars and over the ego's full range, on
    the \V{validation} and test splits. Retained: test AP@0.5 on partner-only cars as a
    share of the partner's own, computed before rounding. Bold: best AP within each block
    among late- and feature-level-fusion rows. Gray: joint training on paired frames.
    $^\dagger$Configurations constructed in this study with HEAL's architecture and training
    stages; with the intersection's LiDAR, backward alignment trains a freshly initialized
    encoder for that LiDAR against the frozen collaboration base.}
  \label{tab:urbaning}
  \begin{tabular*}{\linewidth}{@{\extracolsep{\fill}}llrrrrrrrrr@{}}
    \toprule
    & & \multicolumn{4}{c}{Partner-only cars} & \multicolumn{4}{c}{Full range} & \\
    \cmidrule(lr){3-6}\cmidrule(lr){7-10}
    & & \multicolumn{2}{c}{AP@0.5} & \multicolumn{2}{c}{AP@0.7} & \multicolumn{2}{c}{AP@0.5} & \multicolumn{2}{c}{AP@0.7} & \\
    \cmidrule(lr){3-4}\cmidrule(lr){5-6}\cmidrule(lr){7-8}\cmidrule(lr){9-10}
    Type & Method & \V{val} & test & \V{val} & test & \V{val} & test & \V{val} & test & \makecell[r]{Retained\\(\%)} \\
    \midrule
    \rowcolor{hdrbg}\multicolumn{11}{@{\hspace{3pt}}l}{\makebox[0pt][l]{\rule{0pt}{2.6ex}\PairRole{Ego}\ vehicle~1, LiDAR, PointPillars\hspace{1.6em}\PairRole{Partner}\ intersection, LiDAR, PointPillars\hspace{1.6em}\TagSame{modality: same}\ \TagSame{backbone: same}}} \\
    \TyRef{Reference} & Ego alone & \V{0.0} & 0.0 & \V{0.0} & 0.0 & \V{56.7} & 43.0 & \V{34.3} & 24.5 & n/a \\
     & Partner's detector & \V{43.6} & 59.5 & \V{9.4} & 13.7 & \V{49.5} & 43.3 & \V{24.3} & 17.0 & n/a \\
    \arrayrulecolor{black!25}\cmidrule(l{0pt}r{0pt}){1-11}\arrayrulecolor{black}
    \TyLate{Late fusion} & NMS merge~\cite{latefusion} & \V{\textbf{35.2}} & \textbf{52.7} & \V{\textbf{7.6}} & \textbf{9.9} & \V{\textbf{73.3}} & \textbf{66.1} & \V{\textbf{43.1}} & \textbf{33.5} & 89 \\
     & Geometry-priority merge & \V{27.5} & 42.9 & \V{6.3} & 8.7 & \V{67.6} & 60.6 & \V{38.0} & 30.0 & 72 \\
     & MAMP~\cite{MAMP} & \V{30.9} & 48.4 & \V{7.0} & 8.9 & \V{67.9} & 63.2 & \V{41.6} & 33.2 & 81 \\
    \arrayrulecolor{black!25}\cmidrule(l{0pt}r{0pt}){1-11}\arrayrulecolor{black}
    \TyMid{Feature-level} & HEAL~\cite{HEAL}, backward alignment$^\dagger$ & \V{13.2} & 26.6 & \V{1.8} & 3.0 & \V{61.9} & 55.1 & \V{32.9} & 25.5 & 45 \\
    \TyMid{fusion} & Codebook~\cite{CodeFilling} & \V{18.3} & 31.0 & \V{2.1} & 4.6 & \V{63.8} & 55.7 & \V{32.6} & 26.1 & 52 \\
     & STAMP~\cite{stamp} & \V{1.5} & 0.5 & \V{0.1} & 0.0 & \V{57.8} & 45.4 & \V{34.3} & 22.9 & 1 \\
     & CodeAlign~\cite{CodeAlign} & \V{5.9} & 9.7 & \V{0.3} & 0.6 & \V{55.0} & 49.5 & \V{23.9} & 17.5 & 16 \\
    \arrayrulecolor{black!25}\cmidrule(l{0pt}r{0pt}){1-11}\arrayrulecolor{black}
    \TyCo{Joint training} & \Gy{HEAL~\cite{HEAL}, collaboration base} & \VGy{53.9} & \Gy{68.4} & \VGy{16.2} & \Gy{13.0} & \VGy{77.9} & \Gy{72.8} & \VGy{47.9} & \Gy{33.9} & \Gy{115} \\
    \midrule
    \rowcolor{hdrbg}\multicolumn{11}{@{\hspace{3pt}}l}{\makebox[0pt][l]{\rule{0pt}{2.6ex}\PairRole{Ego}\ vehicle~1, LiDAR, PointPillars\hspace{1.6em}\PairRole{Partner}\ vehicle~2, 6 cameras, LSS (EfficientNet-B0)\hspace{1.6em}\TagDiff{modality: different}\ \TagDiff{backbone: different}}} \\
    \TyRef{Reference} & Ego alone & \V{0.0} & 0.0 & \V{0.0} & 0.0 & \V{59.2} & 45.7 & \V{35.8} & 26.1 & n/a \\
     & Partner's detector & \V{5.6} & 3.2 & \V{1.7} & 0.4 & \V{1.9} & 4.3 & \V{0.3} & 0.9 & n/a \\
    \arrayrulecolor{black!25}\cmidrule(l{0pt}r{0pt}){1-11}\arrayrulecolor{black}
    \TyLate{Late fusion} & NMS merge~\cite{latefusion} & \V{\textbf{1.5}} & \textbf{1.3} & \V{\textbf{0.2}} & \textbf{0.1} & \V{59.0} & \textbf{47.0} & \V{35.9} & \textbf{26.3} & 39 \\
     & Geometry-priority merge & \V{\textbf{1.5}} & 1.2 & \V{\textbf{0.2}} & \textbf{0.1} & \V{\textbf{59.2}} & 46.7 & \V{\textbf{36.0}} & 26.2 & 37 \\
     & MAMP~\cite{MAMP} & \V{1.3} & 0.9 & \V{\textbf{0.2}} & \textbf{0.1} & \V{48.2} & 43.1 & \V{29.2} & 24.7 & 28 \\
    \arrayrulecolor{black!25}\cmidrule(l{0pt}r{0pt}){1-11}\arrayrulecolor{black}
    \TyMid{Feature-level} & HEAL~\cite{HEAL}, backward alignment & \V{0.1} & 0.1 & \V{0.0} & 0.0 & \V{46.4} & 39.7 & \V{21.7} & 18.1 & 4 \\
    \TyMid{fusion} & Codebook~\cite{CodeFilling} & \V{0.0} & 0.1 & \V{0.0} & 0.0 & \V{47.8} & 39.4 & \V{20.0} & 17.7 & 4 \\
     & STAMP~\cite{stamp} & \V{0.0} & 0.0 & \V{0.0} & 0.0 & \V{53.4} & 43.7 & \V{31.9} & 23.2 & 0 \\
     & CodeAlign~\cite{CodeAlign} & \V{0.0} & 0.1 & \V{0.0} & 0.0 & \V{43.8} & 37.9 & \V{19.0} & 15.7 & 4 \\
    \arrayrulecolor{black!25}\cmidrule(l{0pt}r{0pt}){1-11}\arrayrulecolor{black}
    \TyCo{Joint training} & \Gy{HEAL~\cite{HEAL}$^\dagger$} & \VGy{1.8} & \Gy{1.5} & \VGy{0.1} & \Gy{0.1} & \VGy{64.4} & \Gy{49.9} & \VGy{38.9} & \Gy{28.4} & \Gy{46} \\
    \bottomrule
  \end{tabular*}
\end{table*}

\paragraph{Results.} The order of V2X-Real holds (\cref{tab:urbaning}). With the
intersection's LiDAR, the NMS merge retains 89\% of the partner's own AP on partner-only
cars, the separately trained feature-level methods 1--52\%, and the jointly trained
collaboration base 115\%. The cameras of vehicle~2 give a weak detector, at 3.2 AP on
partner-only cars. Late fusion retains 28--39\% of it, each separately trained
feature-level method at most 4\%, and joint training on paired frames 46\%. Over the full range, the NMS merge also scores highest
among the separately trained methods in both pairs.

\subsection{Pose errors and cell placement}\label{app:pose}

\begin{figure*}[t]
  \centering
  \includegraphics[width=\linewidth]{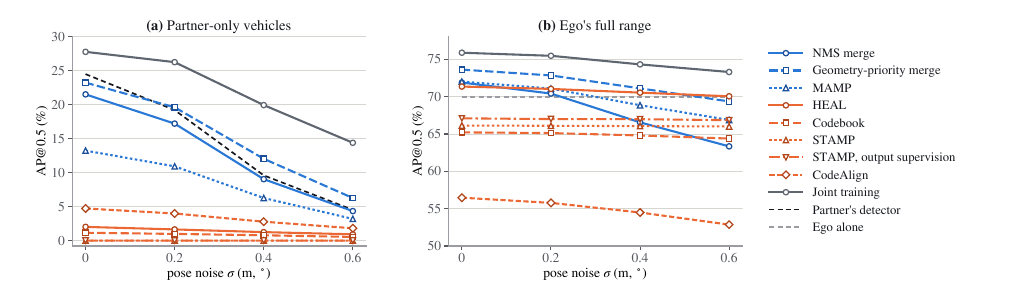}
  \caption{Test vehicle AP@0.5 of the first pair under pose errors at test time: zero-mean
    Gaussian errors of the partner's pose in its own frame, with standard deviation $\sigma$
    in metres for $x$ and $y$ and in degrees for yaw, the same draw for every method of a
    frame. \textbf{(a)}~Partner-only vehicles, with the partner's detector as the reference.
    \textbf{(b)}~The ego's full range, on an axis from 50, with Ego alone as the reference.
    At $\sigma=0$ every value equals \cref{tab:compact}. No model is retrained.}
  \label{fig:pose}
\end{figure*}

\paragraph{Pose errors at test time.} The relative pose of V2X-Real carries the errors of a real localization system. To test
larger errors, we perturb the partner's pose at test time with zero-mean Gaussian noise of
standard deviation $\sigma$ in $x$, $y$, and yaw, as in robustness studies of collaborative
perception~\cite{Coalign}, and evaluate every method of the first pair with the same draws
(\cref{fig:pose}). Ground truth and target sets keep the true geometry, and no model is
retrained.

On partner-only vehicles, the partner's own AP falls from 24.5 at $\sigma=0$ to 4.5 at
$\sigma=0.6$, and the NMS merge follows it, retaining 88--96\% of it at every level. The
separately trained feature-level methods stay below 5 at every level; at $\sigma=0.6$ the
best of them, CodeAlign, reaches 1.8 and HEAL 0.9, against 4.3 for the NMS merge. Joint
training falls from 27.8 to 14.4.

Over the full range, the NMS merge falls below the ego alone from $\sigma=0.4$: 66.6 and 63.3
against 69.9. Displaced partner boxes with higher scores suppress the ego's correct boxes of
the same vehicles: at $\sigma=0.6$ the merge matches 13,923 vehicles, fewer than the 14,013 of
the ego alone, and has 1,377 more false positives than at $\sigma=0$. The geometry-priority
merge keeps the ego's geometry where boxes overlap and stays at 69.4. HEAL changes by 1.4
points, since its full-range AP rests on the ego's own detections. Under pose errors,
full-range AP therefore ranks HEAL above the NMS merge, while on the vehicles that only the
partner sees the NMS merge still keeps more of the partner's detections than every
separately trained feature-level method.

\paragraph{Placement of feature cells.}\label{app:placement} All models use the placement of \cref{app:data}. A jointly trained model sees it during training. An encoder that is integrated on
its own node never passes through the warp in training, so its training does not determine
where its cells should be placed. \Cref{tab:placement} therefore reports, on validation, a
second placement for these encoders, at the centers of their 0.8\,m cells. In the two-agent
pairs, the AP on partner-only vehicles of the separately trained methods rises by 1 to 20 points at
IoU 0.5. With three neighbors (\cref{tab:multi}), AP at IoU 0.7 falls by 8 to 11 points.
Neither placement is better throughout, and every entry stays below late fusion at both
thresholds. We keep the first placement for all results.

\begin{table}[t]
  \centering
  \footnotesize
  \setlength{\tabcolsep}{2.5pt}
  \caption{Placement of the partner's feature cells, \V{validation} split. AP on partner-only
    vehicles at IoU 0.5 / 0.7. Default: the placement used for every result of the paper.
    Cell centers: the cells of each separately integrated partner encoder are placed at the
    centers of its 0.8\,m cells. Agent pairs as in \cref{tab:compact}; the three neighbors
    are two roadside units and a second vehicle. Late fusion: the NMS merge, which involves no
    feature cells.}
  \label{tab:placement}
  \begin{tabular}{@{}llccc@{}}
    \toprule
    & & \multicolumn{3}{c@{}}{AP@0.5 / AP@0.7} \\
    \cmidrule(l){3-5}
    Ego\,$\leftarrow$\,partner & Method & Default & Cell centers & Late fusion \\
    \midrule
    L$_\mathrm{P}$\,$\leftarrow$\,Cam$_\mathrm{B0}$ & HEAL & \V{16.3 / 0.4} & \V{21.1 / 4.1} & \V{82.7 / 53.4} \\
     & Codebook & \V{11.1 / 1.5} & \V{11.9 / 1.6} &  \\
    \addlinespace[2pt]
    L$_\mathrm{P}$\,$\leftarrow$\,L$_\mathrm{S}$ & HEAL & \V{33.9 / 1.0} & \V{53.9 / 14.0} & \V{92.7 / 78.1} \\
     & Codebook & \V{31.8 / 0.8} & \V{44.0 / 11.7} &  \\
    \addlinespace[2pt]
    Cam$_\mathrm{R50}$\,$\leftarrow$\,Cam$_\mathrm{B0}$ & HEAL & \V{23.8 / 3.0} & \V{25.0 / 12.0} & \V{86.4 / 65.3} \\
     & Codebook & \V{2.4 / 1.0} & \V{3.5 / 1.7} &  \\
    \addlinespace[2pt]
    L$_\mathrm{P}$\,$\leftarrow$\,3 neighbors & HEAL & \V{66.2 / 30.4} & \V{65.3 / 19.5} & \V{75.7 / 54.4} \\
     & Codebook & \V{42.9 / 13.6} & \V{41.8 / 5.4} &  \\
    \bottomrule
  \end{tabular}
\end{table}

\section{Diagnosis Details}\label{app:diag}

This appendix completes \cref{sec:diagnosis} and follows its order: the outputs and
statistics (\cref{app:readouts}), the warp (\cref{app:diag-warp}), the rotation sweep
(\cref{app:diag-sweep}), the training regimes and the turn corrector (\cref{app:corrector}),
and the detection scores (\cref{app:diag-scores}). It then repeats the diagnosis on all
agent pairs (\cref{app:cross}) and shows examples on test frames (\cref{app:qual}). Unless
noted, results use the running example, the LiDAR ego with the roadside-camera partner.
Validation numbers in the tables are printed in green.

\subsection{Outputs and statistics}\label{app:readouts}

\begin{table*}[t]
  \centering
  \footnotesize
  \setlength{\tabcolsep}{6pt}
  \caption{The partner's message along its path to the fused output, by the relative yaw $|\psi|$ of the two feature grids, in test and \V{validation}; the validation split has no frame with $|\psi|<45^\circ$. LiDAR ego and roadside-camera partner. $S_{\mathcal{W}}$ decodes the message after the warp without ego features (\cref{sec:coord}). Headings are compared modulo $180^\circ$; a heading error near $90^\circ$ means a box turned sideways.}
  \label{tab:warp}
  \begin{tabular}{@{}lrrrr@{\hspace{2em}}rrr@{}}
    \toprule
    & \multicolumn{4}{c}{Test} & \multicolumn{3}{c@{}}{\V{Validation}} \\
    \cmidrule(lr){2-5}\cmidrule(l){6-8}
    & All & $<45^\circ$ & $45$--$135^\circ$ & $\ge135^\circ$ & \V{All} & \V{$45$--$135^\circ$} & \V{$\ge135^\circ$} \\
    \midrule
    \multicolumn{8}{@{}l}{\emph{AP@0.5 on partner-only vehicles}} \\
    Partner's detector, $C$ & 24.5 & 17.6 & 31.4 & 29.3 & \V{87.4} & \V{77.2} & \V{93.0} \\
    HEAL, decoded alone, $S$ & 18.2 & 12.8 & 23.0 & 12.7 & \V{75.5} & \V{52.9} & \V{90.2} \\
    \quad after the warp, $S_{\mathcal{W}}$ & 6.2 & 12.6 & 7.1 & 1.9 & \V{39.1} & \V{9.0} & \V{54.9} \\
    \quad fused, $M$ & 2.0 & 2.5 & 1.5 & 4.7 & \V{16.3} & \V{19.6} & \V{18.9} \\
    Codebook, decoded alone, $S$ & 8.3 & 1.0 & 13.8 & 3.1 & \V{62.9} & \V{44.8} & \V{72.4} \\
    \quad after the warp, $S_{\mathcal{W}}$ & 1.1 & 0.7 & 3.3 & 1.5 & \V{30.6} & \V{6.8} & \V{41.8} \\
    \quad fused, $M$ & 1.2 & 0.2 & 3.0 & 0.1 & \V{11.1} & \V{21.2} & \V{6.8} \\
    \midrule
    \multicolumn{8}{@{}l}{\emph{Boxes off by more than $45^\circ$ in heading (\%)}} \\
    Partner's detector, boxes transformed & 3.6 & 0.0 & 3.5 & 5.3 & \V{0.0} & \V{0.0} & \V{0.0} \\
    HEAL, decoded alone, $S$ & 7.3 & 1.8 & 8.9 & 7.9 & \V{1.5} & \V{4.4} & \V{0.1} \\
    \quad after the warp, $S_{\mathcal{W}}$ & 15.4 & 1.9 & 26.1 & 5.7 & \V{9.2} & \V{27.8} & \V{0.9} \\
    Codebook, decoded alone, $S$ & 22.8 & 19.2 & 23.2 & 23.4 & \V{3.7} & \V{5.8} & \V{2.7} \\
    \quad after the warp, $S_{\mathcal{W}}$ & 34.7 & 25.2 & 43.5 & 19.3 & \V{28.1} & \V{44.7} & \V{20.0} \\
    \midrule
    Frames & 1,252 & 285 & 649 & 318 & \V{619} & \V{363} & \V{256} \\
    Partner-only vehicles & 1,443 & 172 & 872 & 399 & \V{1,322} & \V{453} & \V{869} \\
    \bottomrule
  \end{tabular}
\end{table*}

\paragraph{Outputs.} \Cref{fig:regimes}c shows where each output is read. $C$ denotes the
partner's own detector, the row \emph{Partner's detector}
of the tables. It and the outputs $S$, $S_{\mathcal{W}}$, and $M$ of \cref{sec:diagnosis}
use the same evaluation range and annotations. For HEAL and Codebook, $S$ uses the ego's
detection head. For STAMP, $S$ uses the detection head of the shared protocol model and measures the content of
the message; at deployment, the ego's reverter maps the message from the protocol feature
space into the ego's local feature space, and the ego's local detector decodes it. The loss
$C-M$ splits into $C-S$ and $S-M$. For HEAL and Codebook these are a decoding gap and a
fusion gap. For STAMP, the second gap also includes the conversion into the ego's local
features and the ego-side decoding.

\paragraph{Output after the warp.} $S_{\mathcal{W}}$ runs the fused path of HEAL or
Codebook without the ego's features. At every level of the fusion network, the ego's fusion
weight is set to zero. The partner's weight is set to one in the cells inside the
partner's footprint, and both weights are zero elsewhere, so the fused feature there is zero.
The multi-scale decoder, the head, and the post-processing are those of fusion. The output
lies in the ego's frame and is evaluated like $M$. STAMP decodes $S$ with the protocol model
and $M$ with the ego's local model, so it has no such output.

\paragraph{The ego's blind spot.} A detection box lies in the ego's blind spot when its
center projects into one of the partner's camera images at a depth of 2--75\,m within the
partner's BEV range and its BEV footprint contains the center of no occupied pillar of the
ego's LiDAR. The rule is the same for every output. The diagnostic AP removes an output's false
positives outside this region and keeps its true positives and matches.

\paragraph{Relative yaw.} The relative yaw $\psi$ of a frame is the yaw of the rotated
roadside grid relative to the ego's grid (\cref{app:data}). We group the frames by
$|\psi|<45^\circ$, $45^\circ\le|\psi|<135^\circ$, and $|\psi|\ge135^\circ$. The test split
has 285, 649, and 318 frames in these groups, and the validation split 0, 363, and 256. AP
within a group pools the detections of the frames of the group.

\paragraph{Heading errors.} A heading error is the angle between the long axes of a
detection and the ground truth, between $0^\circ$ and $90^\circ$. Three rules associate
detections with partner-only vehicles. For \cref{fig:teaser}b and the lower part of
\cref{tab:warp}, each vehicle is associated, separately in each output, with the
highest-scoring vehicle detection of score above 0.05 within 2\,m of its center; vehicles
without such a detection are left out. \Cref{tab:warp} counts the associated vehicles whose
heading error exceeds $45^\circ$, and \cref{fig:teaser}b those whose heading error is at most
$45^\circ$. \Cref{tab:conversion,fig:cross}a take the detection nearest to
the center of the vehicle, within 2\,m, so their shares differ slightly from those of
\cref{tab:warp}. For the median heading and center errors of
\cref{tab:regimes,tab:regimes-val}, detections are taken in decreasing order of score, and
each is associated with the nearest unassociated partner-only vehicle within 2\,m.

\paragraph{Score statistics.} In \cref{tab:scores}, the true positives are the matches of
the partner-only evaluation at IoU 0.5, and their median score is taken over all frames.
The count of false positives covers those outside the ego's blind spot whose score
exceeds this median. The last column is the diagnostic AP of \cref{sec:score}. For HEAL's
message decoded alone, the same statistics use the decoded boxes transformed into the ego's
frame. The output
$S_{\mathcal{W}}$ has no such statistics.

\paragraph{Figure 1.} In \cref{fig:teaser}b, one icon stands for about 10\% of the
associated vehicles. \Cref{fig:teaser}a draws the detections whose score is at least 0.2,
the default threshold of the detectors.

\subsection{The warp}\label{app:diag-warp}

\Cref{tab:warp} gives the numbers behind \cref{sec:coord} in both splits. The warp,
$S-S_{\mathcal{W}}$, is the largest part of the loss between $S$ and $M$ in both: 74\% of it
for HEAL and all of it for Codebook in test, and 61\% and 62\% in validation.

The loss at the warp depends on the relative yaw of the two grids, as \cref{prop:rho}
predicts. The validation split has no frame with $|\psi|<45^\circ$. Near $90^\circ$, the warp
costs 83--85\% of the AP of the message decoded alone in validation, and near $180^\circ$
about 40\%.

The two ranges fail in different ways. Near $90^\circ$, the decoded boxes turn sideways. The
share of boxes off by more than $45^\circ$ in heading rises from 8.9\% to 26.1\% for HEAL and
from 23.2\% to 43.5\% for Codebook in test, and from 4.4\% to 27.8\% and from 5.8\% to
44.7\% in validation. Near $0^\circ$ and $180^\circ$, this share changes by at most 6 points
in test. Near $180^\circ$ the boxes keep their axes, and \cref{eq:warperr} places the error
in their centers, which move by up to twice the regressed offset. In validation, the warp
also turns Codebook's boxes near $180^\circ$, from 2.7\% to 20.0\%. The boxes of the
partner's own detector, transformed in closed form, are off by more than $45^\circ$ in at
most 5.3\% of cases in every range of both splits.

\begin{figure*}[t]
  \centering
  \includegraphics[width=\linewidth]{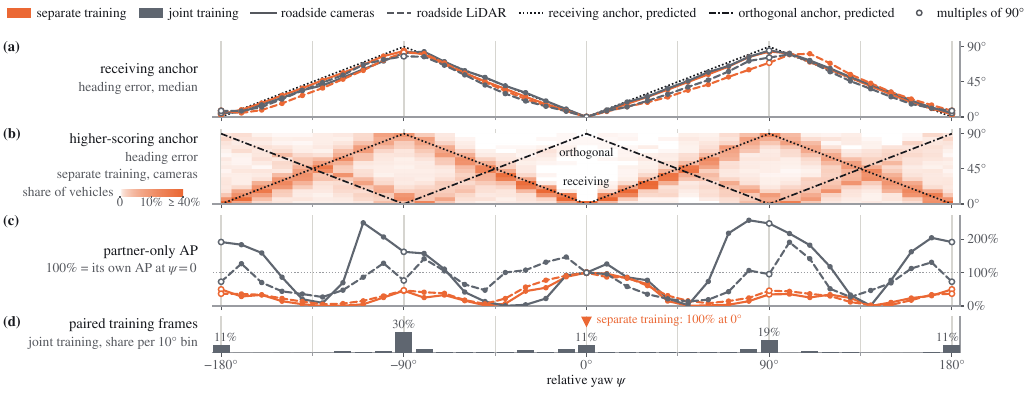}
  \caption{Rotation sweep with HEAL's architecture, both roadside sensors and both regimes
    (test). In (a)--(c), the partner's message is rotated by $\psi$ on its own grid and decoded
    alone; each cell has two anchors, along the grid axes. \textbf{(a)}~Median heading error of
    the anchor receiving a vehicle's features, against the box decoded at $\psi=0$ turned by
    $\psi$; dotted: $\mathrm{dist}(\psi,180^\circ\mathbb{Z})$ of \eqref{eq:warperr}.
    \textbf{(b)}~Heading error of the higher-scoring anchor of the receiving cell, as the share of
    vehicles per $5^\circ$ bin at each $\psi$; dash-dot: the orthogonal anchor's predicted error
    (\cref{rem:anchors}). \textbf{(c)}~AP on partner-only vehicles in the partner's BEV range, relative to
    $\psi=0$ (16.9 and 54.9 under separate training with the cameras and the LiDAR, 3.6 and 14.1
    under joint training). \textbf{(d)}~Relative yaw of the paired training frames; the
    $\pm180^\circ$ bin appears at both ends.}
  \label{fig:rotation}
\end{figure*}

\subsection{Rotation sweep}\label{app:diag-sweep}

\begin{table*}[t]
  \centering
  \footnotesize
  \setlength{\tabcolsep}{5pt}
  \caption{The rotation sweep of \cref{fig:rotation} for the five partner models. AP@0.5 on partner-only vehicles at $\psi=0$, evaluated inside the partner's BEV range, and relative to it at the nonzero multiples of $90^\circ$ and at its lowest within $15^\circ$ of $45^\circ$ modulo $90^\circ$. Within $20^\circ$: share of the followed vehicles whose higher-scoring anchor of the receiving cell is within $20^\circ$ of the turned box at $\psi=90^\circ$. Center-shift ratio: range over $\psi\neq0$ of the median ratio defined in \cref{app:diag-sweep}. \V{Green}: validation; gray: joint training on paired frames.}
  \label{tab:rotation}
  \begin{tabular}{@{}llrrrrrrc@{}}
    \toprule
    & & \makecell[r]{AP@0.5\\at $\psi=0$} & \multicolumn{4}{c}{AP relative to $\psi=0$ (\%)} & \makecell[r]{Within $20^\circ$\\at $90^\circ$ (\%)} & \makecell[c]{Center-shift\\ratio} \\
    \cmidrule(lr){4-7}
    Training & Partner & & $-90^\circ$ & $90^\circ$ & $180^\circ$ & Lowest & & \\
    \midrule
    \multicolumn{9}{@{}l}{\emph{Test}} \\
    \quad Separate & cameras, HEAL & 16.9 & 46 & 35 & 50 & 0 & 50 & 0.46--0.68 \\
    \quad Separate & cameras, Codebook & 7.2 & 8 & 51 & 32 & 0 & 46 & 0.63--0.84 \\
    \quad Separate & LiDAR & 54.9 & 47 & 46 & 37 & 3 & 65 & 0.37--0.68 \\
    \quad \Gy{Joint} & \Gy{cameras} & \Gy{3.6} & \Gy{163} & \Gy{248} & \Gy{192} & \Gy{1} & \Gy{58} & \Gy{0.50--0.80} \\
    \quad \Gy{Joint} & \Gy{LiDAR} & \Gy{14.1} & \Gy{77} & \Gy{96} & \Gy{73} & \Gy{14} & \Gy{3} & \Gy{$-$0.04--0.32} \\
    \midrule
    \multicolumn{9}{@{}l}{\emph{\V{Validation}}} \\
    \quad Separate & cameras, HEAL & \V{74.2} & \V{55} & \V{59} & \V{58} & \V{0} & \V{77} & \V{0.33--0.70} \\
    \quad Separate & cameras, Codebook & \V{58.9} & \V{35} & \V{29} & \V{78} & \V{1} & \V{54} & \V{0.25--0.79} \\
    \quad Separate & LiDAR & \V{88.8} & \V{79} & \V{74} & \V{79} & \V{4} & \V{85} & \V{0.22--0.77} \\
    \quad \Gy{Joint} & \Gy{cameras} & \VGy{56.9} & \VGy{116} & \VGy{115} & \VGy{115} & \VGy{0} & \VGy{80} & \VGy{$-$0.06--0.74} \\
    \quad \Gy{Joint} & \Gy{LiDAR} & \VGy{47.6} & \VGy{86} & \VGy{95} & \VGy{86} & \VGy{4} & \VGy{0} & \VGy{$-$0.24--0.34} \\
    \bottomrule
  \end{tabular}
\end{table*}

\paragraph{Procedure.} Few test frames lie far from a multiple of $90^\circ$: 6\% are within $15^\circ$ of
$45^\circ$ modulo $90^\circ$. The sweep of \cref{fig:rotation} covers all poses. It rotates
the three levels of the partner's message about the center of the finest level with bilinear
sampling, in steps of $10^\circ$. At multiples of
$90^\circ$ the finest level moves without interpolation. Each partner model decodes the
rotated message with the fusion network and head of its $S$ output, on the partner's grid
and without ego features. The sweep evaluates the detections inside the partner's BEV
range, turned by $\psi$, and $S$ those inside the ego's range (\cref{app:metric}). The AP at
$\psi=0$ therefore differs from that of $S$: on test, HEAL reaches 16.9 in the sweep and
18.2 as $S$. Restricted to the ego's range, the sweep at $\psi=0$ reproduces $S$ within
0.3 AP on test and 1.2 AP on validation.

A vehicle is followed if, at $\psi=0$, an anchor within 2\,m of its center scores at least
0.05; the highest-scoring such anchor is used. Its features move to the cell whose
finest-level sample point lies nearest to the rotated sample point. The receiving anchor is
the anchor of that cell with the same orientation. Heading errors are taken against the box
decoded at $\psi=0$, turned by $\psi$. For a measured center shift $d$ and the predicted
shift $p$ of \cref{rem:anchors}, with $e_a$ the offset between the rotated anchor center
and the receiving anchor, the center-shift ratio is $d^\top p/\|p\|^2$, taken over the
vehicles with $\|p\|\ge0.1$\,m.

\paragraph{All partner models.} \Cref{tab:rotation} gives the sweep for all five partner models in both splits. For
Codebook, which \cref{fig:rotation} leaves out, the higher-scoring anchor is within
$20^\circ$ of the turned box for 46\% of the followed vehicles at $90^\circ$. For the jointly trained LiDAR partner, the boxes decoded at $\psi=0$ are
already off by about $22^\circ$ in heading (\cref{app:diag-regimes}). Agreement with the turned
box then measures consistency with an inaccurate box, and its decoded centers barely follow
the predicted shift. On validation, the AP at $\psi=0$ is higher for every partner model,
and the pattern of \cref{fig:rotation}c holds: separate training keeps part of its AP at the
multiples of $90^\circ$, joint training with the cameras exceeds its AP at $\psi=0$ there,
and every partner falls to at most 4\% near $45^\circ$ modulo $90^\circ$.

\paragraph{Readings.} At $\pm90^\circ$, the receiving anchor is more than $30^\circ$ off the
turned box for at least 96\% of the vehicles with all four partners of \cref{fig:rotation},
so the matches there come mostly from other anchors: the other anchor of the cell, turned by
$90^\circ$, can hold the turned box (\cref{fig:rotation}b). The two branches cross at
$45^\circ$ modulo $90^\circ$, where both predict an error of $45^\circ$. Both regimes fail
around these angles, where 6.5\% of the paired training frames lie. Along the predicted
center shift, the decoded centers cover 0.4--0.8 of its length, except with the jointly
trained LiDAR partner (\cref{tab:rotation}).

\subsection{Training regimes and the turn corrector}\label{app:corrector}\label{app:diag-regimes}

\begin{table}[t]
  \centering
  \footnotesize
  \setlength{\tabcolsep}{3pt}
  \caption{\V{Validation} counterpart of \cref{tab:regimes}, with the same columns. Gray: joint training on paired frames.}
  \label{tab:regimes-val}
  \begin{tabular}{@{}lrrrrr@{}}
    \toprule
    Training & $S$ & $M$ & \makecell[r]{Retained\\(\%)} & \makecell[r]{Heading\\error ($^\circ$)} & \makecell[r]{Center\\error (m)} \\
    \midrule
    \multicolumn{6}{@{}l}{\emph{Roadside LiDAR (PointPillars); partner's detector \V{92.5}}} \\
    \quad Separate & \V{89.4} & \V{45.3} & \V{49} & \V{7.3} & \V{0.56} \\
    \quad \Gy{Joint} & \VGy{45.4} & \VGy{79.8} & \VGy{86} & \VGy{4.4} & \VGy{0.26} \\
    \midrule
    \multicolumn{6}{@{}l}{\emph{Roadside cameras; partner's detector \V{87.4}}} \\
    \quad Separate & \V{75.5} & \V{16.3} & \V{19} & \V{5.9} & \V{0.56} \\
    \quad Separate + turn corrector & \V{71.7} & \V{26.7} & \V{31} & \V{4.3} & \V{0.42} \\
    \quad \Gy{Joint} & \VGy{54.4} & \VGy{48.0} & \VGy{55} & \VGy{5.1} & \VGy{0.29} \\
    \bottomrule
  \end{tabular}
\end{table}

\begin{table}[t]
  \centering
  \footnotesize
  \setlength{\tabcolsep}{5pt}
  \caption{Turned boxes with HEAL's architecture and the roadside-camera partner: share (\%) of the partner-only vehicles whose nearest detection, within 2\,m, is turned by more than $45^\circ$, among the vehicles with such a detection, as in \cref{fig:cross}a, in frames whose grids differ by $45$--$135^\circ$ or by at least $135^\circ$. $S$: the message decoded alone, for the turn corrector after the turn and the correction; $M$: the fused output. \V{Green}: validation; gray: joint training on paired frames.}
  \label{tab:conversion}
  \begin{tabular}{@{}lrrrr@{}}
    \toprule
    & \multicolumn{2}{c}{$45$--$135^\circ$} & \multicolumn{2}{c@{}}{$\ge135^\circ$} \\
    \cmidrule(lr){2-3}\cmidrule(l){4-5}
    Training & $S$ & $M$ & $S$ & $M$ \\
    \midrule
    \multicolumn{5}{@{}l}{\emph{Test}} \\
    \quad Separate & 9.8 & 18.1 & 8.7 & 11.7 \\
    \quad Separate + turn corrector & 7.6 & 6.0 & 5.3 & 5.6 \\
    \quad \Gy{Joint} & \Gy{32.0} & \Gy{3.6} & \Gy{24.7} & \Gy{3.3} \\
    \midrule
    \multicolumn{5}{@{}l}{\emph{\V{Validation}}} \\
    \quad Separate & \V{4.4} & \V{14.3} & \V{0.2} & \V{11.9} \\
    \quad Separate + turn corrector & \V{2.9} & \V{2.3} & \V{2.2} & \V{11.6} \\
    \quad \Gy{Joint} & \VGy{23.8} & \VGy{6.9} & \VGy{12.7} & \VGy{0.8} \\
    \bottomrule
  \end{tabular}
\end{table}

\paragraph{Joint and separate training.} \Cref{tab:regimes-val} repeats \cref{tab:regimes}
on validation. Separate training retains 49\% of the partner's own AP with the LiDAR and
19\% with the cameras, and joint training 86\% and 55\%; the jointly trained camera
reference retains 113\% in test. The order of $S$ and $M$ reverses between the regimes with
both sensors, as in test. On the partner's grid, the jointly trained messages also decode
with larger heading errors: in test, their medians are $22.2^\circ$ with the LiDAR and
$10.7^\circ$ with the cameras, against $3.1^\circ$ and $3.4^\circ$ for the separately trained
messages. In validation, the median heading error of the jointly trained camera reference
is close to HEAL's ($5.1^\circ$ against $5.9^\circ$).

\begin{table*}[t]
  \centering
  \footnotesize
  \setlength{\tabcolsep}{6pt}
  \caption{Scores on partner-only vehicles at IoU 0.5, in test and \V{validation}. Median score of the true positives (TPs); number of false positives (FPs) outside the ego's blind spot that score above this median; AP after these FPs are removed with the matches kept (\cref{sec:score}). For HEAL's message decoded alone, these statistics were computed on test only. Gray: joint training on paired frames.}
  \label{tab:scores}
  \begin{tabular}{@{}lrrrr@{\hspace{2em}}rrrr@{}}
    \toprule
    & \multicolumn{4}{c}{Test} & \multicolumn{4}{c@{}}{\V{Validation}} \\
    \cmidrule(lr){2-5}\cmidrule(l){6-9}
    Output & AP & \makecell[r]{Median\\TP score} & \makecell[r]{FPs\\above it} & \makecell[r]{AP, FPs\\removed} & \V{AP} & \makecell[r]{\V{Median}\\\V{TP score}} & \makecell[r]{\V{FPs}\\\V{above it}} & \makecell[r]{\V{AP, FPs}\\\V{removed}} \\
    \midrule
    Late fusion, geometry-priority merge & 23.3 & 0.53 & 717 & 44.0 & \V{80.8} & \V{0.80} & \V{37} & \V{88.8} \\
    \quad with Platt scaling of the partner & 10.0 & 0.24 & 1,922 & 44.0 & \V{51.6} & \V{0.40} & \V{409} & \V{89.0} \\
    \midrule
    HEAL, message decoded alone ($S$) & 18.2 & 0.39 & 752 & 29.8 & \V{75.5} & \V{--} & \V{--} & \V{--} \\
    HEAL, fused & 2.0 & 0.22 & 4,944 & 22.7 & \V{16.3} & \V{0.30} & \V{1,288} & \V{54.6} \\
    Codebook, fused & 1.2 & 0.21 & 5,908 & 13.9 & \V{11.1} & \V{0.24} & \V{2,280} & \V{32.7} \\
    STAMP, fused & 0.0 & 0.06 & 16,534 & 0.3 & \V{0.1} & \V{0.14} & \V{1,742} & \V{4.0} \\
    \midrule
    \Gy{Joint training} & \Gy{27.8} & \Gy{0.52} & \Gy{381} & \Gy{51.2} & \VGy{48.0} & \VGy{0.36} & \VGy{554} & \VGy{82.8} \\
    \bottomrule
  \end{tabular}
\end{table*}

\paragraph{Design and training of the corrector.} The turn corrector of \cref{sec:coord} leaves the partner's feature translator and the
collaboration base unchanged and acts on the received message $m$, a map of 64 channels on
cells of 0.8\,m. For the multiple $90^\circ k$ nearest the relative yaw, $k\in\{1,2,3\}$, the
ego turns $m$ by $k$ quarter turns as an array and replaces it with $m+C_k(m)$. Each $C_k$ has
two $1\times1$ convolutions with 128 hidden channels and a ReLU, and its output layer starts
at zero, so each turn starts from the identity; the three networks hold 0.05\,M parameters.
The warp then applies the remaining transform, and at $k=0$ the pipeline is HEAL's. The first
cell of the message is centered 0.2\,m inside the grid's lower bound, so a turn shifts the
cell centers by 0.4\,m along the axes it reverses, and the turned grid takes bounds that keep
every cell center exact. Training uses the 4,684 training frames of the roadside node, each
turned by a $k$ drawn uniformly from $\{1,2,3\}$ with its labels and anchors. The frozen
fusion network and head decode the corrected message alone, with HEAL's detection loss, for
5 epochs (\cref{tab:stages}), and the last epoch is evaluated.

\paragraph{Results of the corrector.} \Cref{tab:conversion} gives the turned boxes behind
\cref{sec:coord} in both splits. On test, the corrected message, decoded alone, keeps 16.9
of the 18.2 AP of HEAL's message (\cref{tab:regimes}). On
validation, the retained share rises from 19\% to 31\%, against 55\% for joint training, and
near $90^\circ$ the turned share falls from 14.3\% to 2.3\%. Near $180^\circ$, the fused
output still turns 11.6\% of the boxes, as without the corrector (11.9\%), while the
corrected message decoded alone turns 2.2\%. The remaining yaw of these frames is at most
$5.4^\circ$, so these turns arise in fusion.

\subsection{Detection scores}\label{app:diag-scores}

\Cref{tab:scores} gives the statistics behind \cref{sec:conf} in both splits. Late fusion in
this subsection uses the geometry-priority merge, as in \cref{fig:teaser}.

\paragraph{Scores and ranking.} Outside the ego's blind spot, 4,944 false positives of HEAL's fused output score above its median true positive. Under
late fusion, 717 do, and for HEAL's message decoded alone, 752 do. In validation, the fused
outputs give true positives on partner-only vehicles median scores of 0.30 (HEAL), 0.24 (Codebook),
and 0.14 (STAMP), against 0.80 under late fusion.

\paragraph{Removal diagnostic.} The diagnostic of \cref{sec:conf} removes each output's
false positives outside the ego's blind spot and keeps its matches. STAMP stays at 0.3
AP, because its fused output places a detection within 2\,m of only 61 of the 1,443
vehicles. The diagnostic raises the references as well. The AP on partner-only vehicles counts every
false positive in the ego's range, so the partner's own detector pays this cost without any
fusion: it rises from 24.5 to 44.0 (\cref{fig:teaser}c). In validation, the diagnostic AP
rises to 54.6 for HEAL, 32.7 for Codebook, and 4.0 for STAMP, against 88.8 for late fusion.

In the test frames with $|\psi|<45^\circ$, where the warp costs almost nothing, the
removal raises HEAL from 2.5 to 26.3 AP, against 34.1 for late fusion.

\paragraph{Calibration.} The Platt scaling of \cref{sec:conf} maps the partner's scores with a logistic function of their logit, with two
parameters per class. The parameters are fitted on training frames, on the partner
candidates whose footprint, enlarged by 1\,m, contains at least five ego LiDAR points. The
target of a candidate is the highest score among the ego candidates of the same class with
a BEV IoU of at least 0.5, and zero if there is none. The recalibrated boxes then enter the
geometry-priority merge. The map is increasing, so \cref{prop:ranking}
applies to it directly. It keeps the candidates and their matches, and the diagnostic AP
stays at 44.0. The median score of the partner's true positives drops to 0.24, and 1,922
false positives elsewhere rank above it. In validation, Platt scaling lowers late fusion
from 80.8 to 51.6 AP, and the diagnostic AP is 89.0 against 88.8.

\paragraph{Selecting by region.} A rule that needs no labels can select by region. It keeps the fused output inside the
ego's blind spot, which the ego computes from its own LiDAR, the partner's camera, and the
relative pose, and replaces the fused output outside it by the ego's own detections.
On test, the rule raises the AP on partner-only vehicles from 2.0 to 4.2 for HEAL and from 1.2 to 2.6 for
Codebook, and full-range AP from 71.4 to 72.2 and from 65.2 to 71.4. On validation,
the AP on partner-only vehicles falls from 16.3 to 13.3 and from 11.1 to 10.5, and full-range AP rises.
All four values stay far below late fusion. Compared with the diagnostic, the rule keeps the
ego's own false positives and drops the fused true positives whose boxes cover an ego LiDAR
point. The true positives it keeps carry the low scores of fusion: selecting by region leaves
the score scale of \cref{prop:ranking} unchanged, and late fusion keeps the partner's own
scores.

\subsection{All agent pairs}\label{app:cross}

\begin{figure*}[t]
  \centering
  \includegraphics[width=\linewidth]{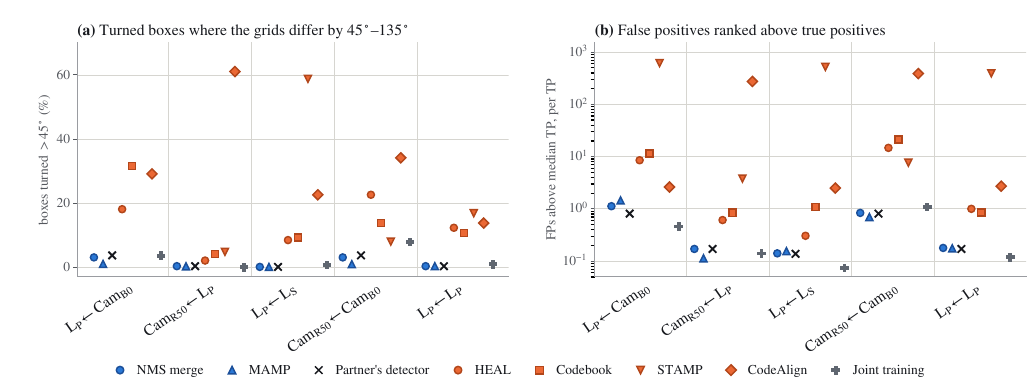}
  \caption{Agent pairs of \cref{tab:compact} (test). Blue: late fusion; orange: separately
    trained feature-level fusion. \textbf{(a)}~Partner-only vehicles whose nearest box within
    2\,m is turned by more than $45^\circ$, among the vehicles with such a box; points with fewer
    than 50 such vehicles are omitted, as for STAMP in the first pair. \textbf{(b)}~False positives
    of the partner-only evaluation above its median true positive, per true positive.}
  \label{fig:cross}
\end{figure*}

\begin{figure*}[t]
  \centering
  \includegraphics[width=\linewidth]{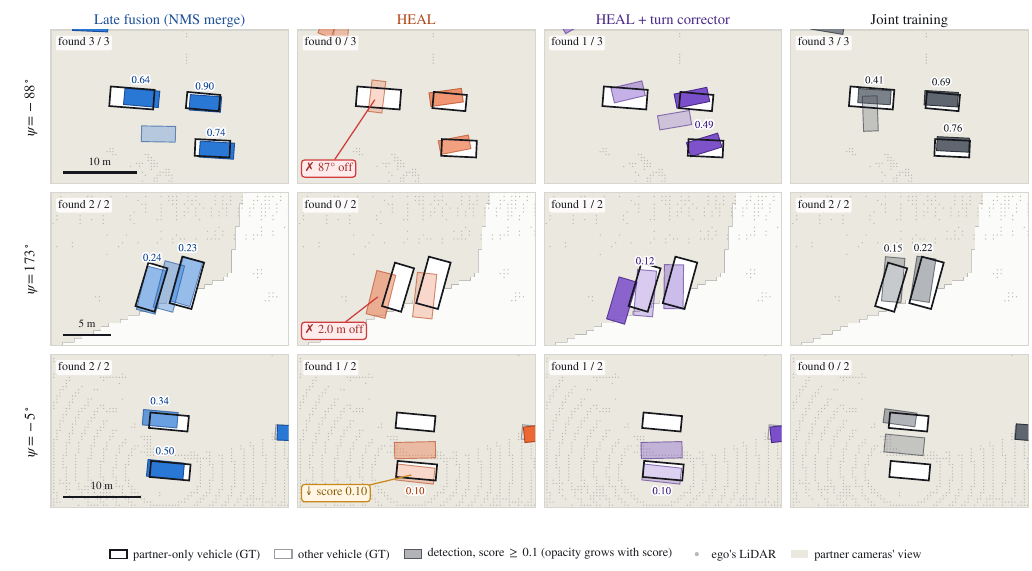}
  \caption{Detections on three test frames of the first pair, in the ego's BEV frame; rows
    give the relative yaw $\psi$ of the two grids. Black outlines: partner-only vehicles;
    gray outlines: other annotated vehicles. Filled boxes: detections with score at least
    0.1, more opaque at higher scores; the number next to a box is its score when it matches a
    partner-only vehicle at IoU 0.5. Found: partner-only vehicles matched at IoU 0.5.
    Callouts on HEAL: red for a missed vehicle, amber for a match with a low score. Dots: the
    ego's LiDAR pillars; tint: the support of the roadside cameras. The scale bar of a row
    applies to all its panels.}
  \label{fig:qualitative}
\end{figure*}

\Cref{fig:cross} repeats the two measures of \cref{sec:diagnosis} on the stored outputs of
the five V2X-Real pairs, without new inference; \cref{tab:compact,tab:urbaning}
give the AP of these outputs. Late fusion and the partner's detector turn at most 4\% of the boxes, and joint training, which
supervises the conversion after the warp, at most 8\%. The gap in turned boxes is smallest where the partner's encoder
is the jointly trained collaboration base (vehicle cameras as ego, roadside LiDAR as
partner), the separately trained part being the ego: HEAL turns 2.1\% and Codebook 4.2\% of the
boxes there, against 0.3\% for the NMS merge. The ranking cost is largest with camera
partners and for methods whose fused outputs rarely find these vehicles. On UrbanIng-V2X, with the
intersection's LiDAR as partner, the separately trained feature-level methods turn 14--55\% of
the boxes near $90^\circ$, against 0.6\% for the NMS merge, and rank 0.3--9.1 false positives
above their median true positive per true positive, against 0.17. With the cameras of the
second UrbanIng vehicle as partner, the partner's own detector reaches 3.2 AP on
partner-only cars. In the frames whose grids differ by
$45^\circ$--$135^\circ$, every method has a box within 2\,m for fewer than 50 of these cars, and
every method, the partner's own detector included, ranks many false positives above its median
true positive: 6.2 per true positive for the partner's detector, 10.3 for the NMS merge, and 49--106
for the separately trained feature-level methods.

\subsection{Examples on test frames}\label{app:qual}

\Cref{fig:qualitative} shows three test frames, chosen among the frames with at least two
partner-only vehicles that late fusion finds: the frame in which HEAL's fused boxes on
these vehicles turn most often, the frame in which they shift most often, and a frame near
$0^\circ$ in which HEAL finds a vehicle with a low score. Near $90^\circ$, HEAL's boxes turn by
up to $87^\circ$ and miss all three vehicles. Near $180^\circ$, they keep their axes and lie
up to 2.0\,m off. Near $0^\circ$, HEAL finds one of the two vehicles, with a score of 0.10.
Late fusion finds every vehicle in the three frames. The turn corrector of
\cref{app:corrector} leaves the frame near $0^\circ$ as it is. Near $90^\circ$, its boxes keep
the axes of the vehicles, and it finds one of the three, with a score of 0.49. Near
$180^\circ$, it finds one of the two, with a score of 0.12. Joint training finds every
vehicle near $90^\circ$ and $180^\circ$ and neither vehicle near $0^\circ$. This frame is
not typical of its group: over the 285 test frames with $|\psi|<45^\circ$, joint training
reaches 26.5 AP on partner-only vehicles, close to its 27.4 near $90^\circ$.

\end{document}